\PassOptionsToPackage{table}{xcolor}
\documentclass[10pt,twocolumn,letterpaper]{article}
\usepackage[pagenumbers]{wacv}
\usepackage{array}
\usepackage{calc}
\usepackage{multirow}
\usepackage{siunitx}
\usepackage{tikz}
\usepackage{placeins}
\usepackage{float}

\definecolor{wacvblue}{rgb}{0.21,0.49,0.74}
\usepackage[pagebackref,breaklinks,colorlinks,allcolors=wacvblue]{hyperref}
\def\confName{WACV}
\def\confYear{2027}

\newcommand{\comparisonwidth}{0.150}
\newcommand{\doublecomparisonwidth}{0.300}

\definecolor{gray50}{gray}{0.5}
\definecolor{zoomred}{RGB}{220,50,50}

\title{On Panorama Generation with Pose-Conditioned Diffusion Models}

\author{Simon Coessens$^{1}$ \qquad Akash Malhotra$^{2}$ \qquad Nac\'era Seghouani$^{2}$\\[2pt]
{\normalsize $^{1}$CentraleSup\'elec, Universit\'e Paris-Saclay \qquad $^{2}$LISN, Universit\'e Paris-Saclay}\\[2pt]
{\tt\small simon.coessens@proton.me, akash.malhotra@lisn.fr, seghouani@lisn.fr}}

\begin{document}
\maketitle
\begin{abstract}
Generating a 360$^\circ$ panorama from one or more input images requires synthesising the unseen part of the scene while keeping the visible content consistent. Existing methods adapt diffusion models fine-tuned on panoramic image datasets and are restricted to a single input image at a fixed field of view. A different family, pose-conditioned diffusion models, is trained on far larger video and scene-level data and produces views that remain consistent across viewpoints. This matches what panorama generation requires, yet no prior work evaluates them as panorama generators. In this paper, we investigate how to repurpose off-the-shelf pose-conditioned diffusion models for panorama generation. We compare four such pre-trained models, Stable Virtual Camera (SEVA), Lyra 2.0, Gen3C and ViewCrafter, and identify SEVA as the most suitable backbone for panorama generation. To aggregate the frames produced by the chosen backbone into a coherent 360$^\circ$ panorama, we compare classical multi-band blending with a hashgrid stitcher trained under a perceptual objective, and find that multi-band remains a strong baseline. To assess the multi-image regime, where existing single-image panorama generation methods break down, we also introduce a multi-view panorama generation benchmark. On the standard single-image panorama generation benchmark our pipeline outperforms the strongest existing method, CubeDiff, on SUN360 (FID 21.1 vs. 27.4) and remains competitive with it on Laval Indoor across FID, KID and CLIP-FID. On our multi-view benchmark, our pipeline reconstructs the reference panoramas with an FID of $62.4$ under a horizon-band crop protocol.
\end{abstract}

\section{Introduction}
\label{sec:introduction}

Panoramas cover the full horizontal and vertical field of view (FoV) from a single viewpoint and are increasingly used in virtual reality and immersive content~\cite{da2024geometry}. Capturing one requires a dedicated 360° camera or a careful multi-shot sweep.

\begin{figure*}[!t]
  \centering
  \small
  \setlength{\fboxrule}{0.2pt}
  \setlength{\fboxsep}{0pt}

  \begin{minipage}[c]{0.195\linewidth}
    \centering
    \fbox{\includegraphics[width=\linewidth]{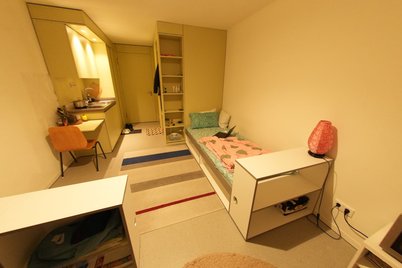}}\\[1pt]
    \fbox{\includegraphics[width=\linewidth]{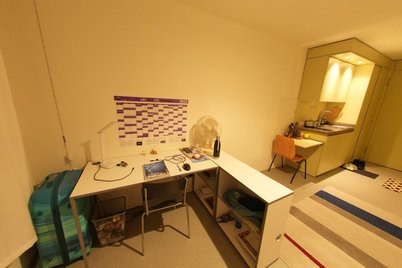}}\\[1pt]
    \fbox{\includegraphics[width=\linewidth]{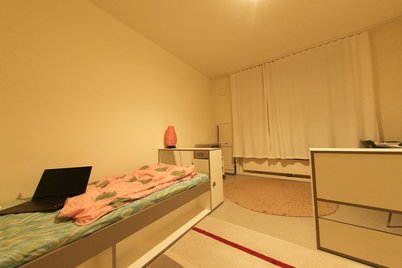}}\\[1pt]
    {\color{gray50}\scriptsize \emph{Three multi-view input images}}
  \end{minipage}\hfill
  \begin{minipage}[c]{0.78\linewidth}
    \centering
    \fbox{\includegraphics[width=\linewidth]{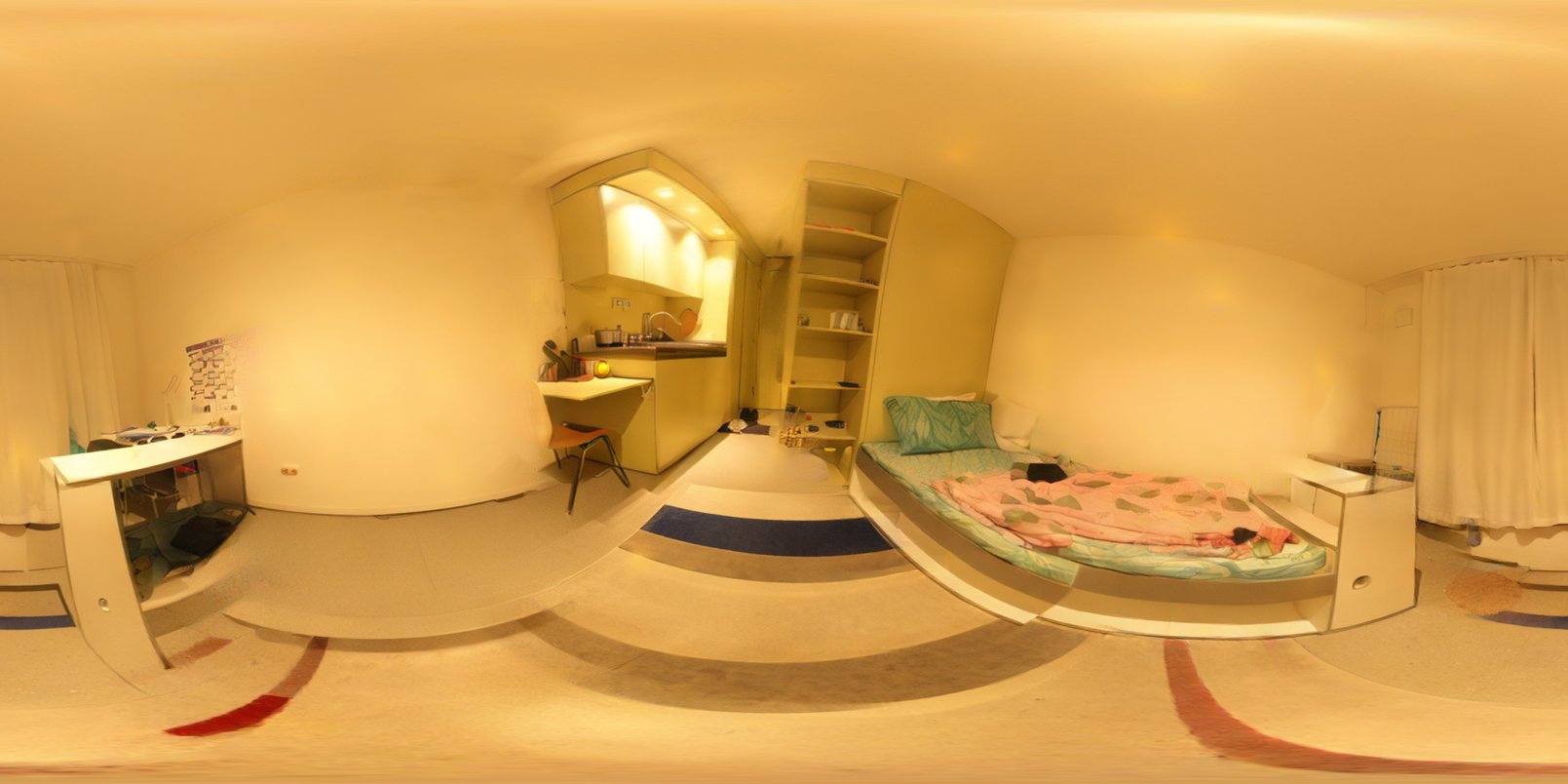}}\\[1pt]
    {\color{gray50}\scriptsize \emph{Generated 360° panorama}}
  \end{minipage}

  \vspace{2pt}
  \caption{\textbf{Multi-view panorama generation (novel setting).} Three arbitrarily-posed images from ScanNet++~\cite{yeshwanthliu2023scannetpp} (left) are jointly fused into a single 360° panorama (right) by the SEVA-based pipeline studied here, a regime no existing panorama-specific method addresses. Fig.~\ref{fig:comparison_image_only} shows a single-image example.}
  \label{fig:main}
\end{figure*}

Current panorama generators adapt pre-trained image diffusion models, and they inherit constraints from that choice. CubeDiff~\cite{kalischek_cubediff_2025} produces high-quality results but is fine-tuned for one fixed input configuration. Its conditioning image must be a cubemap face, a 90° FoV view aligned with the cube axes, and inputs with another FoV or an arbitrary pose fall outside its training regime. CubeDiff and outpainting methods such as PanoDiffusion~\cite{wu_panodiffusion_2024} further assume that all input views share a single camera centre, which rules out multi-view captures taken from different locations. These methods are also trained on relatively small panoramic datasets. The fixed input configuration and the single camera centre together limit their use on real-world captures.

Arbitrary poses and multiple inputs are what pose-conditioned diffusion models are built for. Models such as Stable Virtual Camera (SEVA)~\cite{jensen_stable_2025}, EscherNet~\cite{kong_eschernet_2024}, and ViewCrafter~\cite{yu_viewcrafter_2024}, together with recent video-diffusion world models such as Lyra 2.0~\cite{lyra2_2026} and Gen3C~\cite{ren_gen3c_2025}, are trained on far larger and more diverse data than panoramic datasets and learn to keep scene content consistent across changing viewpoints. Many of them accept multiple input images at arbitrary poses and intrinsics. Whether they can serve as panorama generators has not been studied systematically.

This paper presents that study. We select four publicly available backbones that span the two families of pose-conditioned diffusion models. SEVA is an image-diffusion model trained for novel-view synthesis, and Lyra 2.0, Gen3C, and ViewCrafter are video-diffusion models. We evaluate all four on a 360° horizon orbit along two axes. The first is per-frame quality, measured with Fréchet Inception Distance (FID) and Kernel Inception Distance (KID). The second is long-horizon trajectory fidelity: whether the generated frames still follow the requested camera orbit and remain anchored to the input scene after a full 360° rotation. The two axes disagree. The video-diffusion models produce the sharpest frames but drift away from the input scene over the course of the orbit. SEVA scores lower on per-frame quality yet is the only backbone that completes the full 360° orbit without drifting. We therefore adopt SEVA as the working backbone and place it inside a fine-tuning-free pipeline that fuses its synthesised views into an equirectangular panorama.

The final stage of that pipeline fuses the generated views into the panorama. We compare classical multi-band blending with a hashgrid stitcher that represents the whole panorama as one continuous function from ray direction to colour, inspired by Neural Light Spheres~\cite{chugunov_neural_2024}. The generated views differ from each other by pixel-wise stochastic variations and pixel losses average these into blur, so the stitcher uses a perceptual-dominant objective. On the standard single-image benchmark both stitchers perform comparably and multi-band remains a strong baseline.

Existing panorama benchmarks evaluate a single input image only, so they cannot measure the multi-view regime that pose-conditioned models make possible. We therefore introduce a multi-view panorama generation benchmark built on ScanNet++~\cite{yeshwanthliu2023scannetpp}. Each task instance provides several images of one scene taken from arbitrary viewpoints and asks for a 360° equirectangular panorama anchored to that scene. ScanNet++ suits this purpose because each scene comes with many posed DSLR images, from which a reference panorama can be rendered. No existing panorama generation method supports this setting.

In summary, our contributions are:
\begin{enumerate}
  \item A systematic comparison of pose-conditioned diffusion models as backbones for 360° panorama generation, benchmarking SEVA, Lyra 2.0, ViewCrafter, and Gen3C on both per-frame quality and long-horizon trajectory fidelity.
  \item A fine-tuning-free pipeline that turns a pose-conditioned diffusion model into a 360° panorama generator. It accepts one or several input images at arbitrary FoV and poses, which no panorama-specific method supports, and competes with fine-tuned panorama generators without any panoramic training.
  \item A multi-view panorama benchmark on ScanNet++ that evaluates generators from multiple input views, which no existing method supports.
\end{enumerate}

\section{Related Work}
\label{sec:related-work}

We build on previous work in panorama generation, pose-conditioned diffusion models, classical image stitching, and neural scene representations.

\subsection{Panorama Generation}
Panorama generation can be broadly divided into \emph{Text-to-Panorama}~\cite{chen_text2light_2023,feng_diffusion360_2023,wang2023customizing360degreepanoramastexttoimage,zhang_panfusiontaming_2024} and \emph{Image-to-Panorama}~\cite{Dastjerdi_2022,wu_panodiffusion_2024,kalischek_cubediff_2025,zheng_panorama_2025}. Most existing methods fine-tune Stable Diffusion~\cite{rombach_high-resolution_2022} to predict an equirectangular panorama via progressive outpainting or multiview generation, but these strategies often produce noticeable geometric distortions~\cite{zheng_panorama_2025}. CubeDiff~\cite{kalischek_cubediff_2025} alleviates these artifacts by generating the six perspective faces of a cubemap, better matching the inductive biases of the pretrained model. MVDiffusion~\cite{tang_mvdiffusion_2023} generates eight perspective views using correspondence-aware attention. All of these models are trained for one fixed input configuration: a single image at a fixed FoV, taken from the camera centre of the panorama. Inputs with another FoV, an arbitrary pose, or several views from different positions fall outside their training regime, which limits their use on real-world captures.

\subsection{Pose-Conditioned Diffusion Models}
Pose-conditioned diffusion models produce target views from input images and queried camera poses. They divide into object-centric and scene-level approaches. Object-centric methods such as Zero-1-to-3~\cite{liu_zero1to3_2023} and Zero123++~\cite{shi_zero123plus_2023} synthesise novel views of isolated objects but struggle with scenes.

Scene-level models are more relevant for panorama generation. EscherNet~\cite{kong_eschernet_2024} introduces a relative camera positional encoding that scales to many target views. Stable Virtual Camera (SEVA)~\cite{jensen_stable_2025} is a generalist camera-controllable diffusion model trained on the image-to-view objective. It accepts an arbitrary number of input images with unrestricted camera intrinsics and extrinsics, and performs well across novel-view synthesis benchmarks. 

A separate family of scene-level backbones builds on pretrained \emph{video-diffusion} models. ViewCrafter~\cite{yu_viewcrafter_2024} targets novel view synthesis, Gen3C~\cite{ren_gen3c_2025} adds 3D-cache point-cloud conditioning for stronger geometric consistency, and Lyra 2.0~\cite{lyra2_2026} is a video-diffusion-based world model. CAT3D~\cite{gao_cat3d_2024} occupies a similar scene-level niche on the image-diffusion side. None of these models is designed for panorama generation, yet they provide the camera control and multi-view coherence the task requires. We therefore evaluate how well they transfer to a long-horizon 360$^\circ$ orbit, with particular attention to how the image-diffusion and video-diffusion families differ in this setting.

\subsection{Image Stitching and Neural Scene Representations}
\label{sec:related-stitching}
Classical stitching pipelines align overlapping inputs via SIFT~\cite{lowe_distinctive_2004} and RANSAC~\cite{fischler_ransac_1981}, then fuse them with multi-band blending~\cite{burt1983multiresolution}. Brown and Lowe~\cite{brown_automatic_2007} combined these components into the fully automatic stitcher that OpenCV~\cite{opencv_stitcher} and Hugin~\cite{hugin} still use today. We use multi-band blending as our baseline fusion method.

Neural scene representations offer a continuous alternative. NeRF~\cite{mildenhall_nerf_2020} fits a radiance field to posed images, and InstantNGP~\cite{muller_instant_2022} makes the fit fast with a multiresolution hash encoding. Neural Light Spheres (NLS)~\cite{chugunov_neural_2024} fits a hashgrid on the viewing sphere to a handheld panoramic video sweep and absorbs parallax and lens distortion with a per-frame ray offset. Our stitcher takes the spherical parameterisation from this work and changes the objective so that it works on generated inputs (Section~\ref{sec:method-stitching}).

\section{Method}
\label{sec:method}

\begin{figure*}[!htbp]
  \centering
  \includegraphics[width=0.95\linewidth]{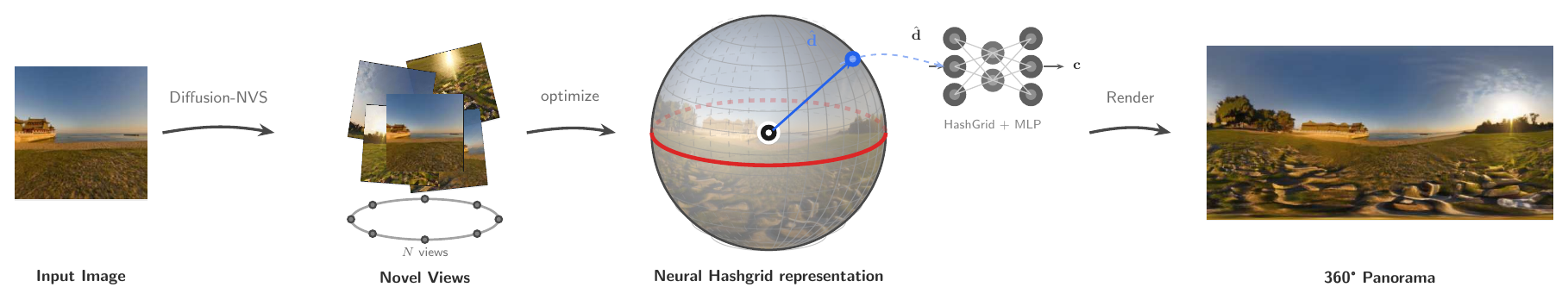}
  \vspace{4pt}
  \caption{\textbf{Method overview.} Given one or more input images with arbitrary FoV and camera poses, a pose-conditioned diffusion model generates $N$ novel views along a 360$^\circ$ camera trajectory. The views are stitched into an equirectangular panorama with multi-band blending or, as shown here, with the hashgrid stitcher: a multiresolution hash encoding maps each viewing direction $\hat{\mathbf{d}}$ to a feature and a small MLP decodes it to a colour $\mathbf{c}$, trained under a perceptual-dominant loss.}
  \label{fig:pipeline}
\end{figure*}

We propose a fine-tuning-free pipeline that maps one or more input views with arbitrary FoV and camera poses into a 360$^\circ$ equirectangular panorama (Figure~\ref{fig:pipeline}). The pipeline has three stages. We first plan a camera trajectory, then synthesise the views along it with a pre-trained pose-conditioned diffusion model, and finally stitch the generated views into a 360$^\circ$ panorama.

In our framework, trajectory planning samples a fixed set of target views on a 360$^\circ$ orbit around the input camera (supplementary Appendix~\ref{sec:appendix-trajectory-spec}). View synthesis runs SEVA~\cite{jensen_stable_2025} in its native image-to-image mode, which we select on the basis of the trajectory-fidelity comparison in Section~\ref{sec:exp-trajectory}. For stitching we compare classical multi-band blending with a hashgrid stitcher inspired by Neural Light Spheres~\cite{chugunov_neural_2024} and trained under a perceptual-dominant loss (Section~\ref{sec:method-stitching}).

\subsection{Camera Trajectory}
\label{sec:method-trajectory}

We define the target trajectory analytically. For a single input image this needs neither panoramic ground truth nor external pose estimation. We sample a fixed set of $K$ target cameras in azimuth-pitch rings around the input view, where $K$ is the backbone's context window (21 for SEVA). Supplementary Appendix~\ref{sec:appendix-trajectory-spec} specifies the exact configuration (ring count, pitch angles, samples per ring, FoV) and supplementary Appendix~\ref{sec:appendix-single-gallery} shows generated frames along the orbit. We co-locate all cameras at the scene centre, so the generator is queried under pure rotation with no translation.

For a \emph{single-view input} we place the scene centre at the input camera position and generate the trajectory from that anchor. For a \emph{multi-view input} of $N$ images we generate the remaining $K-N$ views from the same layout, anchored to the input cameras, and we choose the scene centre freely at the location from which the panorama is to be rendered. When input poses are unavailable, any SfM or pose-estimation method can recover them, e.g.\ DUSt3R~\cite{wang_dust3r_2024}.

\subsection{View Synthesis}
\label{sec:method-synthesis}

We render each camera in the trajectory with the pose-conditioned diffusion model, producing one image per queried view. SEVA accepts an arbitrary number of posed input images and generates the remaining target views in a single forward pass. We fix the sampling hyperparameters by a joint sweep over 100 SUN360 and 100 Laval Indoor scenes (supplementary Appendix~\ref{sec:appendix-seva-hparams}). Of the four backbones surveyed (SEVA, ViewCrafter, Gen3C, Lyra~2.0), only SEVA produces frames that stay consistent with the input scene across a full 360$^\circ$ orbit, whereas the video-diffusion models drift from the input as the camera rotates away. The stitcher receives a set of (image, pose, intrinsics) tuples, so any pose-conditioned model with the same interface can replace SEVA.

\subsection{Stitching}
\label{sec:method-stitching}

We stitch the generated views into a single equirectangular panorama with one of two methods. Classical multi-band blending serves as the baseline, and the perceptual hashgrid stitcher targets the failure mode of pixel-wise losses on diffusion-sampled inputs.

\paragraph{Baseline multi-band blending.} We project the generated views onto the equirectangular sphere using their known poses and intrinsics, and merge the overlapping regions with multi-band blending~\cite{burt1983multiresolution} following the standard automatic-stitching pipeline~\cite{brown_automatic_2007}. Because the camera poses are known by construction, no SIFT/RANSAC alignment step is needed, and the same per-frame rotation refinement used by the hashgrid stitcher (below) absorbs residual pose error.

\paragraph{Perceptual hashgrid stitcher.}
The second stitcher fits one continuous panorama to all generated views. The panorama is a function on the viewing sphere: a multiresolution hash encoding~\cite{muller_instant_2022} maps the ray direction to features and a small MLP maps those to colour (Eq.~\ref{eq:hashgrid}). This spherical parameterisation is inspired by Neural Light Spheres~\cite{chugunov_neural_2024}, which fits handheld panoramic video. Our setting is simpler in one respect and harder in another. It is simpler because all generated views share one optical centre, so there is no parallax to model and no need for a per-frame ray offset. A per-frame rotation is the only pose correction required. It is harder because the views are diffusion-generated. Overlap between views is normal in any stitching problem, but here each view is a sample conditioned on its pose, so two overlapping views can disagree in content rather than only in measurement noise. A pixel-wise loss is the right choice for real frames but on generated views it converges to the mean of the disagreeing samples, and that mean is blur (Section~\ref{sec:exp-ablation}, supplementary Appendix~\ref{sec:theory}). We therefore optimise a perceptual-dominant objective (Eq.~\ref{eq:loss}). This change is what makes a neural stitcher usable on generated inputs at all.

Concretely, the panorama is the network
\begin{equation}
\hat{\mathbf{c}}(\hat{\mathbf{d}}) \;=\; \mathrm{MLP}\!\left(\,\mathrm{HashEnc}(\hat{\mathbf{d}})\,\right), \qquad \hat{\mathbf{d}}\in\mathcal{S}^2,
\label{eq:hashgrid}
\end{equation}
which maps a unit ray direction $\hat{\mathbf{d}}=(x,y,z)$ to an RGB colour $\hat{\mathbf{c}}\in\mathbb{R}^3$. $\mathrm{HashEnc}$ lifts the direction to a multiresolution feature~\cite{muller_instant_2022}: $L$ virtual grids of increasing resolution on the sphere, each backed by a hash table of learnable $F$-dimensional features that are trilinearly interpolated and concatenated. We encode 3D unit-sphere coordinates rather than spherical angles to avoid the pole singularities~\cite{chugunov_neural_2024}. Grid resolutions and table sizes are in supplementary Appendix~\ref{sec:appendix-ablation}.

The composite objective is
\begin{equation}
\mathcal{L}_{\mathrm{stitch}} \;=\; \lambda_1 \mathcal{L}_1 \;+\; \lambda_2 \mathcal{L}_{\mathrm{DSSIM}} \;+\; \lambda_3 \mathcal{L}_{\mathrm{LPIPS}},
\label{eq:loss}
\end{equation}
with $\lambda_1 = \lambda_2 = 1$ and $\lambda_3 = 3$. The $\mathcal{L}_1$ term anchors mean colour, the structural dissimilarity term $\mathcal{L}_{\mathrm{DSSIM}}$, derived from the structural similarity index (SSIM)~\cite{wang_ssim_2004}, encourages local structural agreement, and $\mathcal{L}_{\mathrm{LPIPS}}$ enforces perceptual similarity through the multi-layer activations of a pretrained convolutional network~\cite{zhang_lpips_2018}, whose spatial pooling decouples \emph{presence} of texture from its \emph{exact spatial location}. The loss therefore penalises missing texture strongly but tolerates small positional jitter, which is exactly the disagreement that diffusion-generated views exhibit and that pixel losses average into blur. The relative weight $\lambda_3$ is ablated together with the other components in Section~\ref{sec:exp-ablation}. The perceptual loss does not resolve genuinely contradictory content between views, such as a blue feature in one view and a red feature at the same location in another. In such cases an echo-like artefact may remain. The dominant failure mode still shifts from a global low-pass blur to localised disagreement, which is preferable for panorama assembly and is quantified in Section~\ref{sec:exp-ablation}.

We absorb residual pose error by jointly optimising a per-frame rotation quaternion $\mathbf{q}_i$ with the hashgrid parameters, a standard recipe in neural-field reconstruction~\cite{lin_barf_2021}. The learned corrections stay below one degree. We activate the finer hashgrid levels progressively with a smoothstep mask, following the level-of-detail (LoD) schedule of~\cite{muller_instant_2022}, so that coarse structure settles before fine texture is fitted. Each iteration draws a random crop from a random view and minimises Eq.~\ref{eq:loss} over hashgrid, MLP, and pose parameters. Training takes $3{,}000$--$15{,}000$ steps on a single GPU (under one minute at the default $3{,}000$ steps). We then render the panorama to an equirectangular grid by evaluating $\hat{\mathbf{c}}(\hat{\mathbf{d}})$ at every pixel direction.

The pipeline output is a 360$^\circ$ equirectangular panorama anchored to the input view(s), supporting any input configuration the backbone supports: single images at arbitrary FoV (Figure~\ref{fig:comparison_image_only}) or multi-view inputs at arbitrary positions (Figure~\ref{fig:main}). The multi-view setting, not supported by existing panorama-specific methods, is evaluated in Section~\ref{sec:exp-multiview}.

\section{Experimental Setup}
\label{sec:experiments}

We first fix the two design choices of the pipeline, the backbone and the stitching loss, and then evaluate the resulting pipeline against published methods on the standard single-image benchmark and on a new multi-view benchmark. This section defines the four protocols and Section~\ref{sec:results} reports the results.

\subsection{Backbone study}
\label{sec:setup-trajectory}

A pose-conditioned diffusion model is only useful as a panorama backbone if it actually follows the queried camera trajectory: frames that are individually plausible but generated from a drifted internal trajectory cannot be stitched into a coherent panorama. We therefore compare four backbones on a single canonical trajectory. We evaluate on 100 scenes, 50 from SUN360 and 50 from Laval Indoor. For every scene we render the same in-place 360$^\circ$ yaw orbit (no translation) with each of the four backbones: \textbf{SEVA}~\cite{jensen_stable_2025}, the image-diffusion model, and \textbf{ViewCrafter}~\cite{yu_viewcrafter_2024}, \textbf{Gen3C}~\cite{ren_gen3c_2025}, and \textbf{Lyra 2.0}~\cite{lyra2_2026}, the three video-diffusion models. Each backbone runs at its native resolution and frame count. We compare them on a common set of rectilinear crops at fixed reference yaws, with the ground-truth crops rendered from the source panoramas at the same yaws (exact protocol in supplementary Appendix~\ref{sec:appendix-trajectory-qual}).

We report two complementary metrics. \emph{Frame quality} is FID and KID~\cite{heusel_gans_2017,binkowski_demystifying_2018} over all paired (generated, ground-truth) crops per backbone. \emph{Long-horizon drift} measures loop closure: a 360$^\circ$ orbit returns the camera to the input view, so drift appears as a gap between the late-orbit frame and the input. We compute SSIM and hue-saturation-value (HSV) histogram correlation between the late-orbit frame ($\sim$309$^\circ$) and its ground-truth frame, normalised by the same quantities at the input yaw, so that $1.0$ means no drift (supplementary Appendix~\ref{sec:appendix-trajectory-qual}).

\subsection{Loss ablation}
\label{sec:setup-ablation}

The stitching objective determines how the stitcher resolves disagreement between overlapping generated views: a pixel-level loss is minimised by averaging the conflicting pixels, which blurs the regions where the views disagree, whereas a perceptual loss compares images in the feature space of a pretrained convolutional network~\cite{zhang_lpips_2018} and is not minimised by averaging. We ablate the loss configuration of Eq.~\ref{eq:loss} on a held-out subset of 50 Laval Indoor and 50 SUN360 scenes and report peak signal-to-noise ratio (PSNR), SSIM, and FID. The remaining stitcher ablations (pose refinement, LoD annealing, hashgrid per-level scale $b$, and training budget) and the full protocol are in supplementary Appendix~\ref{sec:appendix-ablation}.

\subsection{Single-image panorama benchmark}
\label{sec:setup-single}

We follow the protocol of CubeDiff~\cite{kalischek_cubediff_2025}: a 360$^\circ$ equirectangular panorama is generated from the central-FoV crop of a ground-truth panorama and the generated distribution is compared with the dataset distribution, on 1000 SUN360 and 2202 Laval Indoor panoramas. For each generated panorama we extract 10 random rectilinear 90$^\circ$ crops with latitude within $\pm 45^\circ$, matching the evaluation crops of CubeDiff, and report FID and KID on Inception-V3 features together with CLIP-FID on CLIP~\cite{radford2021clip} ViT-B/32 features. We evaluate both stitchers, the multi-band baseline and the hashgrid stitcher, on the SEVA backbone (selected in Section~\ref{sec:exp-trajectory}), with stitcher hyperparameters taken from the ablation sweeps of supplementary Appendix~\ref{sec:appendix-ablation} and retrained on the full datasets.

\subsection{Multi-view panorama benchmark}
\label{sec:setup-multiview}

Existing panorama benchmarks evaluate only the single-image setting, whereas pose-conditioned diffusion models accept input frames at arbitrary poses. We therefore introduce a multi-view panorama benchmark on ScanNet++~\cite{yeshwanthliu2023scannetpp}. Each of the 66 task instances provides three perspective DSLR frames captured at spatially distinct positions in a scene, selected manually to cover complementary viewing directions, and the pipeline produces a $2048{\times}1024$ equirectangular panorama anchored to a held-out camera in the same scene. ScanNet++ contains no ground-truth panoramas, so we fit a NeRFacto~\cite{tancik2023nerfstudio} radiance field per scene from the full image set and render the reference panorama at a hand-picked anchor camera. These renders blur and stretch toward the poles, where DSLR coverage is thinnest, so the reference is noisy rather than clean ground truth. No existing panorama-specific method supports this input configuration, so we report our pipeline in isolation.

The synthesised panorama is anchored to a pose predicted by SEVA from the three inputs, which need not coincide with the reference anchor. Small viewpoint offsets shift content laterally in the equirectangular image without changing what is depicted, so pixel-aligned metrics such as PSNR and LPIPS would underestimate synthesis quality. We therefore report a dataset-level FID between $660$ predicted and $660$ reference perspective crops sampled along the horizon ($10$ views per panorama at $36^\circ$ yaw increments, $90^\circ$ FoV), which also avoids the polar regions where the reference is unreliable, complemented by per-scene CLIP~\cite{radford2021clip} (ViT-H/14, LAION-2B) and DINOv2~\cite{oquab2023dinov2} (ViT-B/14 CLS token) cosine similarities on the whole equirectangular image, aggregated as mean$\,\pm\,$std over the 66 scenes. Supplementary Appendix~\ref{sec:appendix-multiview} gives the full protocol.

\section{Results}
\label{sec:results}

\begin{table}[t]
  \centering
  \scriptsize
  \setlength{\tabcolsep}{3pt}
  \renewcommand{\arraystretch}{1.0}
  \caption{\textbf{Trajectory fidelity and frame quality on a 360$^\circ$ horizon orbit} (100 scenes, 7 yaws per scene). KID is $\mu\!\pm\!\sigma$ over 10 bootstrap subsets. SSIM-recov / hist-recov are per-scene ratios of late-orbit similarity ($\sim\!309^\circ$) to input-yaw similarity, aggregated $\mu\!\pm\!\sigma$ across scenes (1.0 = no drift). Bold = best per column. The frame-quality and drift rankings invert: video-diffusion backbones produce the cleanest frames but drift the fastest.}
  \label{tab:trajectory-fidelity}
  \vspace{4pt}
  \begin{tabular}{@{}l@{\hspace{4pt}}cc@{\hspace{6pt}}cc@{}}
    \toprule
     & \multicolumn{2}{c}{\textbf{Frame quality}} & \multicolumn{2}{c}{\textbf{Long-horizon drift}} \\
     & \multicolumn{2}{c}{700 frames / backbone} & \multicolumn{2}{c}{100 scenes / backbone} \\
    \cmidrule(lr){2-3} \cmidrule(lr){4-5}
    Backbone & FID $\downarrow$ & KID $\times 10^{2}$ $\downarrow$ & SSIM-rec.\ $\uparrow$ & hist-rec.\ $\uparrow$ \\
    \midrule
    Lyra 2.0~\cite{lyra2_2026}                         & $\mathbf{63.9}$  & $0.70\!\pm\!0.20$           & $0.51\!\pm\!0.18$          & $0.45\!\pm\!0.26$ \\
    ViewCrafter~\cite{yu_viewcrafter_2024}             & $66.2$           & $\mathbf{0.48\!\pm\!0.20}$  & $0.52\!\pm\!0.16$          & $0.43\!\pm\!0.24$ \\
    Gen3C~\cite{ren_gen3c_2025}                        & $98.8$           & $3.91\!\pm\!0.53$           & $0.53\!\pm\!0.15$          & $0.67\!\pm\!0.20$ \\
    \textbf{SEVA}~\cite{jensen_stable_2025}            & $73.7$           & $1.01\!\pm\!0.25$           & $\mathbf{0.97\!\pm\!0.17}$ & $\mathbf{0.75\!\pm\!0.22}$ \\
    \bottomrule
  \end{tabular}
\end{table}

\begin{table}[!t]
  \centering
  \scriptsize
  \setlength{\tabcolsep}{3pt}
  \renewcommand{\arraystretch}{1.0}
  \caption{\textbf{Loss-function ablation} (Eq.~\ref{eq:loss}). Pixel-only and pixel+structural losses yield high PSNR/SSIM but the worst FID; adding LPIPS sharply improves FID with negligible PSNR cost. We adopt $\lambda_1\!=\!\lambda_2\!=\!1$, $\lambda_3\!=\!3$. Bold = best per column.}
  \label{tab:loss-ablation}
  \vspace{4pt}
  \begin{tabular}{@{}lcccccc@{}}
    \toprule
    & \multicolumn{3}{c}{\textbf{Laval Indoor}} & \multicolumn{3}{c}{\textbf{SUN360}} \\
    \cmidrule(lr){2-4} \cmidrule(lr){5-7}
    \textbf{Loss configuration} & PSNR$\uparrow$ & SSIM$\uparrow$ & FID$\downarrow$ & PSNR$\uparrow$ & SSIM$\uparrow$ & FID$\downarrow$ \\
    \midrule
    L1 only       & \textbf{24.28} & \textbf{0.941} & 212.8 & 19.53 & 0.877 & 235.3 \\
    L1 + DSSIM    & 23.91 & 0.938 & 223.5 & 19.17 & 0.873 & 242.3 \\
    \midrule
    \,+ LPIPS ($\lambda_3{=}1$) & 24.24 & 0.941 & 138.1 & \textbf{19.55} & \textbf{0.880} & 174.2 \\
    \,+ LPIPS ($\lambda_3{=}2$) & 24.05 & 0.939 & 133.7 & 19.49 & 0.877 & 171.9 \\
    \,+ LPIPS ($\lambda_3{=}3$) & 23.72 & 0.936 & \textbf{133.0} & 19.44 & 0.876 & \textbf{171.6} \\
    \,+ LPIPS ($\lambda_3{=}4$) & 22.90 & 0.896 & 139.1 & 19.40 & 0.875 & 171.8 \\
    \bottomrule
  \end{tabular}
\end{table}

\begin{figure}[!t]
  \centering
  \setlength{\tabcolsep}{2pt}
  \renewcommand{\arraystretch}{1.0}

  \begin{tabular}{@{}c@{\hspace{4pt}}c@{\hspace{4pt}}c@{}}
    & \small Without LPIPS & \small With LPIPS ($\lambda_3{=}3$) \\[2pt]
    \hline
    \noalign{\vskip 3pt}

    \raisebox{2em}{\rotatebox{90}{\small Ex.\ 1}} &
    \begin{tikzpicture}
      \node[inner sep=0pt] (img) {\includegraphics[width=0.238\linewidth,trim={704 0 704 384},clip]{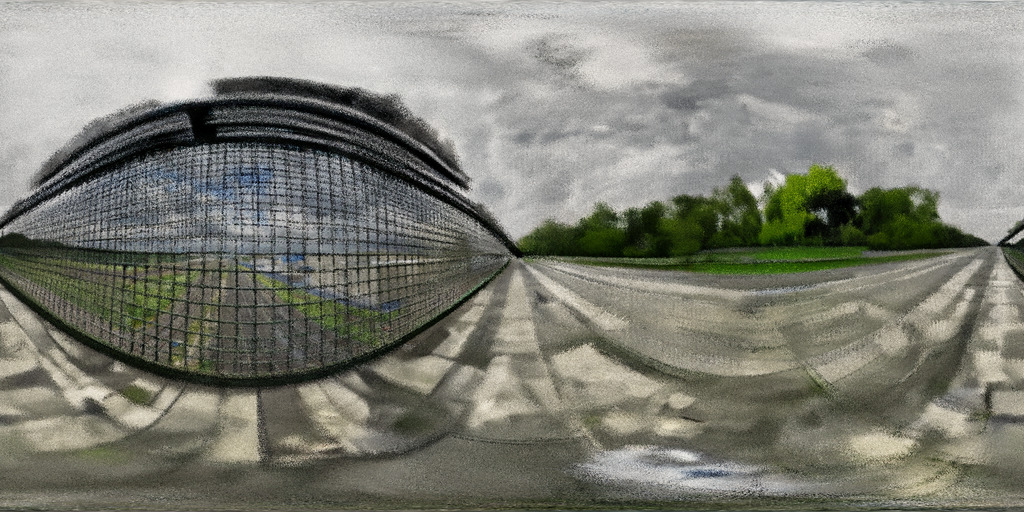}};
      \draw[zoomred,line width=0.8pt] ([xshift=0.012\linewidth,yshift=-0.077\linewidth]img.north west) rectangle ++(0.071\linewidth,-0.071\linewidth);
      \node[anchor=south east,inner sep=0pt] at ([xshift=-1pt,yshift=1pt]img.south east) {%
        \fbox{\includegraphics[width=0.107\linewidth,trim={740 220 1108 604},clip]{figures/loss_ablation_images/ex1_l1_ssim.jpg}}};
    \end{tikzpicture} &
    \begin{tikzpicture}
      \node[inner sep=0pt] (img) {\includegraphics[width=0.238\linewidth,trim={704 0 704 384},clip]{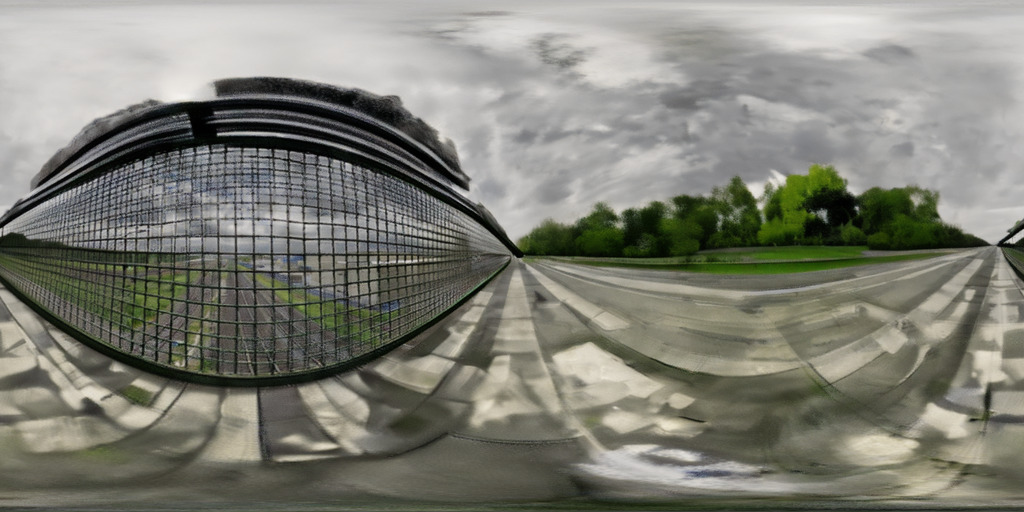}};
      \draw[zoomred,line width=0.8pt] ([xshift=0.012\linewidth,yshift=-0.077\linewidth]img.north west) rectangle ++(0.071\linewidth,-0.071\linewidth);
      \node[anchor=south east,inner sep=0pt] at ([xshift=-1pt,yshift=1pt]img.south east) {%
        \fbox{\includegraphics[width=0.107\linewidth,trim={740 220 1108 604},clip]{figures/loss_ablation_images/ex1_l1_lpips_ssim.jpg}}};
    \end{tikzpicture} \\
    & \scriptsize{L1 + DSSIM} & \scriptsize{L1 + DSSIM + LPIPS} \\[4pt]

    \raisebox{2em}{\rotatebox{90}{\small Ex.\ 2}} &
    \begin{tikzpicture}
      \node[inner sep=0pt] (img) {\includegraphics[width=0.238\linewidth,trim={704 0 704 384},clip]{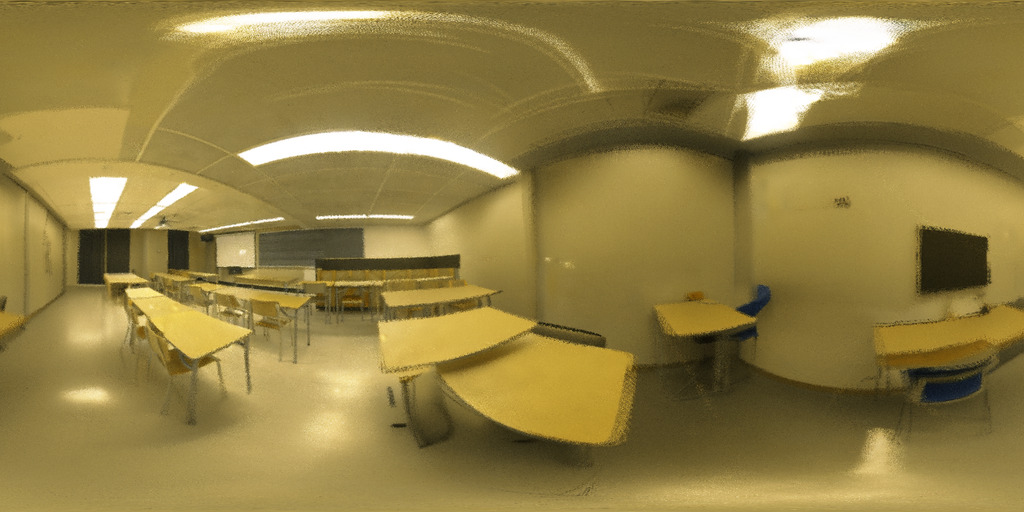}};
      \draw[zoomred,line width=0.8pt] ([xshift=0.012\linewidth,yshift=-0.077\linewidth]img.north west) rectangle ++(0.071\linewidth,-0.071\linewidth);
      \node[anchor=south east,inner sep=0pt] at ([xshift=-1pt,yshift=1pt]img.south east) {%
        \fbox{\includegraphics[width=0.107\linewidth,trim={740 220 1108 604},clip]{figures/loss_ablation_images/ex2_l1_ssim.jpg}}};
    \end{tikzpicture} &
    \begin{tikzpicture}
      \node[inner sep=0pt] (img) {\includegraphics[width=0.238\linewidth,trim={704 0 704 384},clip]{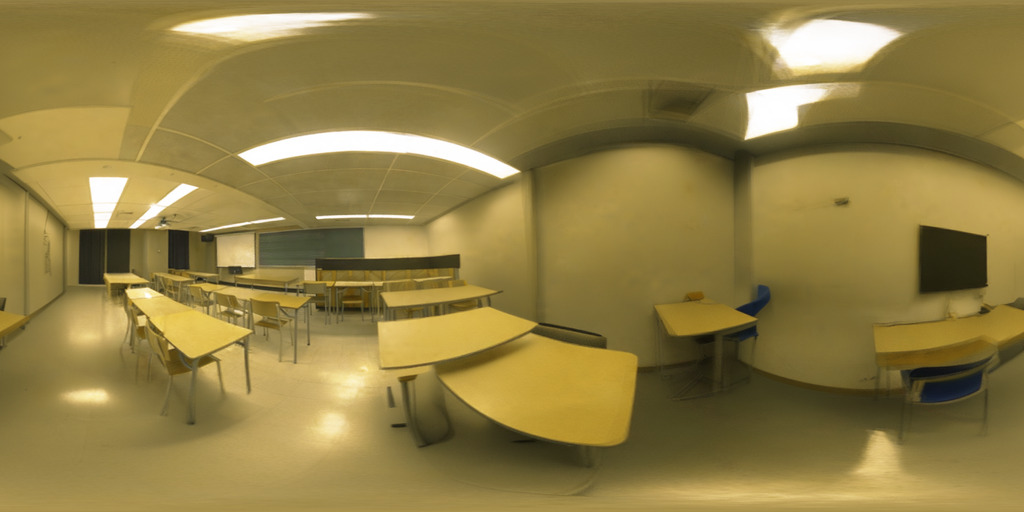}};
      \draw[zoomred,line width=0.8pt] ([xshift=0.012\linewidth,yshift=-0.077\linewidth]img.north west) rectangle ++(0.071\linewidth,-0.071\linewidth);
      \node[anchor=south east,inner sep=0pt] at ([xshift=-1pt,yshift=1pt]img.south east) {%
        \fbox{\includegraphics[width=0.107\linewidth,trim={740 220 1108 604},clip]{figures/loss_ablation_images/ex2_l1_lpips_ssim.jpg}}};
    \end{tikzpicture} \\
    & \scriptsize{L1 + DSSIM} & \scriptsize{L1 + DSSIM + LPIPS} \\
  \end{tabular}

  \vspace{4pt}
  \caption{\textbf{Qualitative loss-function ablation.} Two scenes shown without (left) and with (right) the LPIPS term. Without LPIPS, results exhibit perceptual artefacts despite high PSNR/SSIM; adding LPIPS preserves high-frequency detail and texture coherence.}
  \label{fig:loss-ablation}
\end{figure}

\begin{figure*}[!t]
    \centering
    \begin{minipage}[c][0.05\linewidth]{0.015\linewidth}
        \centering
        \tiny
        \phantom{\rotatebox{90}{Image-only}}
    \end{minipage}
    \begin{minipage}[c][0.1\linewidth]{0.03\linewidth}
        \centering
        \tiny
        \rotatebox{90}{PanoDiffusion}
    \end{minipage}
    \begin{minipage}[c]{\doublecomparisonwidth\linewidth}
        \centering
        \includegraphics[width=\linewidth, height=0.5\linewidth]{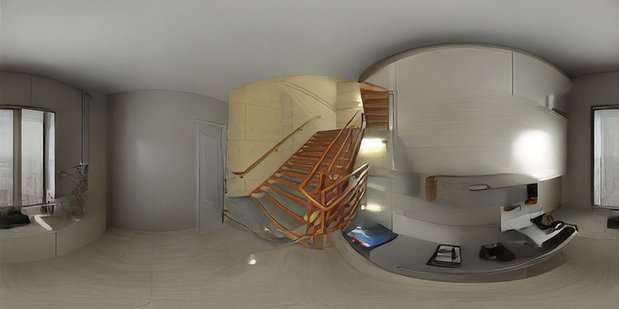}
    \end{minipage}
    \begin{minipage}[c]{\comparisonwidth\linewidth}
        \centering
        \includegraphics[width=\linewidth, height=\linewidth]{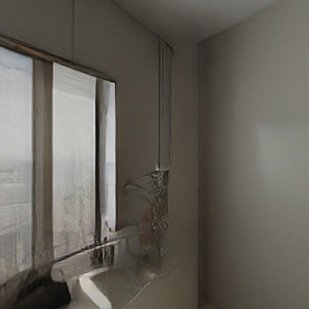}
    \end{minipage}
    \begin{minipage}[c]{\comparisonwidth\linewidth}
        \centering
        \includegraphics[width=\linewidth, height=\linewidth]{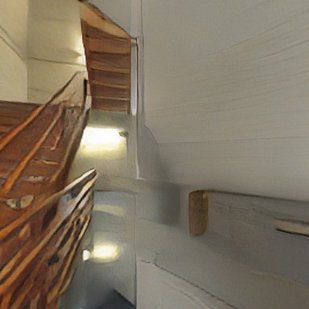}
    \end{minipage}\\[2pt]
    \rule[0.5ex]{0.66\linewidth}{0.5pt}\\[3pt]
    \begin{minipage}[c][0.05\linewidth]{0.015\linewidth}
        \centering
        \tiny
        \phantom{\rotatebox{90}{Image-only}}
    \end{minipage}
    \begin{minipage}[c][0.1\linewidth]{0.03\linewidth}
        \centering
        \tiny
        \rotatebox{90}{CubeDiff}
    \end{minipage}
    \begin{minipage}[c]{\doublecomparisonwidth\linewidth}
        \centering
        \includegraphics[width=\linewidth, height=0.5\linewidth]{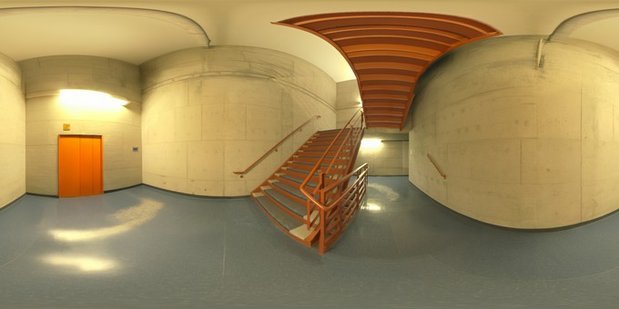}
    \end{minipage}
    \begin{minipage}[c]{\comparisonwidth\linewidth}
        \centering
        \includegraphics[width=\linewidth, height=\linewidth]{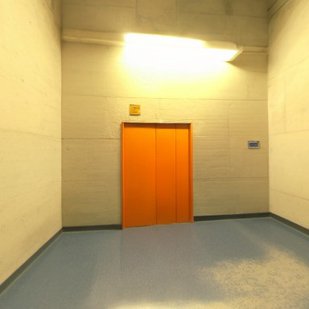}
    \end{minipage}
    \begin{minipage}[c]{\comparisonwidth\linewidth}
        \centering
        \includegraphics[width=\linewidth, height=\linewidth]{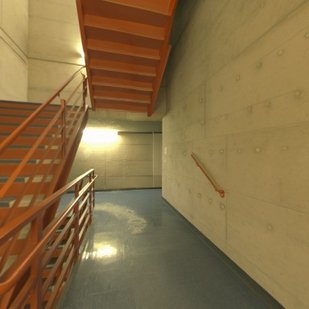}
    \end{minipage}\\[2pt]
    \rule[0.5ex]{0.66\linewidth}{0.5pt}\\[3pt]
    \begin{minipage}[c][0.05\linewidth]{0.015\linewidth}
      \centering\tiny
      \phantom{\rotatebox{90}{Image-only}}%
    \end{minipage}
    \begin{minipage}[c][0.1\linewidth]{0.03\linewidth}
      \centering\tiny
      \rotatebox{90}{\textbf{Ours}}%
    \end{minipage}
    \begin{minipage}[c]{\doublecomparisonwidth\linewidth}
      \centering
      \includegraphics[width=\linewidth, height=0.5\linewidth]{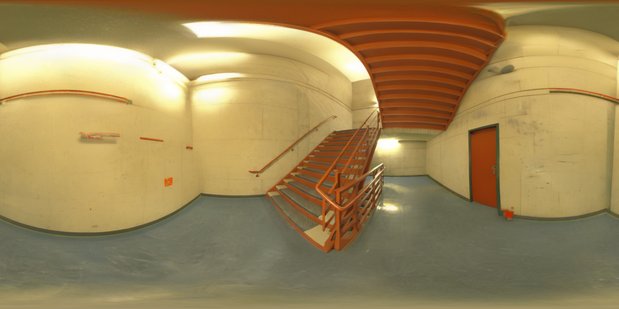}%
    \end{minipage}
    \begin{minipage}[c]{\comparisonwidth\linewidth}
      \centering
      \includegraphics[width=\linewidth,height=\linewidth]{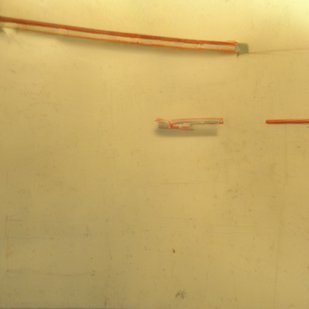}%
    \end{minipage}
    \begin{minipage}[c]{\comparisonwidth\linewidth}%
      \centering
      \includegraphics[width=\linewidth,height=\linewidth]{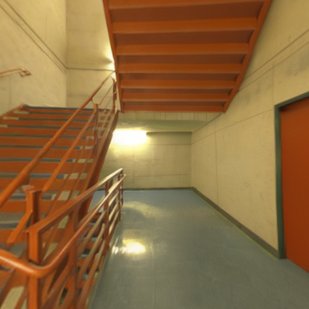}%
    \end{minipage}

    \vspace{4pt}
    \caption{Qualitative comparison in the single-image to panorama setting. We show the generated panorama (with the central 90$^\circ$ region corresponding to the input image) and two additional rectilinear views of synthesised regions. PanoDiffusion exhibits poor visual and geometric coherence, while the SEVA-based pipeline studied here (\textit{Ours}) preserves both consistency with the input and correct panoramic geometry. Baseline results are reproduced from CubeDiff~\cite{kalischek_cubediff_2025}. Additional scenes are shown in the supplementary material.}
    \label{fig:comparison_image_only}
\end{figure*}

\begin{figure*}[!t]
  \centering
  \setlength{\fboxrule}{0.2pt}\setlength{\fboxsep}{0pt}
  \setlength{\tabcolsep}{2pt}
  \renewcommand{\arraystretch}{1.0}
  \newlength{\panoW}\setlength{\panoW}{0.30\linewidth}
  \newlength{\panoH}\setlength{\panoH}{0.5\panoW}%
  \newlength{\inpW}\setlength{\inpW}{0.098\linewidth}
  \newlength{\inpH}\setlength{\inpH}{0.667\inpW}%
  \newcommand{\panoCell}[1]{\fbox{\parbox[c][\panoH][c]{\panoW}{\centering\includegraphics[width=\linewidth,height=\panoH]{#1}}}}
  \newcommand{\inpCell}[1]{\fbox{\parbox[c][\inpH][c]{\inpW}{\centering\includegraphics[width=\linewidth,height=\inpH]{#1}}}}
  \begin{tabular}{@{}*{3}{c@{\hspace{2pt}}}@{\hspace{8pt}}c@{\hspace{4pt}}c@{}}
    \multicolumn{3}{c@{\hspace{8pt}}}{\footnotesize\textbf{Three input DSLR frames}} & \footnotesize\textbf{NeRFacto reference} & \footnotesize\textbf{Ours} \\[1pt]
    \hline \noalign{\vskip 3pt}
    \multicolumn{5}{@{}l@{}}{\scriptsize\emph{Scene~1 (ScanNet++ \texttt{16c9bd2e1e}): bedroom}} \\[1pt]
    \inpCell{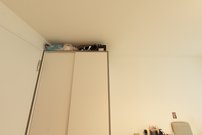} &
    \inpCell{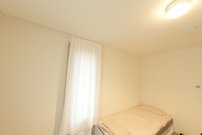} &
    \inpCell{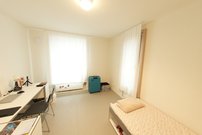} &
    \panoCell{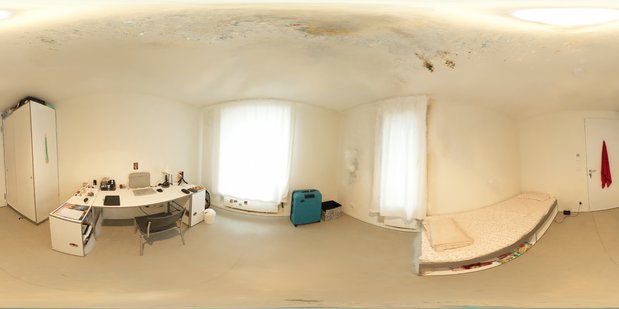} &
    \panoCell{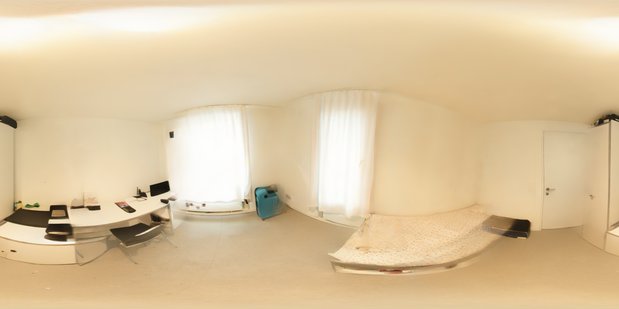} \\[4pt]
    \multicolumn{5}{@{}l@{}}{\scriptsize\emph{Scene~2 (ScanNet++ \texttt{712dc47104}): conference room}} \\[1pt]
    \inpCell{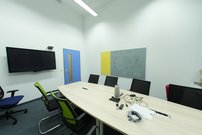} &
    \inpCell{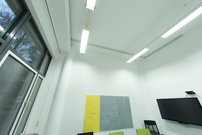} &
    \inpCell{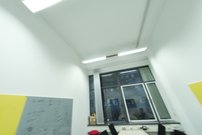} &
    \panoCell{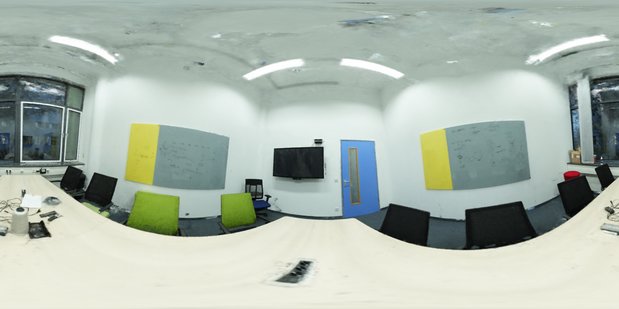} &
    \panoCell{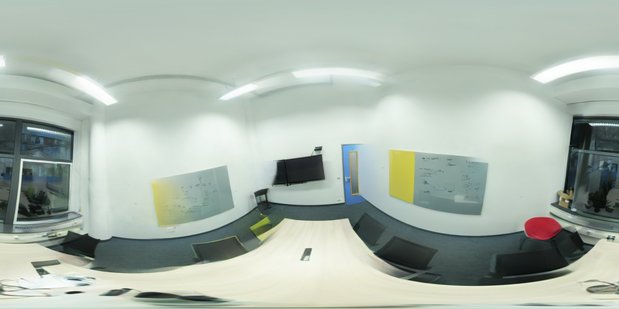} \\[4pt]
    \multicolumn{5}{@{}l@{}}{\scriptsize\emph{Scene~3 (ScanNet++ \texttt{08bbbdcc3d}): classroom}} \\[1pt]
    \inpCell{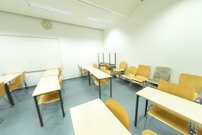} &
    \inpCell{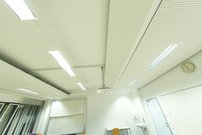} &
    \inpCell{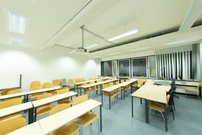} &
    \panoCell{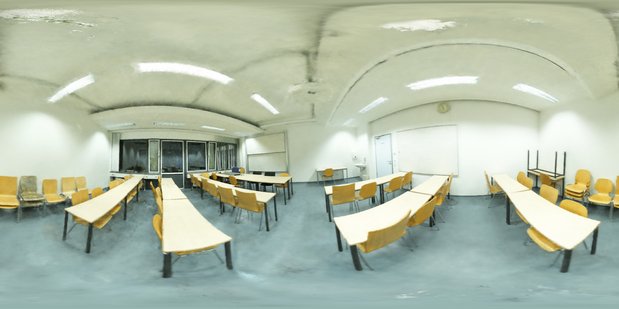} &
    \panoCell{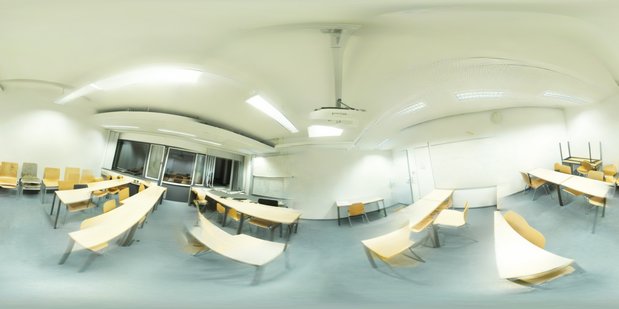} \\
  \end{tabular}
  \vspace{4pt}
  \caption{\textbf{Multi-view panorama qualitative results on ScanNet++.} Three scenes (bedroom, conference room, classroom). Left: three perspective DSLR input frames. Centre: NeRFacto~\cite{tancik2023nerfstudio} reference panorama. Right: panorama from our pipeline. The reference is itself noisy (pole stretching where DSLR coverage thins) and should be read as a noisy reference, not clean ground truth.}
  \label{fig:multiview-qual}
\end{figure*}

\subsection{Choosing the backbone}
\label{sec:exp-trajectory}

Table~\ref{tab:trajectory-fidelity} reports the two metrics, and their rankings invert. On FID and KID the video-diffusion backbones lead: Lyra 2.0 (FID $63.9$) and ViewCrafter ($66.2$) produce visually clean frames, while SEVA ($73.7$) and Gen3C ($98.8$) trail. Gen3C's frames are in fact noisy and carry hallucinated, locally inconsistent geometry, which Inception-feature FID separates from clean synthesis less sharply than the visible gap would suggest (Figure~\ref{fig:trajectory-frames} and supplementary Appendix~\ref{sec:appendix-trajectory-qual}). On long-horizon drift the order reverses. SEVA is the only backbone that completes the orbit without drift (SSIM-recov $0.97$, hist-recov $0.75$), whereas Lyra and ViewCrafter score $0.43$--$0.52$, so by the time the camera has revolved a full $360^\circ$ their late-orbit content has decoupled from the input scene. The per-yaw curves in supplementary Appendix~\ref{sec:appendix-trajectory-qual} (Figure~\ref{fig:trajectory-perfyaw}) show SEVA's similarity to ground truth dipping mid-orbit, where the back of the scene is hallucinated, and recovering near loop closure, while ViewCrafter and Lyra never recover.

The inversion follows from the training data. Video-diffusion models are trained on short clips dominated by small forward/backward translations, so under a full yaw they revert to that motion: Lyra 2.0 tracks the queried yaw on the first few frames and then dollies backward instead of continuing the rotation, and ViewCrafter barely rotates from the start (Figure~\ref{fig:trajectory-frames}). Gen3C stays scene-tethered in colour but distorts geometry across most yaws. In each case non-yaw motion accumulates and the late-orbit frame no longer corresponds to the queried azimuth. SEVA, trained on a single-shot input$\to$target-view objective, anchors every frame independently to the input image, so orbit length does not degrade scene identity. Because panorama generation requires every frame to compose into a single equirectangular image of one scene, we adopt SEVA as the backbone in the rest of the paper.

\subsection{Loss ablation}
\label{sec:exp-ablation}

Table~\ref{tab:loss-ablation} reports the ablation. \emph{L1} and \emph{L1 + DSSIM} achieve high PSNR and SSIM but the worst FID. Adding LPIPS at $\lambda_3 = 1$ reduces FID by 74 points on Laval Indoor and 61 on SUN360, with a PSNR change of less than $0.1$\,dB. FID drops further at $\lambda_3 = 2$ and $\lambda_3 = 3$, then rises at $\lambda_3 = 4$ as PSNR falls below $23$\,dB. We use $\lambda_3 = 3$ in the rest of the paper. Figure~\ref{fig:loss-ablation} shows the same effect qualitatively: without LPIPS, regions covered by multiple disagreeing views are blurred, while the LPIPS variant preserves texture in those regions.

\subsection{Single-image panorama benchmark}
\label{sec:exp-single}

Table~\ref{tab:single-image} reports both stitchers alongside published panorama-specific baselines. Our pipeline outperforms OmniDreamer and PanoDiffusion on every metric on both datasets. Against CubeDiff~\cite{kalischek_cubediff_2025} the comparison is dataset-dependent: on SUN360 the hashgrid stitcher achieves the lowest reported FID and KID (21.12 / 0.80 vs.\ 27.4 / 1.35), while on Laval Indoor CubeDiff remains strongest (FID 11.7) and our pipeline narrows the gap to 16.67 / 0.80. The SUN360 advantage is consistent with SEVA's broader training distribution generalising better than panorama-specific fine-tuning to the wider scene variability of SUN360. With the perceptual objective the hashgrid stitcher is on par with multi-band on Laval Indoor and ahead on SUN360 FID, but it is not visibly sharper and it costs more to run: on one A100 the pipeline takes about 90 s per scene with the hashgrid stitcher (29 s for SEVA sampling and 59 s for optimisation at 3,000 steps) against about 30 s with multi-band. We therefore keep multi-band as the default. Figure~\ref{fig:comparison_image_only} compares the methods qualitatively.

\begin{table}[t]
  \centering
  \scriptsize
  \setlength{\tabcolsep}{3pt}
  \renewcommand{\arraystretch}{1.0}
  \caption{\textbf{Single-image panorama benchmark.} Central-FoV crop $\rightarrow$ full 360$^\circ$ panorama, evaluated on 10 random 90$^\circ$ crops per generated panorama with $|\mathrm{lat}|\le 45^\circ$. \emph{FID} and \emph{KID} are Inception-V3 distances and \emph{C-FID} is CLIP-FID (ViT-B/32). 2202 Laval Indoor and 1000 SUN360 scenes, with baselines as reported by~\cite{kalischek_cubediff_2025}. Bold = best per column. KID is $\times 10^{2}$.}
  \label{tab:single-image}
  \vspace{4pt}
  \begin{tabular}{@{}lcccccc@{}}
    \toprule
    & \multicolumn{3}{c}{\textbf{Laval Indoor}} & \multicolumn{3}{c}{\textbf{SUN360}} \\
    \cmidrule(lr){2-4} \cmidrule(lr){5-7}
    Method & FID $\downarrow$ & KID $\downarrow$ & C-FID $\downarrow$ & FID $\downarrow$ & KID $\downarrow$ & C-FID $\downarrow$ \\
    \midrule
    \textit{Baselines (fine-tuning)} \\
    OmniDreamer~\cite{akimoto_omnidreamer_2022} & 71.0 & 5.17 & 23.9 & 92.3 & 8.89 & 51.7 \\
    PanoDiffusion~\cite{wu_panodiffusion_2024}  & 58.6 & 4.08 & 26.6 & 52.9 & 3.51 & 28.9 \\
    CubeDiff~\cite{kalischek_cubediff_2025}     & \textbf{11.7} & \textbf{0.47} & \textbf{4.4} & 27.4 & 1.35 & \textbf{11.5} \\
    \midrule
    \textit{Ours (no fine-tuning)} \\
    SEVA + multi-band              & 16.53 & 0.90 & 6.89 & 25.07 & 1.07 & 15.89 \\
    SEVA + hashgrid                & 16.67 & 0.80 & 6.27 & \textbf{21.12} & \textbf{0.80} & 14.91 \\
    \bottomrule
  \end{tabular}
\end{table}

\subsection{Multi-view panorama benchmark}
\label{sec:exp-multiview}

The dataset-level FID is $62.4$. With only $66$ panoramas per side ($660$ crops) the sample is far below the thousands typically used for FID, so the absolute value is a coarse estimate with noise of a few units. CLIP cosine averages $0.86 \pm 0.05$ (min $0.74$), so every output is recognisable as the captured room. DINOv2 averages $0.74 \pm 0.14$, and its wider spread flags the small minority of scenes with structural breakdowns rather than scene-identity loss. Figure~\ref{fig:multiview-qual} shows three representative scenes (bedroom, conference room, classroom) and supplementary Appendix~\ref{sec:appendix-multiview-gallery} provides a 21-scene gallery. Generated content matches the reference in materials, layout, and object identity, including regions never observed by any input (e.g.\ the back wall of the bedroom, the white-board side of the conference room). Visible offsets, such as the bed and curtain positions in the bedroom, correspond to small lateral shifts of the SEVA-predicted anchor pose rather than scene-identity errors, which is the failure mode the feature-space metrics are designed to expose.

\section{Conclusion}
\label{sec:conclusion}

We proposed a fine-tuning-free framework that turns pose-conditioned diffusion models into 360$^\circ$ panorama generators and a multi-view panorama benchmark on ScanNet++. Three findings stand out. First, trajectory fidelity matters more than per-frame quality. The video-diffusion backbones produce the sharpest frames but drift away from the input scene over a full orbit, and only SEVA, an image-diffusion model trained for novel-view synthesis, completes the orbit anchored to the input. Second, a pose-conditioned backbone needs no panoramic fine-tuning to compete. With SEVA, the pipeline lowers FID on SUN360 from 27.4 to 21.12 against the strongest panorama-specific generator, stays competitive on Laval Indoor, and accepts arbitrary fields of view, arbitrary poses, and multiple input images, which no panorama-specific method supports. Third, classical multi-band blending remains a strong baseline for fusing generated views. A hashgrid stitcher with a perceptual objective matches it on distributional metrics at three times the runtime and without a visible gain in sharpness.

The main limitation is that only one of the four backbones currently meets the trajectory criterion, so the quantitative results rest on SEVA alone, and the multi-view results cover indoor scenes only. We expect this limitation to be temporary. Pose-conditioned diffusion models are trained on far larger and more varied data than any panoramic dataset, and future models of this family will keep improving. Because the framework requires no retraining, any backbone that meets the trajectory criterion can replace SEVA directly.

\FloatBarrier
{
    \small
    \bibliographystyle{ieeenat_fullname}
    \bibliography{references}
}

\clearpage
\twocolumn[{\centering\vskip .375in{\Large\bf Supplementary Material:\\On Panorama Generation with Pose-Conditioned Diffusion Models\par}\vspace*{36pt}}]

\begin{abstract}
This document is the supplementary material for \emph{On Panorama Generation with Pose-Conditioned Diffusion Models}. It contains the camera trajectory specification (Appendix~\ref{sec:appendix-trajectory-spec}), the SEVA sampling hyperparameter sweep (Appendix~\ref{sec:appendix-seva-hparams}), a brief argument for why the perceptual-dominant loss is the right inductive bias for fusing diffusion-generated views (Appendix~\ref{sec:theory}), the full hashgrid and multi-band stitcher ablations (Appendix~\ref{sec:appendix-ablation}), additional per-backbone trajectory-fidelity results (Appendix~\ref{sec:appendix-trajectory-qual}), a single-image qualitative gallery (Appendix~\ref{sec:appendix-single-gallery}), a side-by-side gallery of the two stitchers (Appendix~\ref{sec:appendix-nsmb-gallery}), the full setup of the multi-view panorama benchmark on ScanNet++ (Appendix~\ref{sec:appendix-multiview}), and a multi-view qualitative gallery (Appendix~\ref{sec:appendix-multiview-gallery}). All section, equation, and citation numbers cross-reference the main paper.
\end{abstract}

\appendix
\section*{Appendix}
\renewcommand{\thesubsection}{\Alph{subsection}}

\subsection{Camera Trajectory Specification}
\label{sec:appendix-trajectory-spec}

The trajectory referenced in Section~\ref{sec:method-trajectory} samples target cameras on three horizontal rings around the input view. Pitch angles are $\{0^\circ, +45^\circ, -45^\circ\}$, with 7, 7, and 6 cameras respectively, sampling azimuth uniformly over $[0^\circ, 360^\circ)$ within each ring. Together with the input view, this gives 21 frames, matching SEVA's context window. All cameras share a $90^\circ{\times}90^\circ$ FoV and are co-located at the scene centre (pure rotation, no translation). The same ring layout is used for both single-view and multi-view inputs. In the multi-view setting the $N$ provided views replace $N$ of the ring slots, and the remaining $21-N$ slots are filled by the generator.

\subsection{SEVA Sampling Hyperparameters: Ablation}
\label{sec:appendix-seva-hparams}

The classifier-free guidance weight (CFG) and the camera-normalisation unit length (\emph{camera scale}) referenced in Section~\ref{sec:method-synthesis} were selected by a controlled sweep, summarised in Table~\ref{tab:seva-hparam-ablation}.

\paragraph{Protocol.}
For each cell, SEVA generates the 21 target views of Appendix~\ref{sec:appendix-trajectory-spec} on 100 SUN360 and 100 Laval Indoor scenes (seed 42, all other SEVA settings at their published defaults, seeds frozen across cells). Views are merged with multi-band blending, used here for simplicity since it has no learnable parameters. FID and KID are computed per dataset against the held-out ground-truth panoramas, following the crop protocol of~\cite{kalischek_cubediff_2025}. Block~(a) sweeps CFG at camera scale $0.5$ (the SEVA default), and block~(b) sweeps camera scale at the CFG selected in (a). Both axes show a U-shape. The joint operating point $(\text{CFG}=5,\ \text{cam.\ scale}=0.1)$ is used in the rest of the paper.

\begin{table}[h]
  \centering
  \footnotesize
  \setlength{\tabcolsep}{2pt}
  \renewcommand{\arraystretch}{1.05}
  \caption{\textbf{SEVA hyperparameter ablation.} FID and KID ($\times 10^{2}$, both lower is better), computed on 100 SUN360 and 100 Laval Indoor scenes with 21 generated views per cell stitched by the multi-band blender. $\Delta_\mathrm{FID}$ is relative to the joint operating point in block~(b) ($=0$). Highlighted rows mark CFG~$=5$ and cam.\ scale~$=0.1$, used in the rest of the paper.}
  \label{tab:seva-hparam-ablation}
  \vspace{14pt}
  \begin{tabular}{l ccc ccc}
    \toprule
     & \multicolumn{3}{c}{SUN360} & \multicolumn{3}{c}{Laval Indoor} \\
    \cmidrule(lr){2-4} \cmidrule(lr){5-7}
    Configuration & FID$\downarrow$ & KID$\downarrow$ & $\Delta_\mathrm{FID}$ & FID$\downarrow$ & KID$\downarrow$ & $\Delta_\mathrm{FID}$ \\
    \midrule
    \multicolumn{7}{l}{\textit{(a) CFG sweep (camera scale $= 0.5$)}} \\
    \quad CFG $= 2$  & 74 & 1.89 & $+9$ & 77 & 2.05 & $+18$ \\
    \quad CFG $= 3$  & 69 & 1.42 & $+4$ & 66 & 1.18 & $+7$  \\
    \quad CFG $= 4$  & 67 & 1.27 & $+2$ & 62 & 0.96 & $+3$  \\
    \rowcolor{gray!10}
    \quad \textbf{CFG $= 5$} (\emph{chosen})  & \textbf{66} & \textbf{1.21} & $+1$ & \textbf{60} & \textbf{0.89} & $+1$ \\
    \quad CFG $= 6$  & 68 & 1.28 & $+3$ & 61 & 0.90 & $+2$  \\
    \quad CFG $= 7$  & 71 & 1.35 & $+6$ & 60 & 0.91 & $+1$  \\
    \midrule
    \multicolumn{7}{l}{\textit{(b) Camera-scale sweep (CFG $= 5$)}} \\
    \quad cam.\ scale $= 0.05$  & 72 & 1.54 & $+7$ & 68 & 1.27 & $+9$ \\
    \rowcolor{gray!10}
    \quad \textbf{cam.\ scale $= 0.1$} (\emph{chosen})  & \textbf{65} & \textbf{1.13} & $0$ & \textbf{59} & \textbf{0.82} & $0$ \\
    \quad cam.\ scale $= 0.25$  & 65 & 1.17 & $0$  & 59 & 0.85 & $0$  \\
    \quad cam.\ scale $= 0.5$   & 66 & 1.21 & $+1$ & 60 & 0.89 & $+1$ \\
    \quad cam.\ scale $= 1.0$   & 70 & 1.38 & $+5$ & 64 & 1.05 & $+5$ \\
    \bottomrule
  \end{tabular}
\end{table}

\paragraph{Limitations.}
The cam.\ scale $=0.1$ and $0.25$ rows tie on FID and differ by only $0.03$--$0.04\times 10^{-2}$ on KID, within the bootstrap noise floor for KID~\cite{binkowski_demystifying_2018}. The value $0.1$ is chosen for its marginal KID advantage and consistency with SEVA's single-view recommendation~\cite{jensen_stable_2025}. The sweep is local to this pivot and does not characterise interactions with stitcher, trajectory, or backbone weights.

\subsection{Why a Perceptual-Dominant Loss Works for Diffusion-Generated Views}
\label{sec:theory}

The hashgrid stitcher of Section~\ref{sec:method-stitching} uses a perceptual-dominant loss because pixel-wise losses produce blurry panoramas when supervised on views from a pose-conditioned diffusion prior. A brief argument follows.

\paragraph{Mean-seeking failure of pixel-wise losses.}
Let the stitcher be a continuous mapping $F_\theta: \mathcal{S}^2 \to \mathbb{R}^3$ from the viewing sphere to RGB, parameterised by $\theta$. Because the source views are diffusion-generated and camera estimates are imperfect, the observed colour at a spherical coordinate $\mathbf{r} \in \mathcal{S}^2$ is not deterministic but a random variable drawn from a local distribution induced by geometric jitter $\xi$:
\begin{equation}
y(\mathbf{r}) = I_{\mathrm{GT}}(\mathbf{r} + \xi), \quad \xi \sim \mathcal{N}(0, \Sigma_{\mathrm{pose}}).
\end{equation}
Under $\mathcal{L}_2$ supervision, the optimal estimator is the conditional expectation~\cite{bishop1994mixture}:
\begin{equation}
F_{\theta^*}(\mathbf{r}) \approx \mathbb{E}_\xi[I_{\mathrm{GT}}(\mathbf{r} + \xi)] = \int I_{\mathrm{GT}}(\mathbf{r} + \xi)\, p(\xi)\, d\xi.
\end{equation}
For high-frequency features whose spatial period $\lambda$ is comparable to the jitter variance $\sigma_\xi$, this integral causes destructive interference: the expectation acts as a low-pass filter, forcing $F_\theta$ to output a low-frequency mean (blur) rather than a sharp mode.

\paragraph{Perceptual loss as shift-tolerant matching.}
LPIPS~\cite{zhang_lpips_2018} can be interpreted as a hierarchical filter bank that enforces spectral consistency while tolerating small spatial shifts. Let $\Phi(\cdot)$ be the deep feature extractor with $L$ layers, and $\phi_l$ its layer-$l$ feature map. The perceptual loss is
\begin{equation}
\mathcal{L}_{\mathrm{LPIPS}}(\theta, \Omega) = \sum_{l=1}^{L} w_l\, \|\phi_l(\hat{I}_\Omega) - \phi_l(I_\Omega)\|_2^2.
\end{equation}
Because $\phi_l$ involves convolution and spatial pooling, features extracted from a patch and its slightly translated counterpart are similar when the shift is smaller than the receptive field. This decouples signal magnitude (the presence of texture) from signal phase (its exact position). The network is therefore penalised for missing spectral content but only weakly penalised for sub-receptive-field misalignment, which lets it synthesise sharp high-frequency detail without averaging across the geometric jitter induced by the diffusion prior.

\paragraph{Implication.}
Pose refinement (Section~\ref{sec:method-stitching}) reduces the variance $\Sigma_{\mathrm{pose}}$, but it cannot eliminate it: appearance disagreements between diffusion views are not purely geometric. A perceptual-dominant loss is therefore not a workaround for a missing pose alignment step, but a structural choice that matches the stochasticity of the supervising signal.

\subsection{Full Stitcher Ablations}
\label{sec:appendix-ablation}

The complete ablation sweeps summarised in Section~\ref{sec:exp-ablation} are reported here. Both the hashgrid stitcher and the classical multi-band baseline were ablated under the same protocol: a fixed subset of 50 Laval Indoor and 50 SUN360 scenes, 10 random equatorial 90$^\circ$ crops per generated panorama, with the same SEVA backbone and the same set of generated input views across all configurations. FID/KID/CLIP-FID are computed against the held-out ground-truth panorama distribution for each dataset. The smaller reference set inflates absolute FID/KID values relative to the full-benchmark numbers in Table~\ref{tab:single-image}, so the within-table ordering is what matters for the design decisions.

\paragraph{Hashgrid stitcher: 18 configurations.}
Table~\ref{tab:system-ablation-full} reports every configuration in the hashgrid sweep, grouped by axis of variation. The baseline run (\texttt{c00\_baseline}) is the default hashgrid configuration without pose refinement. \texttt{c01\_rotopt} adds pose refinement and is the configuration used in the main paper. The LPIPS weight is the largest single contributor to FID: removing LPIPS (\texttt{c02\_lpips0}) costs 0.4 FID on Laval but 7.5 FID on SUN360, while values $\lambda_3\in\{2,3,5\}$ are all within 0.5 FID of each other on both datasets, indicating a broad plateau around the chosen $\lambda_3=3$. Pose refinement contributes a consistent $\sim 0.3$--$0.6$ FID improvement. The hash encoding uses $L$ levels at geometrically increasing resolutions $N_\ell=\lfloor N_0\,b^\ell\rfloor$ with $N_0=16$ and $b=1.5$ in the default configuration. LoD annealing and the per-level scale ($b\in\{1.4,1.5,1.6\}$) each have near-neutral effects at the default 3{,}000-step budget. Training length is the second-largest factor: extending from 1{,}500 to 15{,}000 steps reduces Laval FID by 6.6 points, but beyond $\sim$15{,}000 steps the metric saturates and further training (\texttt{c17\_steps25000}) yields no additional gain on SUN360.

\begin{table*}[t]
  \centering
  \scriptsize
  \setlength{\tabcolsep}{3.5pt}
  \renewcommand{\arraystretch}{0.95}
  \begin{tabular}{l l ccc ccc}
    \toprule
    & & \multicolumn{3}{c}{\textbf{Laval Indoor}} & \multicolumn{3}{c}{\textbf{SUN360}} \\
    \cmidrule(lr){3-5} \cmidrule(lr){6-8}
    \textbf{ID} & \textbf{Change vs.\ baseline} & FID$\downarrow$ & KID$\downarrow$ & C-FID$\downarrow$ & FID$\downarrow$ & KID$\downarrow$ & C-FID$\downarrow$ \\
    \midrule
    \texttt{c00\_baseline}  & default ($\lambda_3{=}3$, 3k steps, $b{=}1.5$, no rot.\ opt.) & 82.32 & 1.06 & 12.07 & 91.14 & 0.89 & 23.21 \\
    \texttt{c01\_rotopt}    & + pose refinement (paper default) & 82.03 & 1.04 & 11.69 & 90.52 & 0.82 & 22.15 \\
    \midrule
    \multicolumn{8}{l}{\textit{LPIPS weight (with pose refinement)}} \\
    \texttt{c02\_lpips0}    & $\lambda_3{=}0$ (no LPIPS) & 82.45 & 1.14 & 13.07 & 98.06 & 1.33 & 28.24 \\
    \texttt{c03\_lpips2}    & $\lambda_3{=}2$            & 81.67 & 0.92 & 11.48 & 90.69 & 0.91 & 22.32 \\
    \texttt{c01\_rotopt}    & $\lambda_3{=}3$ (default)  & 82.03 & 1.04 & 11.69 & 90.52 & 0.82 & 22.15 \\
    \texttt{c04\_lpips5}    & $\lambda_3{=}5$            & 82.12 & 1.07 & 12.15 & 90.85 & 0.84 & 22.71 \\
    \midrule
    \multicolumn{8}{l}{\textit{LoD annealing}} \\
    \texttt{c09\_lodoff}    & disabled                & 81.97 & 1.03 & 11.44 & 90.92 & 0.89 & 21.93 \\
    \texttt{c10\_lodS1}     & shorter schedule        & 82.66 & 1.03 & 11.87 & 90.81 & 0.82 & 22.43 \\
    \midrule
    \multicolumn{8}{l}{\textit{Hashgrid per-level scale $b$}} \\
    \texttt{c07\_pls14}     & $b{=}1.4$               & 81.38 & 0.93 & 11.50 & 91.27 & 0.85 & 22.30 \\
    \texttt{c08\_pls16}     & $b{=}1.6$               & 82.41 & 1.05 & 11.81 & 90.46 & 0.82 & 22.11 \\
    \midrule
    \multicolumn{8}{l}{\textit{Crop / batch}} \\
    \texttt{c11\_crop320bs4} & crop 320, batch 4      & 82.16 & 1.00 & 11.77 & 90.82 & \textbf{0.77} & 22.18 \\
    \midrule
    \multicolumn{8}{l}{\textit{Training budget (with pose refinement, default loss)}} \\
    \texttt{c05\_steps1500}  & 1.5k steps              & 85.22 & 1.13 & 13.53 & 91.13 & 0.84 & 23.69 \\
    \texttt{c01\_rotopt}     & 3k steps (default)      & 82.03 & 1.04 & 11.69 & 90.52 & 0.82 & 22.15 \\
    \texttt{c06\_steps5000}  & 5k steps                & 79.95 & 0.91 & 11.05 & \textbf{90.45} & 0.91 & 22.05 \\
    \texttt{c12\_steps7500}  & 7.5k steps              & 78.74 & \textbf{0.85} & 10.72 & 90.84 & 0.89 & 21.92 \\
    \texttt{c13\_steps10000} & 10k steps               & 79.22 & 0.94 & 10.55 & 90.96 & 0.83 & 21.98 \\
    \texttt{c14\_steps10000\_lpips2} & 10k steps, $\lambda_3{=}2$ & 78.84 & 0.92 & 10.57 & 91.16 & 0.88 & 21.97 \\
    \texttt{c15\_steps15000} & 15k steps               & 78.58 & 0.94 & 10.38 & 90.70 & 0.90 & \textbf{21.84} \\
    \texttt{c16\_steps20000\_pls14} & 20k steps, $b{=}1.4$ & \textbf{78.25} & 0.87 & 10.33 & 91.49 & 0.95 & 22.17 \\
    \texttt{c17\_steps25000} & 25k steps               & 78.44 & 0.88 & \textbf{10.30} & 91.46 & 0.85 & 21.88 \\
    \bottomrule
  \end{tabular}
  \vspace{14pt}
  \caption{\textbf{Full hashgrid stitcher ablation} (50 Laval + 50 SUN360 scenes). Each block varies a single axis around the default \texttt{c01\_rotopt} configuration. KID and C-FID are multiplied by~$10^2$. Bold = best per column.}
  \label{tab:system-ablation-full}
\end{table*}

\paragraph{Multi-band baseline: 22 configurations.}
Table~\ref{tab:multiband-ablation-full} reports the multi-band ablation under the same protocol. The sweep covers four axes: residual rotation refinement (the same per-frame rotation refinement is applied to the multi-band baseline as to the hashgrid stitcher, since the gain is orthogonal), per-view exposure / gain compensation, the number of Laplacian pyramid levels $L$, and the weight-map sharpness controlled by a cosine exponent. Phase~1 (\texttt{c00}--\texttt{c11}) compares the three options against a five-level pyramid with cosine exponent~3. Phases~2 and~3 push the cosine exponent up to track the still-descending FID curve. The best configuration in the sweep is \texttt{p3\_cos200} (cosine exponent 20, five levels, rotation refinement and gain compensation on), reaching Laval FID 79.77 and SUN360 FID 97.92. Within the sweep, the dominant axes are (i) rotation refinement (consistent improvement across both datasets), and (ii) the weight-map sharpness, with sharper weight maps (high cosine exponents) reducing FID by $\sim$4 points on Laval and $\sim$7 on SUN360 relative to the standard exponent~3 baseline. The number of pyramid levels has only a marginal effect.

\begin{table*}[t]
  \centering
  \scriptsize
  \setlength{\tabcolsep}{3.5pt}
  \renewcommand{\arraystretch}{0.95}
  \begin{tabular}{l l ccc ccc}
    \toprule
    & & \multicolumn{3}{c}{\textbf{Laval Indoor}} & \multicolumn{3}{c}{\textbf{SUN360}} \\
    \cmidrule(lr){3-5} \cmidrule(lr){6-8}
    \textbf{ID} & \textbf{Configuration} & FID$\downarrow$ & KID$\downarrow$ & C-FID$\downarrow$ & FID$\downarrow$ & KID$\downarrow$ & C-FID$\downarrow$ \\
    \midrule
    \multicolumn{8}{l}{\textit{Phase 1: component sweep (cosine exponent 3, 5 levels)}} \\
    \texttt{c00\_plain}    & no refine, no gain            & 81.92 & 1.14 & 14.80 & 102.34 & 1.71 & 25.71 \\
    \texttt{c01\_refine}   & + rotation refinement         & 80.65 & 1.17 & 13.69 & 101.16 & 1.62 & 25.29 \\
    \texttt{c02\_gain}     & + gain compensation           & 81.92 & 1.12 & 14.99 & 102.27 & 1.71 & 25.98 \\
    \texttt{c03\_full}     & refine + gain                 & 80.66 & 1.14 & 13.86 & 100.95 & 1.54 & 25.48 \\
    \midrule
    \multicolumn{8}{l}{\textit{Phase 1: pyramid levels (refine + gain, cos$^3$)}} \\
    \texttt{c04\_levels1}  & $L{=}1$                       & 80.71 & 1.16 & 13.84 & 100.98 & 1.54 & 25.44 \\
    \texttt{c05\_levels3}  & $L{=}3$                       & 80.75 & 1.18 & 13.86 & 100.96 & 1.46 & 25.44 \\
    \texttt{c06\_levels7}  & $L{=}7$                       & 80.63 & 1.11 & 13.84 & 100.94 & 1.56 & 25.47 \\
    \texttt{c07\_levels9}  & $L{=}9$                       & 80.58 & 1.03 & 14.18 & 100.98 & 1.56 & 25.78 \\
    \midrule
    \multicolumn{8}{l}{\textit{Phase 1: weight-map sharpness (refine + gain, $L{=}5$)}} \\
    \texttt{c08\_cos1}     & cos$^1$                       & 83.51 & 1.34 & 15.95 & 104.89 & 1.90 & 28.79 \\
    \texttt{c09\_cos2}     & cos$^2$                       & 81.74 & 1.22 & 14.73 & 102.28 & 1.63 & 26.92 \\
    \texttt{c10\_cos5}     & cos$^5$                       & 79.89 & 1.04 & 12.99 & 99.54 & 1.38 & 23.96 \\
    \texttt{c11\_feather}  & feathered weights             & 82.59 & 1.17 & 15.23 & 103.82 & 1.69 & 27.72 \\
    \midrule
    \multicolumn{8}{l}{\textit{Phase 2: extending the cosine sweep}} \\
    \texttt{p2\_cos05}     & cos$^{0.5}$                   & 84.69 & 1.34 & 16.65 & 106.07 & 1.93 & 29.65 \\
    \texttt{p2\_cos15}     & cos$^{1.5}$                   & 82.52 & 1.25 & 15.27 & 103.52 & 1.71 & 27.80 \\
    \texttt{p2\_cos25}     & cos$^{2.5}$                   & 81.18 & 1.11 & 14.26 & 101.53 & 1.52 & 26.13 \\
    \texttt{p2\_cos40}     & cos$^{4}$                     & 80.08 & 1.11 & 13.31 & 100.17 & 1.43 & 24.55 \\
    \texttt{p2\_cos70}     & cos$^{7}$                     & 79.80 & 1.00 & 12.60 & 98.89 & 1.34 & 23.16 \\
    \midrule
    \multicolumn{8}{l}{\textit{Phase 3: pushing higher exponents}} \\
    \texttt{p3\_cos90}     & cos$^{9}$                     & 79.70 & 1.03 & 12.40 & 98.37 & 1.31 & 22.79 \\
    \texttt{p3\_cos120}    & cos$^{12}$                    & 79.62 & 1.02 & 12.27 & 97.95 & 1.27 & 22.41 \\
    \texttt{p3\_cos150}    & cos$^{15}$                    & 79.73 & 1.08 & 12.18 & 97.95 & \textbf{1.21} & 22.29 \\
    \texttt{p3\_cos200}    & cos$^{20}$                    & 79.77 & \textbf{0.98} & \textbf{12.08} & \textbf{97.92} & 1.22 & \textbf{22.23} \\
    \texttt{p3\_cos70\_L9} & cos$^{7}$, $L{=}9$            & \textbf{79.60} & 1.01 & 12.85 & 98.81 & 1.38 & 23.51 \\
    \bottomrule
  \end{tabular}
  \vspace{14pt}
  \caption{\textbf{Full multi-band baseline ablation} (50 Laval + 50 SUN360 scenes). Sweep covers rotation refinement, exposure/gain compensation, pyramid level count, and weight-map cosine exponent. The best configuration adopted by the multi-band entry in Table~\ref{tab:single-image} uses rotation refinement, gain compensation, $L{=}5$ pyramid levels, and a cosine exponent of $\sim$20. KID and C-FID are multiplied by~$10^2$. Bold = best per column.}
  \label{tab:multiband-ablation-full}
\end{table*}

\begin{figure*}[!htbp]
  \centering
  \setlength{\tabcolsep}{2pt}
  \renewcommand{\arraystretch}{1.0}

  \begin{tabular}{@{}c@{\hspace{6pt}}c@{\hspace{6pt}}c@{\hspace{6pt}}c@{\hspace{6pt}}c@{}}
    & \small Ex.\ 1 (Laval) & \small Ex.\ 2 (Laval) & \small Ex.\ 3 (SUN360) & \small Ex.\ 4 (SUN360) \\[2pt]
    \hline
    \noalign{\vskip 3pt}

    \raisebox{3.5em}{\rotatebox{90}{\small Without}} &
    \begin{tikzpicture}
      \node[inner sep=0pt] (img) {\includegraphics[width=0.22\linewidth]{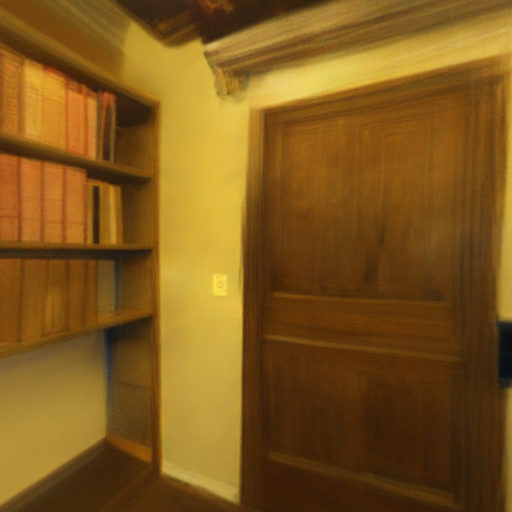}};
      \draw[zoomred,line width=0.6pt] ([xshift=56pt,yshift=-43pt]img.north west) rectangle ++(43pt,-43pt);
    \end{tikzpicture} &
    \begin{tikzpicture}
      \node[inner sep=0pt] (img) {\includegraphics[width=0.22\linewidth]{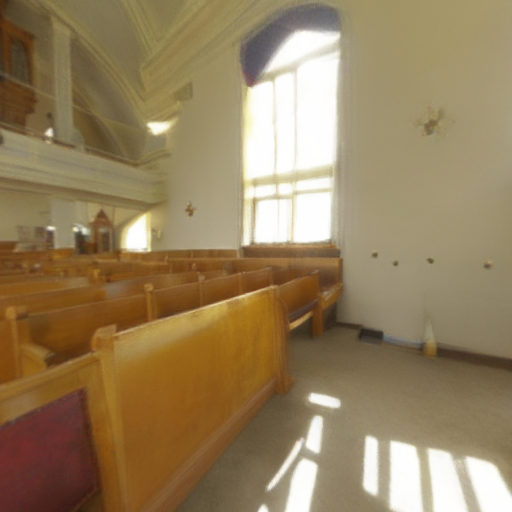}};
      \draw[zoomred,line width=0.6pt] ([xshift=26pt,yshift=-20pt]img.north west) rectangle ++(43pt,-43pt);
    \end{tikzpicture} &
    \begin{tikzpicture}
      \node[inner sep=0pt] (img) {\includegraphics[width=0.22\linewidth]{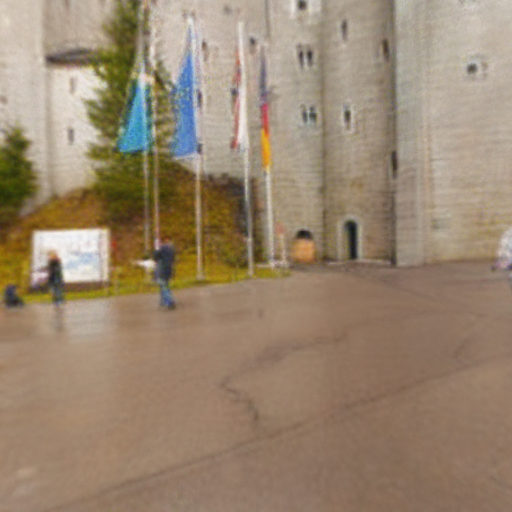}};
      \draw[zoomred,line width=0.6pt] ([xshift=22pt,yshift=-24pt]img.north west) rectangle ++(43pt,-43pt);
    \end{tikzpicture} &
    \begin{tikzpicture}
      \node[inner sep=0pt] (img) {\includegraphics[width=0.22\linewidth]{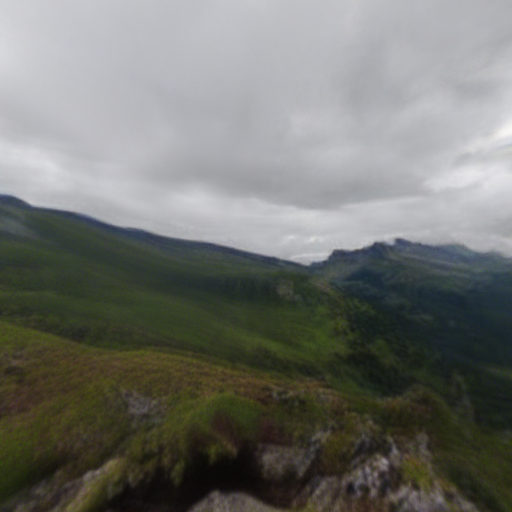}};
      \draw[zoomred,line width=0.6pt] ([xshift=9pt,yshift=-68pt]img.north west) rectangle ++(43pt,-43pt);
    \end{tikzpicture} \\[1pt]

    &
    \includegraphics[width=0.22\linewidth,trim={260 112 52 200},clip]{figures/rotation_optimization/ex1_normal.jpg} &
    \includegraphics[width=0.22\linewidth,trim={120 220 192 92},clip]{figures/rotation_optimization/ex2_normal.jpg} &
    \includegraphics[width=0.22\linewidth,trim={100 200 212 112},clip]{figures/rotation_optimization/ex3_normal.jpg} &
    \includegraphics[width=0.22\linewidth,trim={40 0 272 312},clip]{figures/rotation_optimization/ex4_normal.jpg} \\[6pt]

    \raisebox{3.5em}{\rotatebox{90}{\small With}} &
    \begin{tikzpicture}
      \node[inner sep=0pt] (img) {\includegraphics[width=0.22\linewidth]{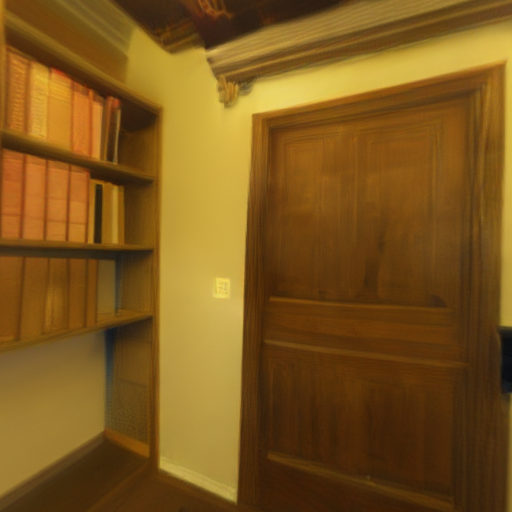}};
      \draw[zoomred,line width=0.6pt] ([xshift=56pt,yshift=-43pt]img.north west) rectangle ++(43pt,-43pt);
    \end{tikzpicture} &
    \begin{tikzpicture}
      \node[inner sep=0pt] (img) {\includegraphics[width=0.22\linewidth]{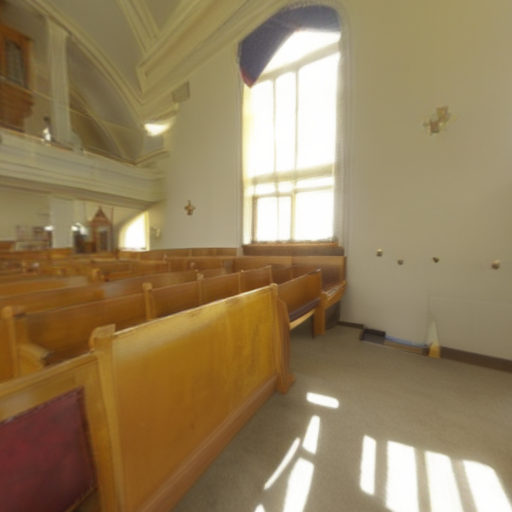}};
      \draw[zoomred,line width=0.6pt] ([xshift=26pt,yshift=-20pt]img.north west) rectangle ++(43pt,-43pt);
    \end{tikzpicture} &
    \begin{tikzpicture}
      \node[inner sep=0pt] (img) {\includegraphics[width=0.22\linewidth]{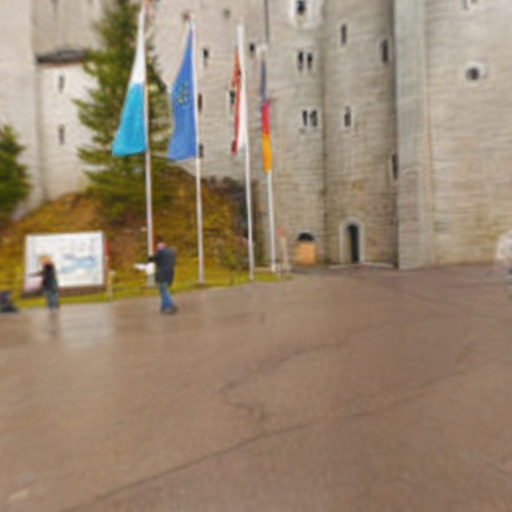}};
      \draw[zoomred,line width=0.6pt] ([xshift=22pt,yshift=-24pt]img.north west) rectangle ++(43pt,-43pt);
    \end{tikzpicture} &
    \begin{tikzpicture}
      \node[inner sep=0pt] (img) {\includegraphics[width=0.22\linewidth]{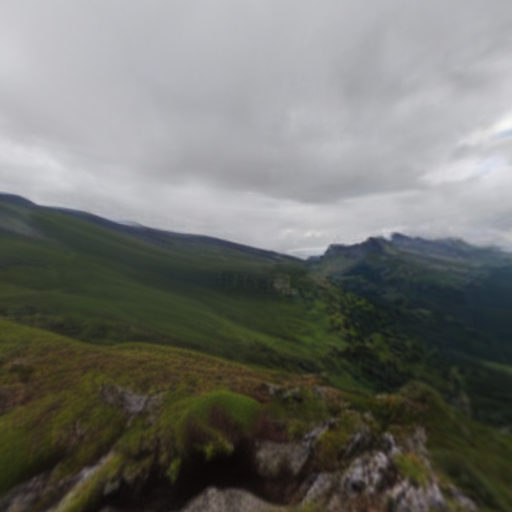}};
      \draw[zoomred,line width=0.6pt] ([xshift=9pt,yshift=-68pt]img.north west) rectangle ++(43pt,-43pt);
    \end{tikzpicture} \\[1pt]

    &
    \includegraphics[width=0.22\linewidth,trim={260 112 52 200},clip]{figures/rotation_optimization/ex1_rotation_optimized.jpg} &
    \includegraphics[width=0.22\linewidth,trim={120 220 192 92},clip]{figures/rotation_optimization/ex2_rotation_optimized.jpg} &
    \includegraphics[width=0.22\linewidth,trim={100 200 212 112},clip]{figures/rotation_optimization/ex3_rotation_optimized.jpg} &
    \includegraphics[width=0.22\linewidth,trim={40 0 272 312},clip]{figures/rotation_optimization/ex4_rotation_optimized.jpg} \\
  \end{tabular}

  \vspace{14pt}
  \caption{\textbf{Effect of rotation refinement on visual quality.} Perspective crops from panoramas generated without (top) and with (bottom) rotation refinement. Zoomed crops (\textcolor{zoomred}{red boxes}) are shown below each row. Despite only small differences in FID (Tables~\ref{tab:system-ablation-full}, \ref{tab:multiband-ablation-full}), rotation refinement produces visually sharper results with reduced ghosting artifacts, particularly visible at the door frame (Ex.\ 1), architectural elements (Ex.\ 2--3), and terrain features (Ex.\ 4).}
  \label{fig:rotation-optimization}
\end{figure*}

\paragraph{Qualitative effect of rotation refinement.}
Figure~\ref{fig:rotation-optimization} compares perspective crops from panoramas generated without (top) and with (bottom) rotation refinement on four scenes (two from Laval Indoor, two from SUN360). Refinement reduces ghosting at view boundaries on all four scenes and yields visibly sharper edges, even when the FID improvement is small (Tables~\ref{tab:system-ablation-full}, \ref{tab:multiband-ablation-full}). This reflects a limitation of distributional metrics: FID measures dataset-level similarity rather than per-pixel sharpness, so small reductions in geometric error register as perceptual but not always distributional gains.

\subsection{Supplementary Trajectory-Fidelity Results}
\label{sec:appendix-trajectory-qual}

\paragraph{Evaluation protocol.}
The backbone comparison of Section~\ref{sec:exp-trajectory} uses 100 scenes: 50 sampled from SUN360 and 50 from Laval Indoor. For each scene, every backbone renders the same in-place horizon yaw orbit (no translation, 360$^\circ$ azimuthal sweep) at its own native resolution and frame count. For evaluation, 7 frames per scene are sampled at fixed reference yaws and central-cropped to a common 90$^\circ$ square viewport at $512{\times}512$, giving 700 generated crops per backbone. The ground-truth set comprises the 700 rectilinear 90$^\circ$ crops rendered from the source panoramas at the same yaws. FID and KID are computed over these 700 paired crops. The loop-closure ratios use the late-orbit frame ($\sim$309$^\circ$) and the input-yaw frame of each scene.

\paragraph{Per-backbone qualitative comparison.}
Figure~\ref{fig:trajectory-frames} shows the per-backbone qualitative comparison on one representative Laval Indoor scene (referenced from Section~\ref{sec:exp-trajectory} of the main paper). Per-backbone scenes with all seven yaws are reported separately in Figures~\ref{fig:trajectory-frames-supp1}--\ref{fig:trajectory-frames-supp4}.

\newcommand{\qcell}[1]{\includegraphics[width=\linewidth]{figures/trajectory_fidelity/qual/#1.jpg}}
\begin{figure*}[!htb]
  \centering
  \setlength{\fboxrule}{0.2pt}\setlength{\fboxsep}{0pt}
  \setlength{\tabcolsep}{2pt}
  \renewcommand{\arraystretch}{1.05}
  \begin{tabular}{@{}>{\raggedright\arraybackslash}m{0.075\linewidth}@{\hspace{3pt}}*{5}{m{0.176\linewidth}}@{}}
    & \centering\scriptsize $0^\circ$ & \centering\scriptsize $51^\circ$ & \centering\scriptsize $154^\circ$ & \centering\scriptsize $206^\circ$ & \centering\arraybackslash\scriptsize $309^\circ$ \\
    \scriptsize GT          & \qcell{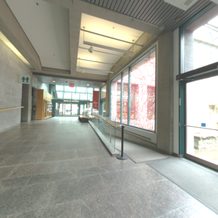}          & \qcell{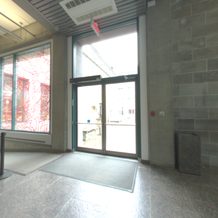}          & \qcell{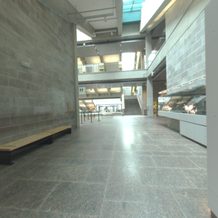}          & \qcell{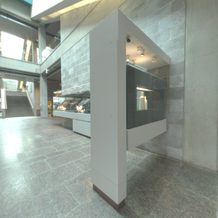}          & \qcell{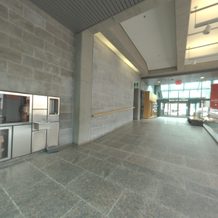}          \\
    \scriptsize SEVA        & \qcell{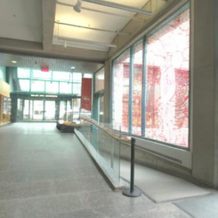}         & \qcell{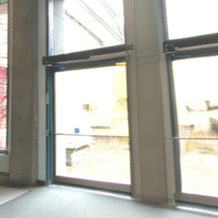}         & \qcell{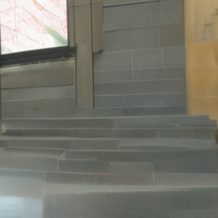}         & \qcell{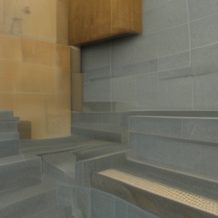}         & \qcell{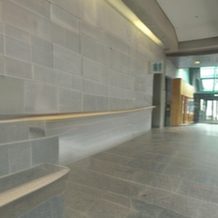}         \\
    \scriptsize Lyra 2.0    & \qcell{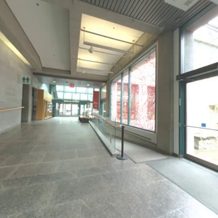}        & \qcell{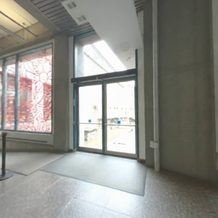}        & \qcell{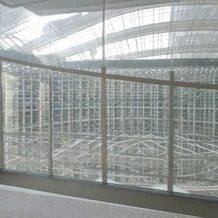}        & \qcell{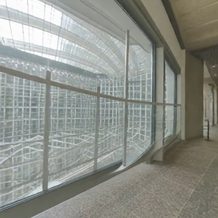}        & \qcell{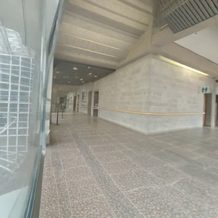}        \\
    \scriptsize Gen3C       & \qcell{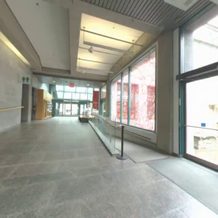}       & \qcell{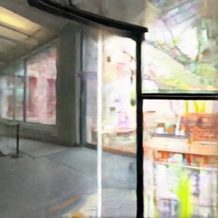}       & \qcell{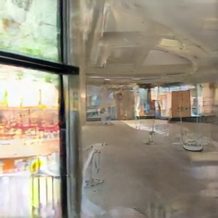}       & \qcell{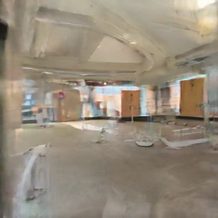}       & \qcell{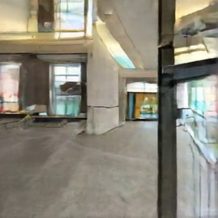}       \\
    \scriptsize ViewCrafter & \qcell{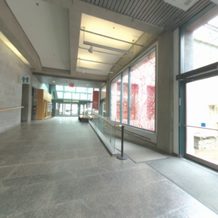} & \qcell{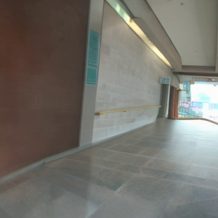} & \qcell{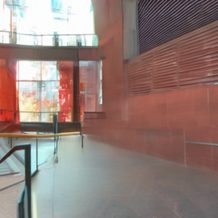} & \qcell{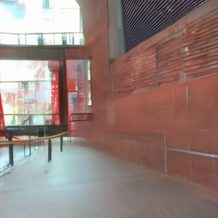} & \qcell{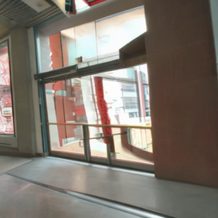} \\
  \end{tabular}
  \caption{\textbf{Per-backbone qualitative comparison along the 360$^\circ$ horizon orbit} on one Laval Indoor scene (9C4A0179), showing 5 of 7 evaluated yaws. SEVA stays tethered to the input scene at $309^\circ$. Lyra 2.0 drifts to a different internal scene, Gen3C is noisy but stays in the right scene direction, and ViewCrafter barely rotates. Additional scenes (SUN360 and Laval) and all seven yaws per row are shown in Figures~\ref{fig:trajectory-frames-supp1}--\ref{fig:trajectory-frames-supp4} below.}
  \label{fig:trajectory-frames}
\end{figure*}

\begin{figure*}[!t]
  \centering
  \includegraphics[width=0.85\linewidth]{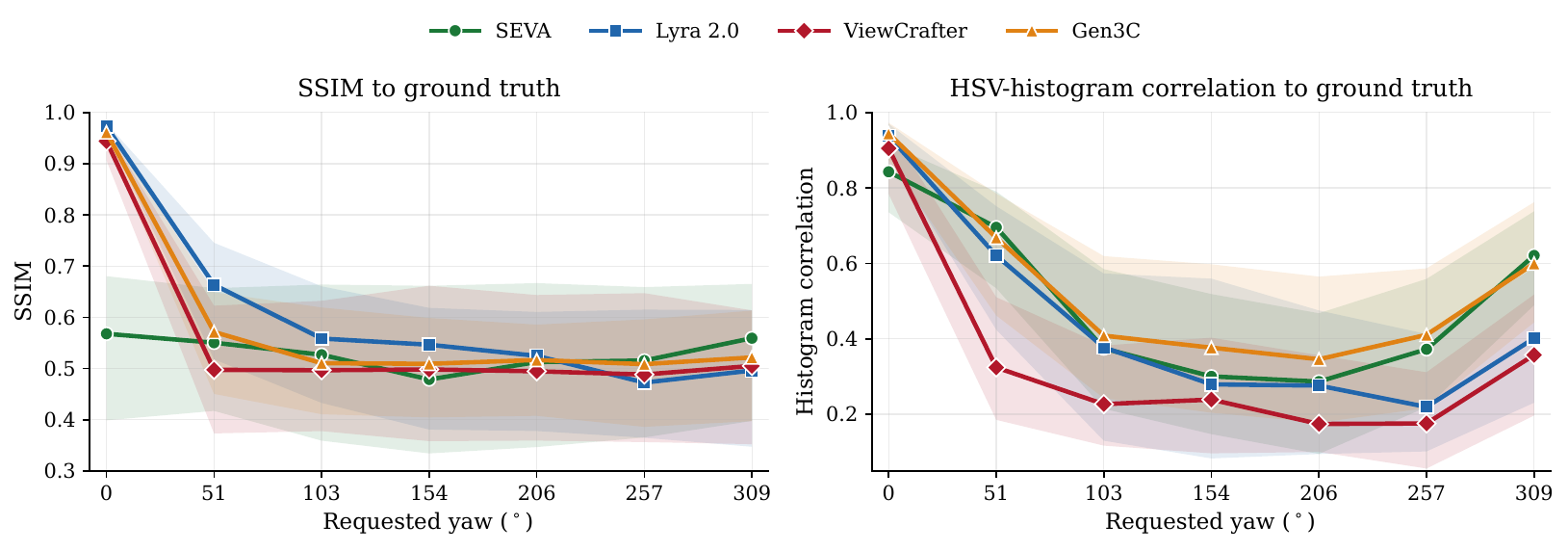}
  \vspace{14pt}
  \caption{\textbf{Per-yaw fidelity to ground truth along the 360$^\circ$ horizon orbit.} Solid lines plot the per-yaw median over 100 scenes and shaded bands cover the inter-quartile range. Three of the four backbones (Lyra 2.0, ViewCrafter, Gen3C) carry the input frame through as their first generated frame, so their curves start near $1.0$. SEVA synthesises every frame from scratch and therefore starts at a lower but stable value. Past $51^\circ$, the gap between input-conditioned plausibility and ground-truth fidelity becomes visible. The HSV-histogram panel makes the long-horizon drift pattern explicit: SEVA and Gen3C show a U-shape, recovering toward the input scene as the camera completes the orbit, while Lyra 2.0 and ViewCrafter do not recover.}
  \label{fig:trajectory-perfyaw}
\end{figure*}

\paragraph{Per-yaw fidelity curves.}
Figure~\ref{fig:trajectory-perfyaw} reports the per-yaw fidelity curves summarised by the loop-closure ratios of Table~\ref{tab:trajectory-fidelity}. The HSV-histogram panel makes the long-horizon drift pattern explicit: SEVA and Gen3C show a U-shape, recovering toward the input scene as the camera completes the orbit, while Lyra 2.0 and ViewCrafter do not recover.

\paragraph{Additional per-backbone qualitatives.}
Figures~\ref{fig:trajectory-frames-supp1}--\ref{fig:trajectory-frames-supp4} extend the comparison of Figure~\ref{fig:trajectory-frames} to four additional scenes (two Laval, two SUN360), with all seven evaluated yaws shown per row at higher resolution. The same patterns are reproduced: SEVA stays tethered to the input scene across the full orbit, Lyra 2.0 and ViewCrafter substitute a different internal scene at mid-to-late yaws, and Gen3C produces noisy but scene-tethered frames.

\newcommand{\qcellfull}[1]{\includegraphics[width=\linewidth]{figures/trajectory_fidelity/qual/#1.jpg}}

\begin{figure*}[!htb]
  \centering
  \setlength{\fboxrule}{0.2pt}\setlength{\fboxsep}{0pt}
  \setlength{\tabcolsep}{2pt}
  \renewcommand{\arraystretch}{1.1}
  \begin{tabular}{@{}>{\raggedright\arraybackslash}m{0.07\linewidth}@{\hspace{3pt}}*{7}{m{0.125\linewidth}}@{}}
     & \centering\tiny $0^\circ$ & \centering\tiny $51^\circ$ & \centering\tiny $103^\circ$ & \centering\tiny $154^\circ$ & \centering\tiny $206^\circ$ & \centering\tiny $257^\circ$ & \centering\arraybackslash\tiny $309^\circ$ \\
    \tiny GT          & \qcellfull{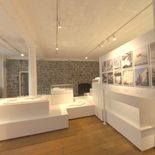}          & \qcellfull{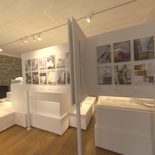}          & \qcellfull{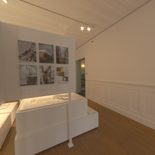}          & \qcellfull{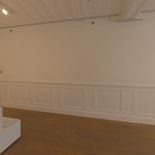}          & \qcellfull{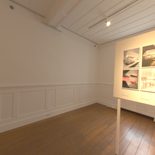}          & \qcellfull{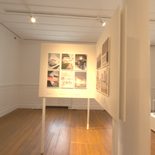}          & \qcellfull{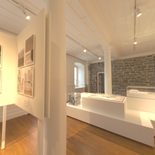}          \\
    \tiny SEVA        & \qcellfull{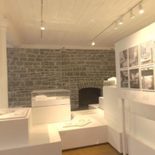}         & \qcellfull{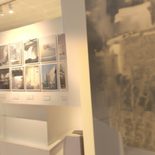}         & \qcellfull{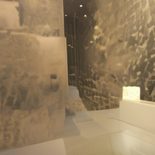}         & \qcellfull{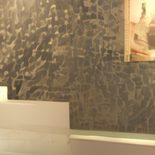}         & \qcellfull{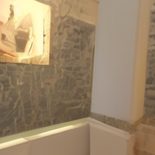}         & \qcellfull{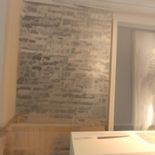}         & \qcellfull{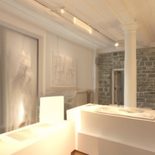}         \\
    \tiny Lyra 2.0    & \qcellfull{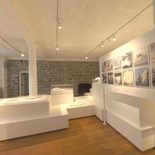}        & \qcellfull{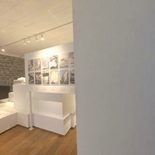}        & \qcellfull{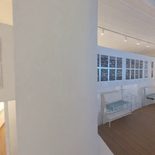}        & \qcellfull{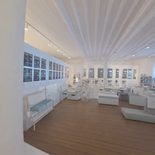}        & \qcellfull{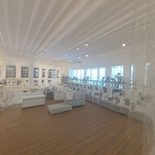}        & \qcellfull{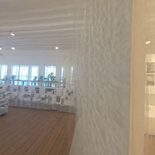}        & \qcellfull{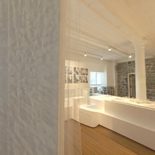}        \\
    \tiny Gen3C       & \qcellfull{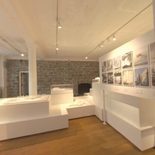}       & \qcellfull{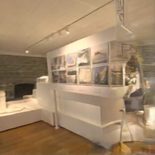}       & \qcellfull{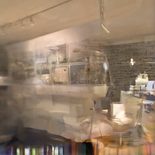}       & \qcellfull{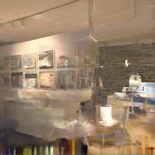}       & \qcellfull{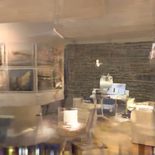}       & \qcellfull{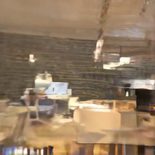}       & \qcellfull{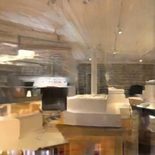}       \\
    \tiny ViewCrafter & \qcellfull{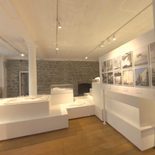} & \qcellfull{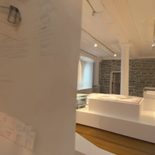} & \qcellfull{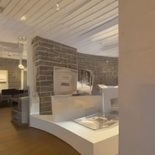} & \qcellfull{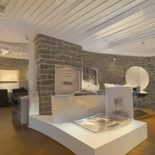} & \qcellfull{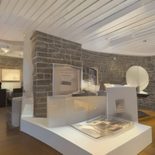} & \qcellfull{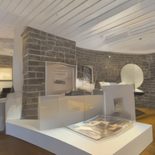} & \qcellfull{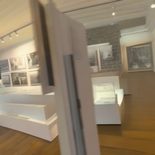} \\
  \end{tabular}
  \vspace{14pt}
  \caption{\textbf{Supplementary trajectory-fidelity qualitative (Laval Indoor \texttt{9C4A0269-9c20633669}).} Generated frames at seven yaw positions along the 360$^\circ$ horizon orbit for each backbone, alongside the ground-truth crop at the same yaw.}
  \label{fig:trajectory-frames-supp1}
\end{figure*}

\begin{figure*}[!htb]
  \centering
  \setlength{\fboxrule}{0.2pt}\setlength{\fboxsep}{0pt}
  \setlength{\tabcolsep}{2pt}
  \renewcommand{\arraystretch}{1.1}
  \begin{tabular}{@{}>{\raggedright\arraybackslash}m{0.07\linewidth}@{\hspace{3pt}}*{7}{m{0.125\linewidth}}@{}}
     & \centering\tiny $0^\circ$ & \centering\tiny $51^\circ$ & \centering\tiny $103^\circ$ & \centering\tiny $154^\circ$ & \centering\tiny $206^\circ$ & \centering\tiny $257^\circ$ & \centering\arraybackslash\tiny $309^\circ$ \\
    \tiny GT          & \qcellfull{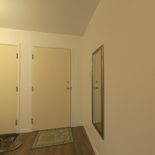}          & \qcellfull{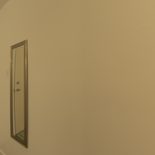}          & \qcellfull{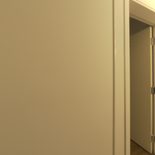}          & \qcellfull{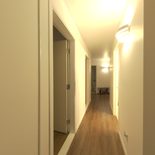}          & \qcellfull{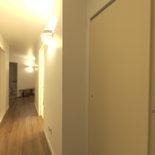}          & \qcellfull{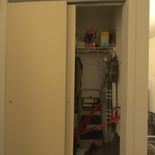}          & \qcellfull{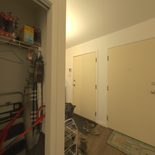}          \\
    \tiny SEVA        & \qcellfull{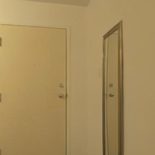}         & \qcellfull{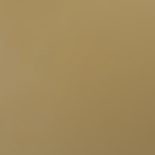}         & \qcellfull{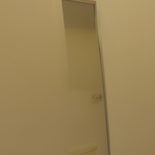}         & \qcellfull{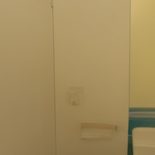}         & \qcellfull{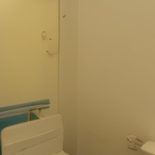}         & \qcellfull{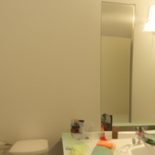}         & \qcellfull{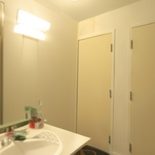}         \\
    \tiny Lyra 2.0    & \qcellfull{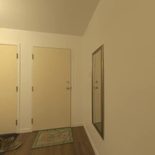}        & \qcellfull{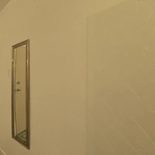}        & \qcellfull{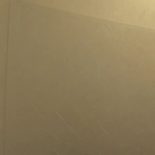}        & \qcellfull{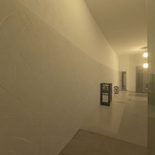}        & \qcellfull{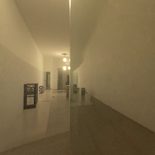}        & \qcellfull{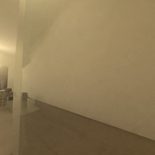}        & \qcellfull{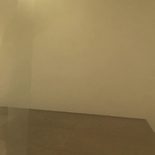}        \\
    \tiny Gen3C       & \qcellfull{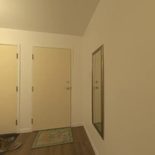}       & \qcellfull{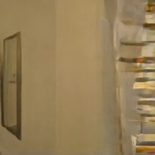}       & \qcellfull{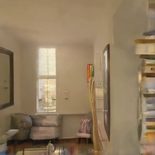}       & \qcellfull{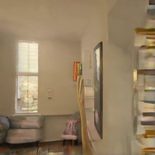}       & \qcellfull{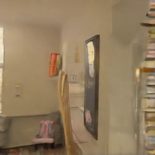}       & \qcellfull{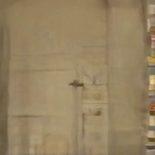}       & \qcellfull{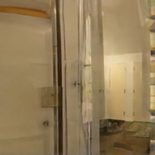}       \\
    \tiny ViewCrafter & \qcellfull{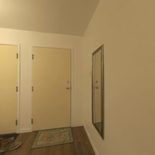} & \qcellfull{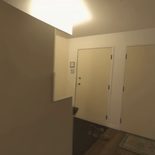} & \qcellfull{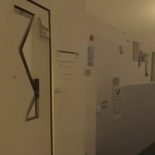} & \qcellfull{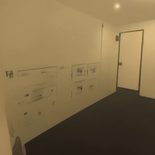} & \qcellfull{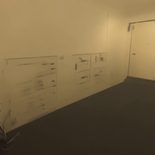} & \qcellfull{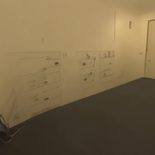} & \qcellfull{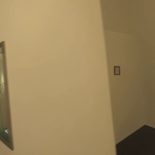} \\
  \end{tabular}
  \vspace{14pt}
  \caption{\textbf{Supplementary trajectory-fidelity qualitative (Laval Indoor \texttt{9C4A0825-99f33c64e1}).} Generated frames at seven yaw positions along the 360$^\circ$ horizon orbit for each backbone, alongside the ground-truth crop at the same yaw.}
  \label{fig:trajectory-frames-supp2}
\end{figure*}

\begin{figure*}[!htb]
  \centering
  \setlength{\fboxrule}{0.2pt}\setlength{\fboxsep}{0pt}
  \setlength{\tabcolsep}{2pt}
  \renewcommand{\arraystretch}{1.1}
  \begin{tabular}{@{}>{\raggedright\arraybackslash}m{0.07\linewidth}@{\hspace{3pt}}*{7}{m{0.125\linewidth}}@{}}
     & \centering\tiny $0^\circ$ & \centering\tiny $51^\circ$ & \centering\tiny $103^\circ$ & \centering\tiny $154^\circ$ & \centering\tiny $206^\circ$ & \centering\tiny $257^\circ$ & \centering\arraybackslash\tiny $309^\circ$ \\
    \tiny GT          & \qcellfull{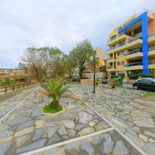}          & \qcellfull{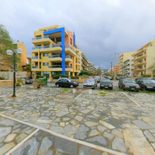}          & \qcellfull{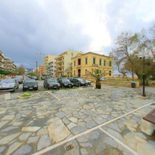}          & \qcellfull{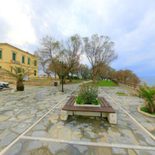}          & \qcellfull{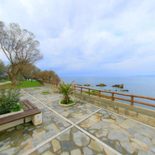}          & \qcellfull{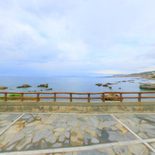}          & \qcellfull{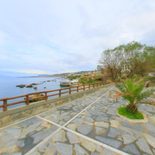}          \\
    \tiny SEVA        & \qcellfull{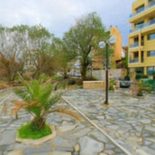}         & \qcellfull{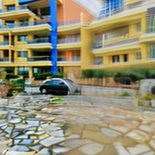}         & \qcellfull{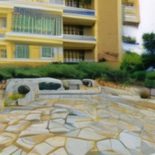}         & \qcellfull{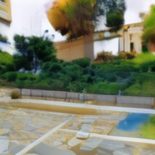}         & \qcellfull{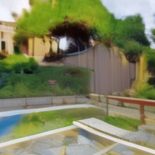}         & \qcellfull{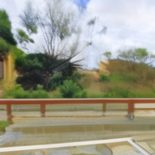}         & \qcellfull{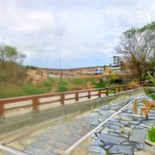}         \\
    \tiny Lyra 2.0    & \qcellfull{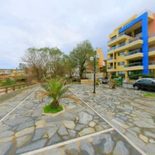}        & \qcellfull{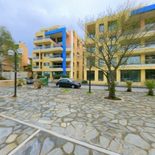}        & \qcellfull{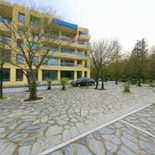}        & \qcellfull{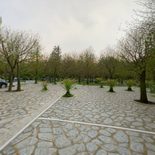}        & \qcellfull{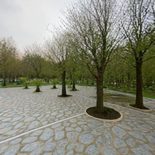}        & \qcellfull{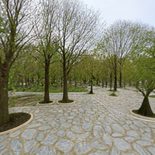}        & \qcellfull{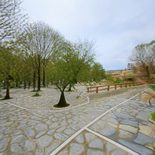}        \\
    \tiny Gen3C       & \qcellfull{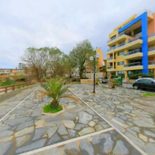}       & \qcellfull{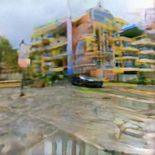}       & \qcellfull{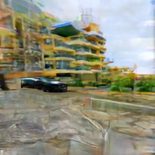}       & \qcellfull{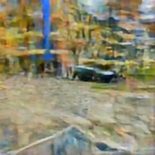}       & \qcellfull{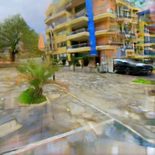}       & \qcellfull{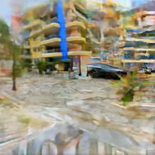}       & \qcellfull{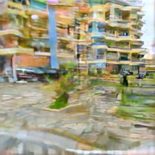}       \\
    \tiny ViewCrafter & \qcellfull{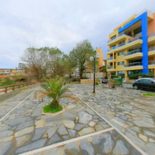} & \qcellfull{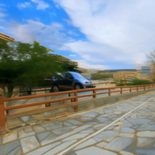} & \qcellfull{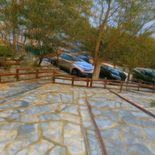} & \qcellfull{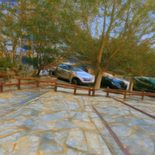} & \qcellfull{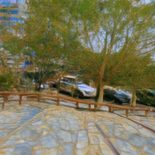} & \qcellfull{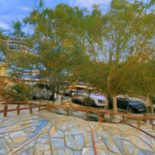} & \qcellfull{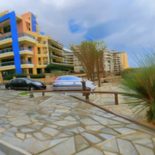} \\
  \end{tabular}
  \vspace{14pt}
  \caption{\textbf{Supplementary trajectory-fidelity qualitative (SUN360 scene \texttt{030009}).} Generated frames at seven yaw positions along the 360$^\circ$ horizon orbit for each backbone, alongside the ground-truth crop at the same yaw.}
  \label{fig:trajectory-frames-supp3}
\end{figure*}

\begin{figure*}[!htb]
  \centering
  \setlength{\fboxrule}{0.2pt}\setlength{\fboxsep}{0pt}
  \setlength{\tabcolsep}{2pt}
  \renewcommand{\arraystretch}{1.1}
  \begin{tabular}{@{}>{\raggedright\arraybackslash}m{0.07\linewidth}@{\hspace{3pt}}*{7}{m{0.125\linewidth}}@{}}
     & \centering\tiny $0^\circ$ & \centering\tiny $51^\circ$ & \centering\tiny $103^\circ$ & \centering\tiny $154^\circ$ & \centering\tiny $206^\circ$ & \centering\tiny $257^\circ$ & \centering\arraybackslash\tiny $309^\circ$ \\
    \tiny GT          & \qcellfull{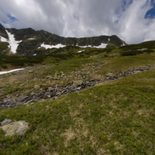}          & \qcellfull{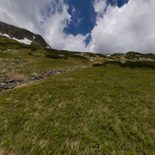}          & \qcellfull{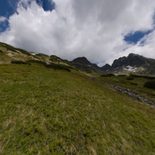}          & \qcellfull{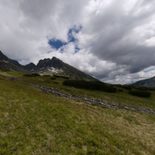}          & \qcellfull{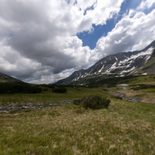}          & \qcellfull{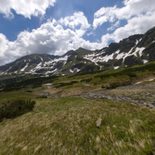}          & \qcellfull{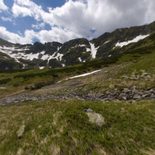}          \\
    \tiny SEVA        & \qcellfull{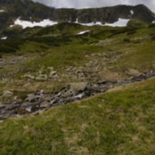}         & \qcellfull{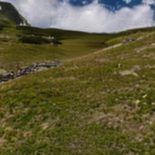}         & \qcellfull{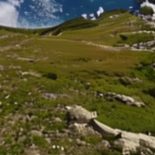}         & \qcellfull{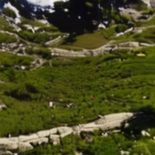}         & \qcellfull{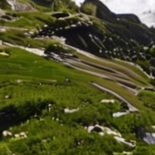}         & \qcellfull{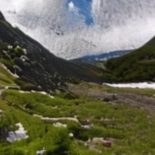}         & \qcellfull{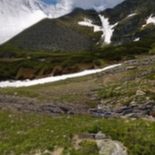}         \\
    \tiny Lyra 2.0    & \qcellfull{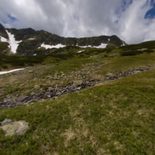}        & \qcellfull{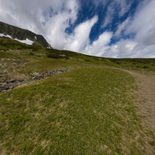}        & \qcellfull{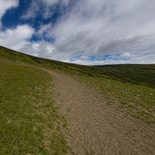}        & \qcellfull{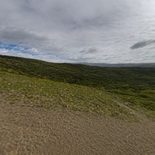}        & \qcellfull{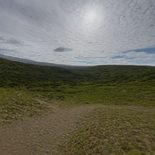}        & \qcellfull{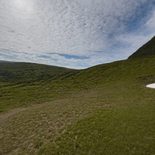}        & \qcellfull{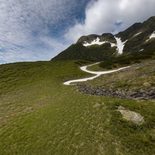}        \\
    \tiny Gen3C       & \qcellfull{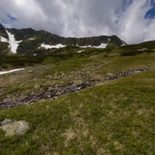}       & \qcellfull{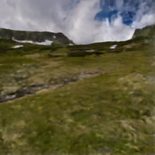}       & \qcellfull{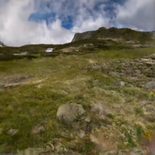}       & \qcellfull{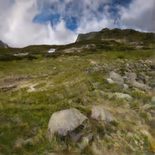}       & \qcellfull{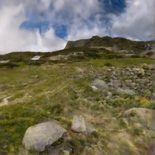}       & \qcellfull{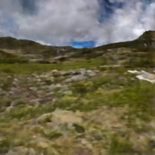}       & \qcellfull{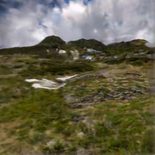}       \\
    \tiny ViewCrafter & \qcellfull{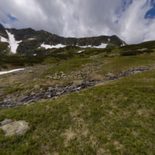} & \qcellfull{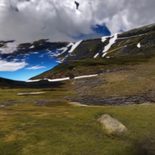} & \qcellfull{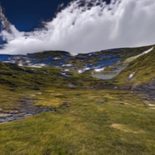} & \qcellfull{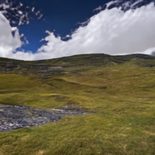} & \qcellfull{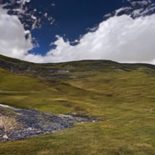} & \qcellfull{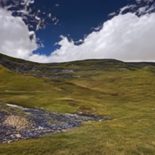} & \qcellfull{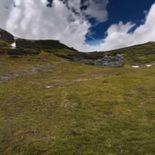} \\
  \end{tabular}
  \vspace{14pt}
  \caption{\textbf{Supplementary trajectory-fidelity qualitative (SUN360 scene \texttt{030139}).} Generated frames at seven yaw positions along the 360$^\circ$ horizon orbit for each backbone, alongside the ground-truth crop at the same yaw.}
  \label{fig:trajectory-frames-supp4}
\end{figure*}

\clearpage

\subsection{Additional Single-Image Panorama Results}
\label{sec:appendix-single-gallery}

This appendix complements the single-image qualitative comparison of Figure~\ref{fig:comparison_image_only} in the main paper with additional panoramas generated by our SEVA-based pipeline from a single $90^\circ{\times}90^\circ$ input image, balanced equally between the two evaluation datasets (2 Laval Indoor + 2 SUN360 scenes). For each scene we show the full pipeline output: the input image (top), the $20$ perspective frames produced by SEVA along the trajectory of Appendix~\ref{sec:appendix-trajectory-spec} (middle, in trajectory order), and the final $360^\circ$ equirectangular panorama (bottom). The panoramas here are fused by the hashgrid stitcher, and Appendix~\ref{sec:appendix-nsmb-gallery} shows the multi-band and hashgrid outputs side by side on the same views. SEVA's per-frame output is reasonably sharp but exhibits the per-frame appearance noise that motivates the perceptual-dominant stitcher loss of Appendix~\ref{sec:theory}.

\newlength{\sgInpH}\setlength{\sgInpH}{0.16\linewidth}
\newcommand{\sgCell}[2]{\fbox{\includegraphics[width=0.135\linewidth]{figures/scenes/#1/samples-rgb/#2}}}
\newcommand{\sgScene}[3]{%
  \begin{figure*}[!htb]
    \centering
    \setlength{\fboxrule}{0.2pt}\setlength{\fboxsep}{0pt}
    \setlength{\tabcolsep}{1pt}
    \renewcommand{\arraystretch}{0.95}
    \footnotesize\textbf{Input image} ($90^\circ{\times}90^\circ$)\par\vspace{2pt}
    \fbox{\includegraphics[height=\sgInpH]{figures/scenes/#1/input/000.jpg}}\par\vspace{6pt}
    \footnotesize\textbf{SEVA-generated views along the trajectory} (20 frames, $576{\times}576$)\par\vspace{2pt}
    \begin{tabular}{@{}*{5}{c}@{}}
      \sgCell{#1}{000.jpg} & \sgCell{#1}{001.jpg} & \sgCell{#1}{002.jpg} & \sgCell{#1}{003.jpg} & \sgCell{#1}{004.jpg} \\
      \sgCell{#1}{005.jpg} & \sgCell{#1}{006.jpg} & \sgCell{#1}{007.jpg} & \sgCell{#1}{008.jpg} & \sgCell{#1}{009.jpg} \\
      \sgCell{#1}{010.jpg} & \sgCell{#1}{011.jpg} & \sgCell{#1}{012.jpg} & \sgCell{#1}{013.jpg} & \sgCell{#1}{014.jpg} \\
      \sgCell{#1}{015.jpg} & \sgCell{#1}{016.jpg} & \sgCell{#1}{017.jpg} & \sgCell{#1}{018.jpg} & \sgCell{#1}{019.jpg} \\
    \end{tabular}\par\vspace{6pt}
    \footnotesize\textbf{Fused $360^\circ$ panorama} (hashgrid stitcher, centred)\par\vspace{2pt}
    \fbox{\includegraphics[width=0.78\linewidth]{figures/scenes/#1/#3}}
    \vspace{14pt}
    \caption{\textbf{Single-image pipeline, #2.} Top: input crop. Middle: $20$ SEVA-generated views along the spherical trajectory of Appendix~\ref{sec:appendix-trajectory-spec}. Bottom: panorama produced by the hashgrid stitcher from those views.}
    \label{fig:single-#1}
  \end{figure*}
}

\sgScene{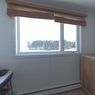}{Laval Indoor scene \texttt{9C4A0330-55d4beffc9}}{neuralstitcher_pano_upscaled_centered.jpg}

\sgScene{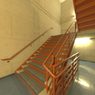}{Laval Indoor scene \texttt{9C4A0076-46c51ec2c2}}{neuralstitcher_pano_upscaled_centered.jpg}

\sgScene{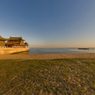}{SUN360 scene \texttt{030493}}{neuralstitcher_pano_upscaled_centered.jpg}

\sgScene{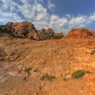}{SUN360 scene \texttt{032538}}{neuralstitcher_pano_centered.jpg}

\clearpage

\subsection{Hashgrid Stitcher vs.\ Multi-Band Blending: Qualitative Gallery}
\label{sec:appendix-nsmb-gallery}

This appendix supplements the FID/KID/CLIP-FID comparisons of Table~\ref{tab:single-image} and the full ablations of Appendix~\ref{sec:appendix-ablation} with side-by-side panoramas produced by the two stitchers from the \emph{same} set of SEVA-generated input views. For each scene the top row shows the multi-band baseline (\emph{best} configuration of Table~\ref{tab:multiband-ablation-full}: rotation refinement + gain compensation, $L{=}5$ levels, cosine exponent $\sim 20$). The bottom row shows the hashgrid stitcher output (paper-default configuration, $3{,}000$ steps, fp16).

\newcommand{\nsmbScene}[3]{%
  \begin{figure*}[!htb]
    \centering
    \setlength{\fboxrule}{0.2pt}\setlength{\fboxsep}{0pt}
    \footnotesize\textbf{Multi-band blending} (best config: rotation refinement, gain compensation, $L{=}5$, cos$^{20}$)\par\vspace{2pt}
    \fbox{\includegraphics[width=\linewidth]{ns_vs_mb_full_eval/multiband/#1/#2/multiband_pano.jpg}}\par\vspace{4pt}
    \footnotesize\textbf{Hashgrid stitcher} (paper-default configuration, $3{,}000$ steps, fp16)\par\vspace{2pt}
    \fbox{\includegraphics[width=\linewidth]{ns_vs_mb_full_eval/neuralstitcher/#1/#2/panorama_yaw_aligned.jpg}}
    \vspace{14pt}
    \caption{\textbf{Hashgrid stitcher vs.\ multi-band blending, #3.} Same SEVA-generated input views, two different stitchers.}
    \label{fig:nsmb-#1-#2}
  \end{figure*}
}

\nsmbScene{laval}{20251204_225631_AG8A8892-fd0d5be873}{Laval Indoor scene \texttt{20251204\_225631\_AG8A8892-fd0d5be873}}
\nsmbScene{laval}{20260506_083054_9C4A0269-9c20633669}{Laval Indoor scene \texttt{20260506\_083054\_9C4A0269-9c20633669}}
\nsmbScene{laval}{20260507_021224_9C4A3061-3ac65b7ed2}{Laval Indoor scene \texttt{20260507\_021224\_9C4A3061-3ac65b7ed2}}
\nsmbScene{laval}{20260506_083237_AG8A9381-a186936064}{Laval Indoor scene \texttt{20260506\_083237\_AG8A9381-a186936064}}
\nsmbScene{laval}{20260506_083038_9C4A9669-480f7bc8b3}{Laval Indoor scene \texttt{20260506\_083038\_9C4A9669-480f7bc8b3}}
\nsmbScene{laval}{20260507_035141_9C4A2747-1a74e2cc6f}{Laval Indoor scene \texttt{20260507\_035141\_9C4A2747-1a74e2cc6f}}
\nsmbScene{laval}{20260507_035225_9C4A1057-aa8ade6c5f}{Laval Indoor scene \texttt{20260507\_035225\_9C4A1057-aa8ade6c5f}}
\nsmbScene{sun360}{20251204_223313_031623}{SUN360 scene \texttt{20251204\_223313\_031623}}
\nsmbScene{sun360}{20260506_014740_030322}{SUN360 scene \texttt{20260506\_014740\_030322}}
\nsmbScene{sun360}{20260505_225519_033145}{SUN360 scene \texttt{20260505\_225519\_033145}}
\nsmbScene{sun360}{20260505_225524_031235}{SUN360 scene \texttt{20260505\_225524\_031235}}
\nsmbScene{sun360}{20260505_225452_030697}{SUN360 scene \texttt{20260505\_225452\_030697}}
\nsmbScene{sun360}{20260506_014815_030765}{SUN360 scene \texttt{20260506\_014815\_030765}}
\nsmbScene{sun360}{20260506_015046_030023}{SUN360 scene \texttt{20260506\_015046\_030023}}

\clearpage

\subsection{Multi-view Panorama Benchmark: Full Setup}
\label{sec:appendix-multiview}

This appendix documents the full protocol of the multi-view panorama benchmark summarised in Section~\ref{sec:exp-multiview}: the 66 ScanNet++~\cite{yeshwanthliu2023scannetpp} scenes used, how the three input DSLR frames were chosen per scene, and how the anchor camera at which the NeRFacto reference panorama is rendered was placed.

\paragraph{Scene selection.}
The benchmark draws from the DSLR capture subset of ScanNet++. From the public DSLR scene list we sampled an initial pool of indoor scenes covering a range of room types (bedrooms, living rooms, kitchens, bathrooms, offices, classrooms, conference rooms, hallways, dining areas), explicitly excluding outdoor captures, scenes whose DSLR coverage was visibly incomplete (large unobserved sectors of the sphere from any plausible anchor), and scenes whose NeRFacto fit failed to converge to a usable radiance field. Sixty-six scenes survived this filter. Their ScanNet++ identifiers are listed in Table~\ref{tab:multiview-scene-list}.

\paragraph{NeRFacto reference panoramas.}
Each radiance field is trained per scene with Nerfstudio's~\cite{tancik2023nerfstudio} default NeRFacto configuration on the full ScanNet++ DSLR image set for that scene, with no scene-specific hyperparameter tuning. Reference panoramas are rendered from this field at $2048{\times}1024$ in equirectangular projection with no post-processing. These NeRFacto reconstructions are themselves noisy — they exhibit blurring and pole-stretching wherever the DSLR set undersamples the upper and lower hemispheres — and should be read as a noisy reference, not a clean ground truth.

\paragraph{Anchor-camera selection.}
For each scene the anchor pose at which the reference panorama is rendered is chosen by hand from a small candidate set. We first render four equirectangular candidates: one at the centroid of all DSLR camera positions (\texttt{equirect\_center.png}), and three at the DSLR frames whose temporal indices are closest to $N/4$, $N/2$, and $3N/4$ of the captured sequence (\texttt{equirect\_cam\_$\langle$idx$\rangle$.png}, with $\langle$idx$\rangle$ varying per scene depending on the DSLR frame count, e.g.\ $\{058,174,290\}$ for scene \texttt{07f5b601ee}, $\{022,067,112\}$ for \texttt{0a5c013435}). One of the four is then picked manually to meet two criteria: (i) the panorama is a plausibly recognisable room view at that pose (no large reconstruction holes, no severe pole artefacts intruding into the horizontal band), and (ii) the chosen pose lies inside the volume the three input frames cover, so that the comparison between the synthesised and reference panoramas is meaningful. Auto-paired ScanNet++ poses, by contrast, often have weak overlap with any plausible input triplet, which is why the candidates are uniformly sampled along the capture sequence rather than taken from the dataset's own pairings.

\paragraph{Input-frame selection.}
For each scene, three perspective DSLR frames are chosen manually to cover three complementary viewing directions within the volume the anchor camera depicts. Selection was guided by a ranking that combines (i) forward-azimuth spread (the three forward axes should span the horizon rather than cluster), (ii) translation distance to the chosen anchor (close enough that the inputs share scene content with the reference but far enough apart that the SEVA prior has to genuinely synthesise across a baseline), and (iii) median rendered depth as a proxy for ``how much room is visible'' from each frame. The ranked candidates were then hand-confirmed per scene and stored as JPEG files prefixed \texttt{1\_}, \texttt{2\_}, \texttt{3\_} (the selection order, also the order in which SEVA consumes them). The original DSLR filename is preserved after the prefix. Table~\ref{tab:multiview-scene-list} lists the three selected frames for every benchmark scene.

\paragraph{Pipeline configuration.}
SEVA is run at its default $T=21$ context length on a single A100 ($\sim$6\,min/scene). The hashgrid stitcher is trained for 7{,}500 steps with loss weights $\lambda_1=1$, $\lambda_2=1$, $\lambda_3=3$ (the c12 sweet-spot configuration identified by the ablation in Appendix~\ref{sec:appendix-ablation}) on a single V100 ($\sim$14\,min/scene). The two stages are chained via SLURM \texttt{aftercorr} dependency on a 4$\times$A100 / 8$\times$V100 cluster. The full 66-scene benchmark completes in roughly two hours wall-clock.

\paragraph{Anchor-pose mismatch.}
The synthesised panorama is anchored to a pose predicted by SEVA from the three inputs, which need not coincide exactly with the hand-picked NeRFacto anchor camera. Small viewpoint disagreements shift content laterally in the equirectangular image without changing what is depicted, so pixel-aligned metrics such as PSNR and LPIPS would underestimate synthesis quality in this regime. The metrics below are chosen to be robust to such shifts.

\paragraph{Evaluation metrics.}
Three metrics are reported, all aggregated over the 66 scenes. This matches the main-paper protocol of Section~\ref{sec:exp-multiview}.

\emph{Dataset-level FID.} For every panorama (predicted and reference) at the native $2048{\times}1024$ equirectangular resolution, ten rectilinear crops are sampled along the horizon at pitch $0^\circ$ and yaws spaced by $36^\circ$ (i.e.\ $0^\circ, 36^\circ, \ldots, 324^\circ$), each at $90^\circ$ field of view and rendered to $576{\times}576$. FID~\cite{heusel_gans_2017} is then computed once between the resulting $660$ predicted and $660$ reference crops. Restricting the protocol to the central horizontal band excludes the polar regions where the NeRFacto reference is itself the noisiest, and matches the central-FoV crop setup used in the single-image benchmark of Section~\ref{sec:exp-single}. With only $66$ panoramas per side the sample size is well below the thousands typically used for FID, so the absolute number should be read as a coarse estimate with noise of a few units.

\emph{Per-scene CLIP and DINOv2 cosine similarities.} For each scene the whole equirectangular image (predicted and reference) is resized to the encoder's native input and a single global descriptor is extracted: the image embedding of CLIP~\cite{radford2021clip} (ViT-H/14, LAION-2B weights) and the CLS token of DINOv2~\cite{oquab2023dinov2} (ViT-B/14). The cosine similarity between the predicted and reference descriptors is recorded per scene and aggregated as mean$\,\pm\,$std. Resizing the equirectangular image to a square encoder input introduces polar distortion, but the same resampling is applied to predicted and reference panoramas, so the bias is matched across both sides of the comparison. Tangent-view multi-crop pooling is a natural refinement and was not applied in this evaluation.

\begin{table*}[!htb]
  \centering
  \scriptsize
  \setlength{\tabcolsep}{3pt}
  \renewcommand{\arraystretch}{0.95}
  \caption{\textbf{Multi-view benchmark: scene list and input-frame selection.} All 66 ScanNet++~\cite{yeshwanthliu2023scannetpp} scenes used in the multi-view benchmark of Section~\ref{sec:exp-multiview}, with the three DSLR frames passed to the pipeline for each scene. Frame columns list the original ScanNet++ DSLR filenames in the order \texttt{1}, \texttt{2}, \texttt{3} in which they are consumed by SEVA (the captured-frame prefix \texttt{DSC} is the standard ScanNet++ DSLR naming convention). For each scene, the anchor camera at which the NeRFacto reference panorama is rendered is hand-picked from four candidates (centroid pose + three poses at DSLR indices $\approx N/4, N/2, 3N/4$). See Appendix~\ref{sec:appendix-multiview} for the selection criteria.}
  \label{tab:multiview-scene-list}
  \vspace{14pt}
  \begin{tabular}{@{}llll@{\hspace{8pt}}llll@{}}
    \toprule
    Scene ID & Frame 1 & Frame 2 & Frame 3 & Scene ID & Frame 1 & Frame 2 & Frame 3 \\
    \midrule
    \texttt{07f5b601ee} & DSC06204 & DSC06329 & DSC06158 & \texttt{6d89a7320d} & DSC02846 & DSC02778 & DSC03013 \\
    \texttt{08bbbdcc3d} & DSC01235 & DSC01442 & DSC01109 & \texttt{712dc47104} & DSC00676 & DSC00585 & DSC00625 \\
    \texttt{09bced689e} & DSC08488 & DSC08528 & DSC08442 & \texttt{7e09430da7} & DSC06627 & DSC06592 & DSC06668 \\
    \texttt{0a5c013435} & DSC01842 & DSC01788 & DSC01806 & \texttt{7eac902fd5} & DSC01345 & DSC01511 & DSC01431 \\
    \texttt{0a7cc12c0e} & DSC05851 & DSC05898 & DSC05999 & \texttt{80ffca8a48} & DSC07034 & DSC07241 & DSC07136 \\
    \texttt{0b031f3119} & DSC01304 & DSC01237 & DSC01268 & \texttt{8133208cb6} & DSC04966 & DSC04679 & DSC05126 \\
    \texttt{116456116b} & DSC05401 & DSC05367 & DSC05409 & \texttt{8b5caf3398} & DSC02616 & DSC02706 & DSC02787 \\
    \texttt{1366d5ae89} & DSC00583 & DSC00406 & DSC00274 & \texttt{8be0cd3817} & DSC07380 & DSC07417 & DSC07202 \\
    \texttt{16c9bd2e1e} & DSC04890 & DSC04747 & DSC04827 & \texttt{8d563fc2cc} & DSC03940 & DSC03939 & DSC03917 \\
    \texttt{1a130d092a} & DSC06543 & DSC06555 & DSC06448 & \texttt{9471b8d485} & DSC08396 & DSC08548 & DSC08452 \\
    \texttt{1a8e0d78c0} & DSC09690 & DSC09594 & DSC09757 & \texttt{94ee15e8ba} & DSC03226 & DSC03099 & DSC03272 \\
    \texttt{1ae9e5d2a6} & DSC06887 & DSC06716 & DSC06770 & \texttt{98fe276aa8} & DSC04747 & DSC04809 & DSC04858 \\
    \texttt{1b75758486} & DSC09210 & DSC09448 & DSC09567 & \texttt{a29cccc784} & DSC01045 & DSC01087 & DSC00935 \\
    \texttt{210f741378} & DSC05176 & DSC05061 & DSC05230 & \texttt{ad2d07fd11} & DSC02078 & DSC01974 & DSC02128 \\
    \texttt{25927bb04c} & DSC08950 & DSC09025 & DSC08937 & \texttt{ada5304e41} & DSC02634 & DSC02716 & DSC02926 \\
    \texttt{260db9cf5a} & DSC03082 & DSC03146 & DSC02907 & \texttt{b20a261fdf} & DSC01325 & DSC01289 & DSC01108 \\
    \texttt{260fa55d50} & DSC09973 & DSC00016 & DSC09852 & \texttt{bd9305480d} & DSC05343 & DSC05467 & DSC05379 \\
    \texttt{281bc17764} & DSC03836 & DSC03652 & DSC03470 & \texttt{be0ed6b33c} & DSC08049 & DSC07976 & DSC07887 \\
    \texttt{28a9ee4557} & DSC06542 & DSC06718 & DSC06491 & \texttt{c06a983e63} & DSC08669 & DSC08379 & DSC08456 \\
    \texttt{2a496183e1} & DSC06754 & DSC06667 & DSC06831 & \texttt{c0c863b72d} & DSC00242 & DSC00195 & DSC00181 \\
    \texttt{2b1dc6d6a5} & DSC08568 & DSC08819 & DSC08455 & \texttt{c0f5742640} & DSC05443 & DSC05566 & DSC05520 \\
    \texttt{30966f4c6e} & DSC08023 & DSC07819 & DSC07884 & \texttt{c856c41c99} & DSC01424 & DSC01434 & DSC01528 \\
    \texttt{324d07a5b3} & DSC00615 & DSC00646 & DSC00365 & \texttt{c9abde4c4b} & DSC00125 & DSC00053 & DSC00203 \\
    \texttt{37ea1c52f0} & DSC06986 & DSC07095 & DSC07007 & \texttt{ccfd3ed9c7} & DSC02618 & DSC02499 & DSC02726 \\
    \texttt{39f36da05b} & DSC00653 & DSC00689 & DSC00413 & \texttt{d415cc449b} & DSC06426 & DSC06572 & DSC06656 \\
    \texttt{45d2e33be1} & DSC08909 & DSC08879 & DSC08996 & \texttt{dfac5b38df} & DSC03674 & DSC03726 & DSC03619 \\
    \texttt{480ddaadc0} & DSC04187 & DSC04580 & DSC04522 & \texttt{e898c76c1f} & DSC03315 & DSC03393 & DSC03533 \\
    \texttt{4a1a3a7dc5} & DSC07513 & DSC07788 & DSC07739 & \texttt{e8e81396b6} & DSC05236 & DSC05180 & DSC05328 \\
    \texttt{4ba22fa7e4} & DSC08733 & DSC08855 & DSC08828 & \texttt{ef18cf0708} & DSC02926 & DSC02781 & DSC02716 \\
    \texttt{52599ae063} & DSC04829 & DSC04899 & DSC04944 & \texttt{ef69d58016} & DSC03837 & DSC03953 & DSC03779 \\
    \texttt{646af5e14b} & DSC05314 & DSC05163 & DSC05232 & \texttt{f25f5e6f63} & DSC03238 & DSC03218 & DSC03346 \\
    \texttt{66c98f4a9b} & DSC01884 & DSC01853 & DSC01950 & \texttt{f8062cb7ce} & DSC09062 & DSC09121 & DSC09182 \\
    \texttt{689fec23d7} & DSC04691 & DSC04995 & DSC05025 & \texttt{f8f12e4e6b} & DSC09759 & DSC09404 & DSC09481 \\
    \bottomrule
  \end{tabular}
\end{table*}

\clearpage
\subsection{Multi-View Panorama Benchmark: Qualitative Gallery}
\label{sec:appendix-multiview-gallery}

This appendix complements the quantitative results of Section~\ref{sec:exp-multiview} and the protocol of Appendix~\ref{sec:appendix-multiview} with qualitative results from the 66 ScanNet++ benchmark scenes. Figure~\ref{fig:multiview-qual} summarises three representative scenes (referenced from Section~\ref{sec:exp-multiview} of the main paper). Figures~\ref{fig:mvgallery-07f5b601ee}--\ref{fig:mvgallery-e898c76c1f} below give one scene per page in higher resolution. For each scene we show the three perspective DSLR frames passed to the pipeline (left to right), the NeRFacto-rendered $2048{\times}1024$ equirectangular reference panorama (top), and the synthesised panorama from our pipeline (bottom). The synthesised panoramas have been yaw-aligned to the reference for visualisation. Scenes are drawn evenly across the benchmark to span a range of room layouts, lighting conditions, and input baselines.

\newlength{\mvInpW}\setlength{\mvInpW}{0.31\linewidth}
\newcommand{\mvScene}[5]{%
  \begin{figure*}[!htb]
    \centering
    \setlength{\fboxrule}{0.2pt}\setlength{\fboxsep}{0pt}
    \footnotesize\textbf{Three input DSLR frames}\par\vspace{2pt}
    \begin{tabular}{@{}c@{\hspace{4pt}}c@{\hspace{4pt}}c@{}}
      \fbox{\includegraphics[width=\mvInpW]{multi_view_benchmark_qualitative/scenes/#1/inputs/#2}} &
      \fbox{\includegraphics[width=\mvInpW]{multi_view_benchmark_qualitative/scenes/#1/inputs/#3}} &
      \fbox{\includegraphics[width=\mvInpW]{multi_view_benchmark_qualitative/scenes/#1/inputs/#4}} \\
    \end{tabular}\par\vspace{4pt}
    \footnotesize\textbf{NeRFacto reference panorama}\par\vspace{2pt}
    \fbox{\includegraphics[width=\linewidth]{multi_view_benchmark_qualitative/scenes/#1/gt.jpg}}\par\vspace{4pt}
    \footnotesize\textbf{Ours}\par\vspace{2pt}
    \fbox{\includegraphics[width=\linewidth]{multi_view_benchmark_qualitative/scenes/#1/pred_yaw_aligned.jpg}}
    \vspace{14pt}
    \caption{#5}
    \label{fig:mvgallery-#1}
  \end{figure*}
}

\mvScene{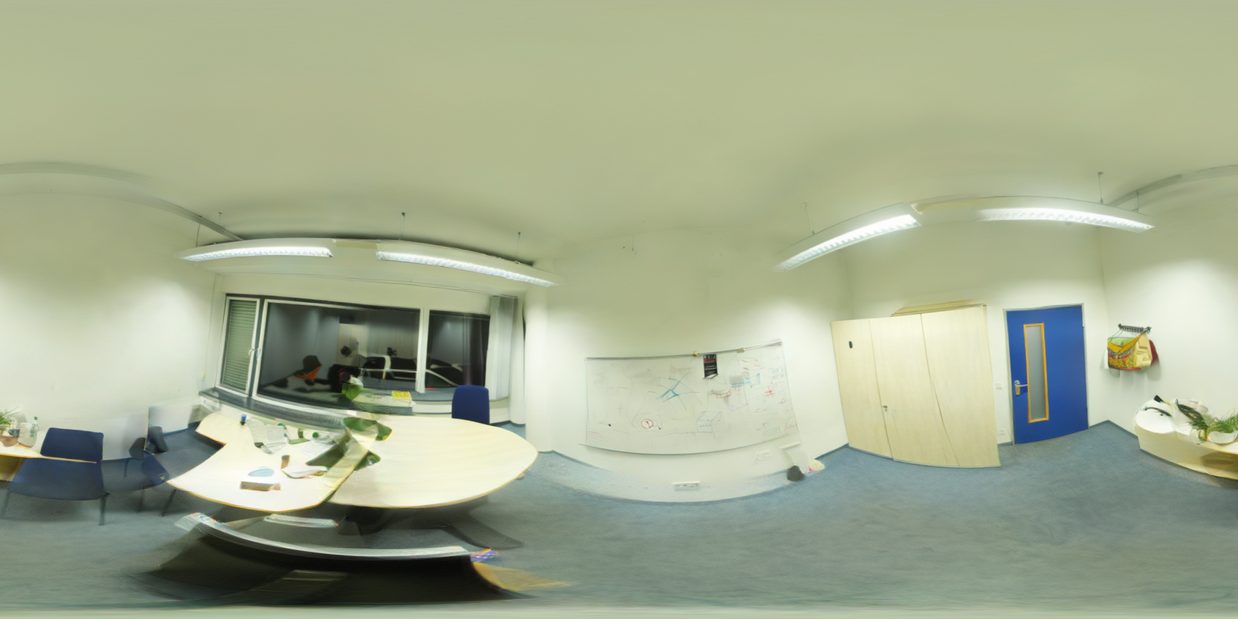}{1_DSC06204.JPG}{2_DSC06329.JPG}{3_DSC06158.JPG}{\textbf{Multi-view gallery: ScanNet++ \texttt{07f5b601ee}.} Three DSLR inputs $\rightarrow$ NeRFacto reference panorama $\rightarrow$ panorama synthesised by our pipeline (yaw-aligned for visualisation).}
\mvScene{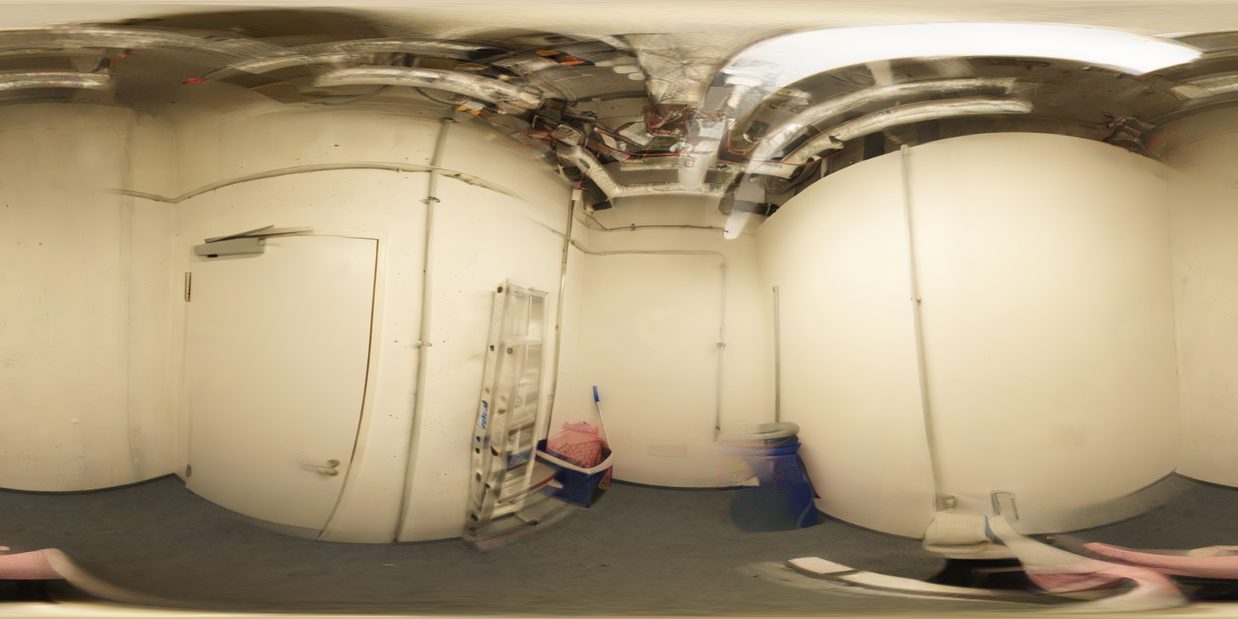}{1_DSC01842.JPG}{2_DSC01788.JPG}{3_DSC01806.JPG}{\textbf{Multi-view gallery: ScanNet++ \texttt{0a5c013435}.} Three DSLR inputs $\rightarrow$ NeRFacto reference panorama $\rightarrow$ panorama synthesised by our pipeline (yaw-aligned for visualisation).}
\mvScene{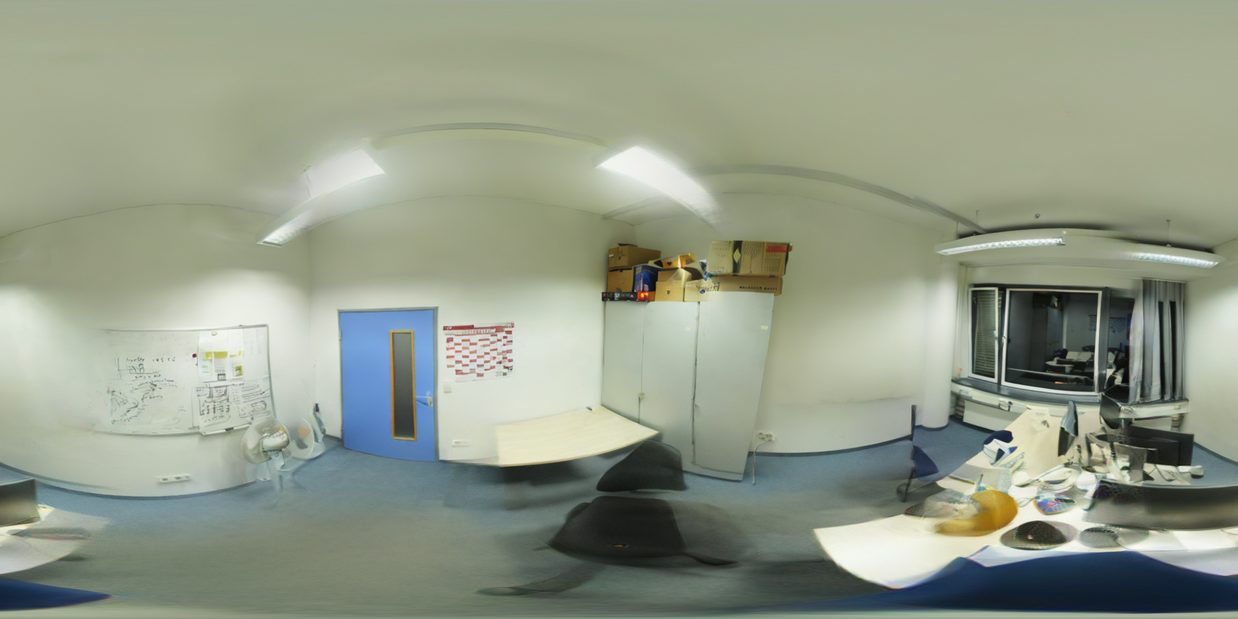}{1_DSC00583.JPG}{2_DSC00406.JPG}{3_DSC00274.JPG}{\textbf{Multi-view gallery: ScanNet++ \texttt{1366d5ae89}.} Three DSLR inputs $\rightarrow$ NeRFacto reference panorama $\rightarrow$ panorama synthesised by our pipeline (yaw-aligned for visualisation).}
\mvScene{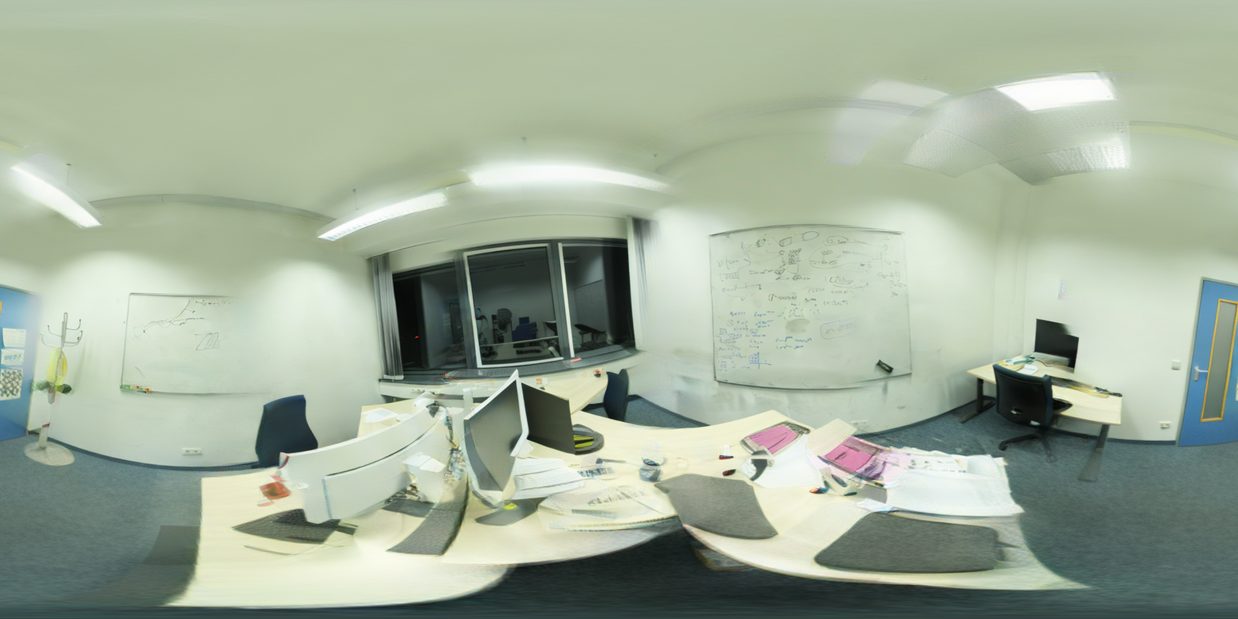}{1_DSC09690.JPG}{2_DSC09594.JPG}{3_DSC09757.JPG}{\textbf{Multi-view gallery: ScanNet++ \texttt{1a8e0d78c0}.} Three DSLR inputs $\rightarrow$ NeRFacto reference panorama $\rightarrow$ panorama synthesised by our pipeline (yaw-aligned for visualisation).}
\mvScene{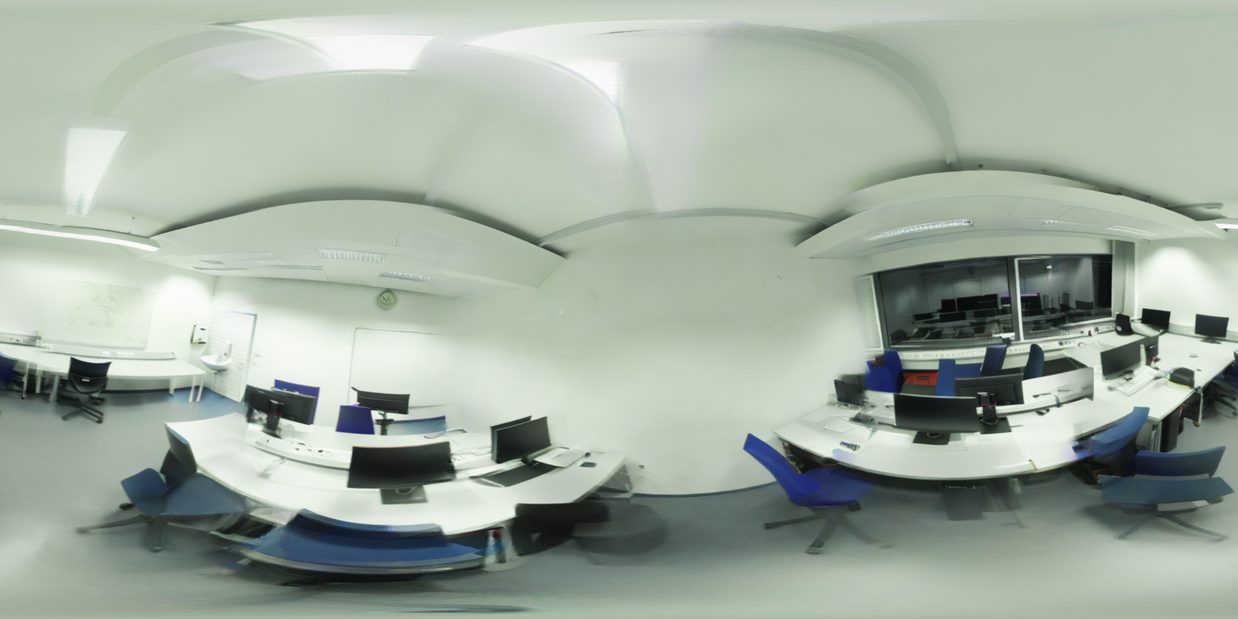}{1_DSC05176.JPG}{2_DSC05061.JPG}{3_DSC05230.JPG}{\textbf{Multi-view gallery: ScanNet++ \texttt{210f741378}.} Three DSLR inputs $\rightarrow$ NeRFacto reference panorama $\rightarrow$ panorama synthesised by our pipeline (yaw-aligned for visualisation).}
\mvScene{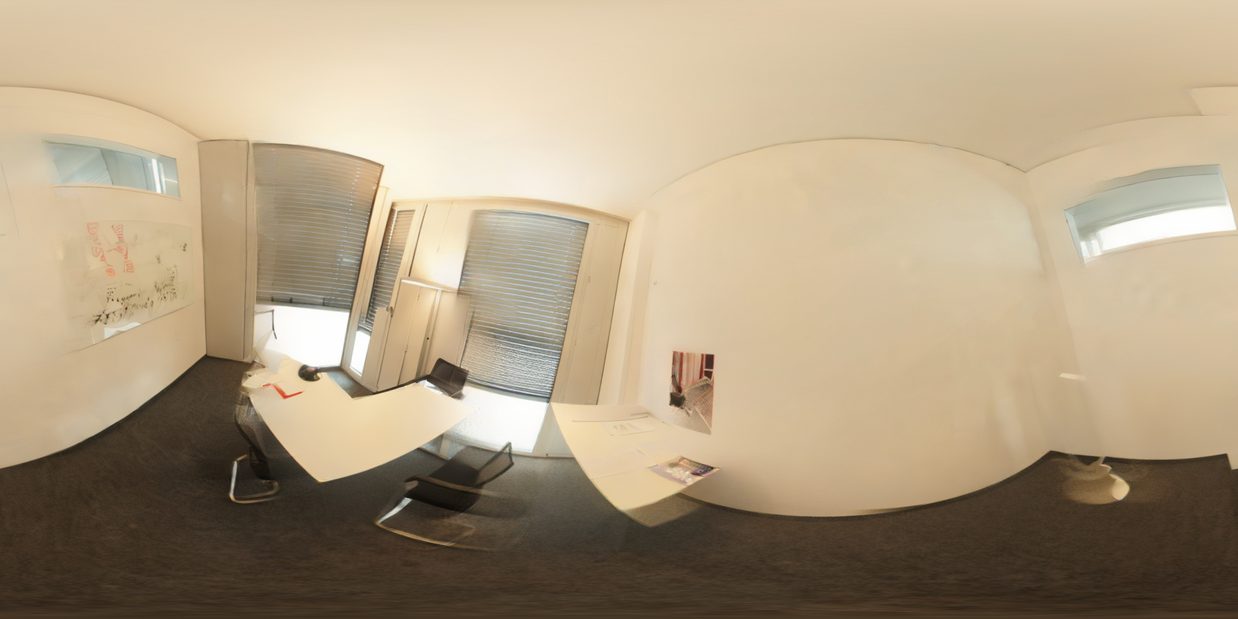}{1_DSC09973.JPG}{2_DSC00016.JPG}{3_DSC09852.JPG}{\textbf{Multi-view gallery: ScanNet++ \texttt{260fa55d50}.} Three DSLR inputs $\rightarrow$ NeRFacto reference panorama $\rightarrow$ panorama synthesised by our pipeline (yaw-aligned for visualisation).}
\mvScene{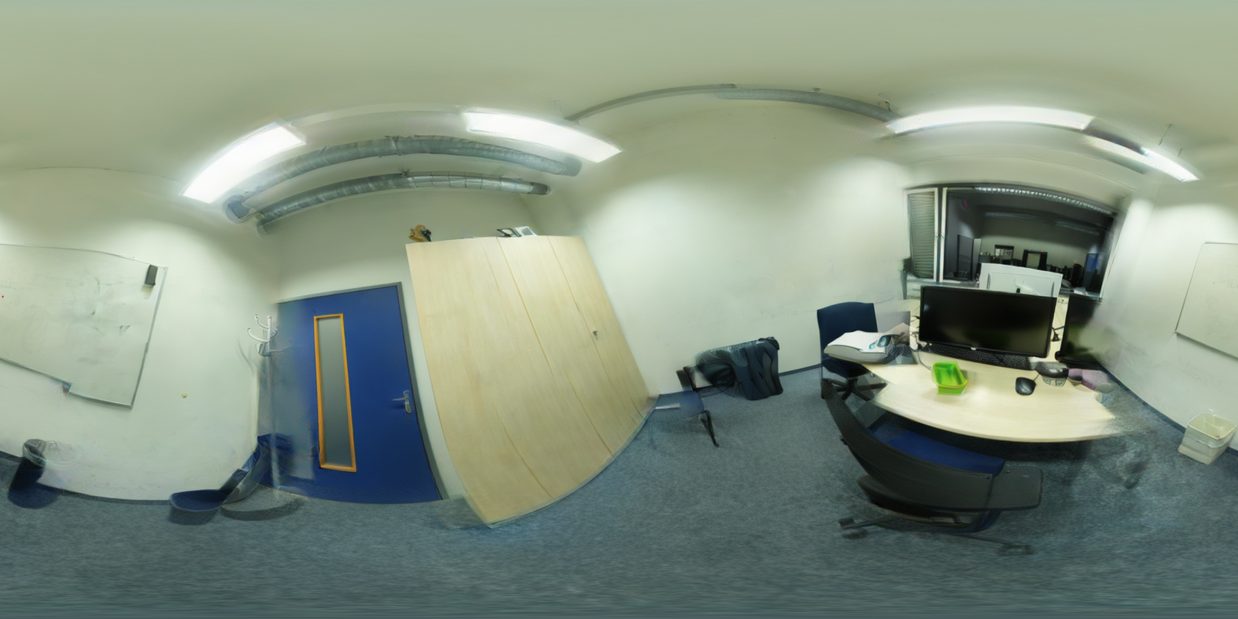}{1_DSC06754.JPG}{2_DSC06667.JPG}{3_DSC06831.JPG}{\textbf{Multi-view gallery: ScanNet++ \texttt{2a496183e1}.} Three DSLR inputs $\rightarrow$ NeRFacto reference panorama $\rightarrow$ panorama synthesised by our pipeline (yaw-aligned for visualisation).}
\mvScene{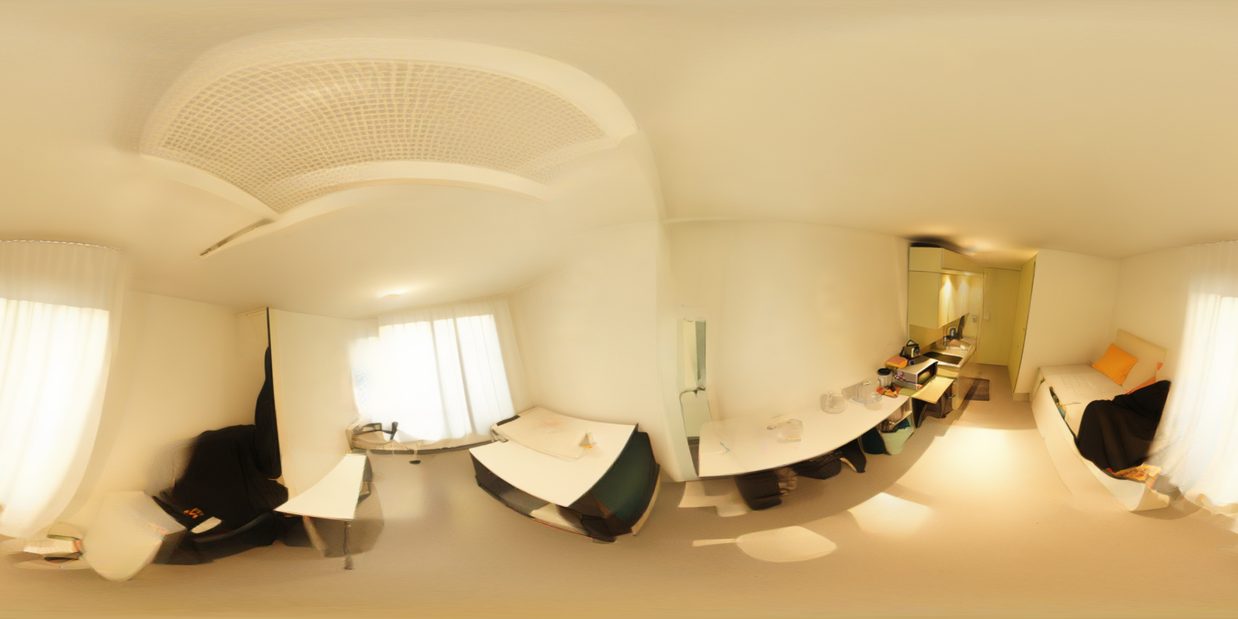}{1_DSC00615.JPG}{2_DSC00646.JPG}{3_DSC00365.JPG}{\textbf{Multi-view gallery: ScanNet++ \texttt{324d07a5b3}.} Three DSLR inputs $\rightarrow$ NeRFacto reference panorama $\rightarrow$ panorama synthesised by our pipeline (yaw-aligned for visualisation).}
\mvScene{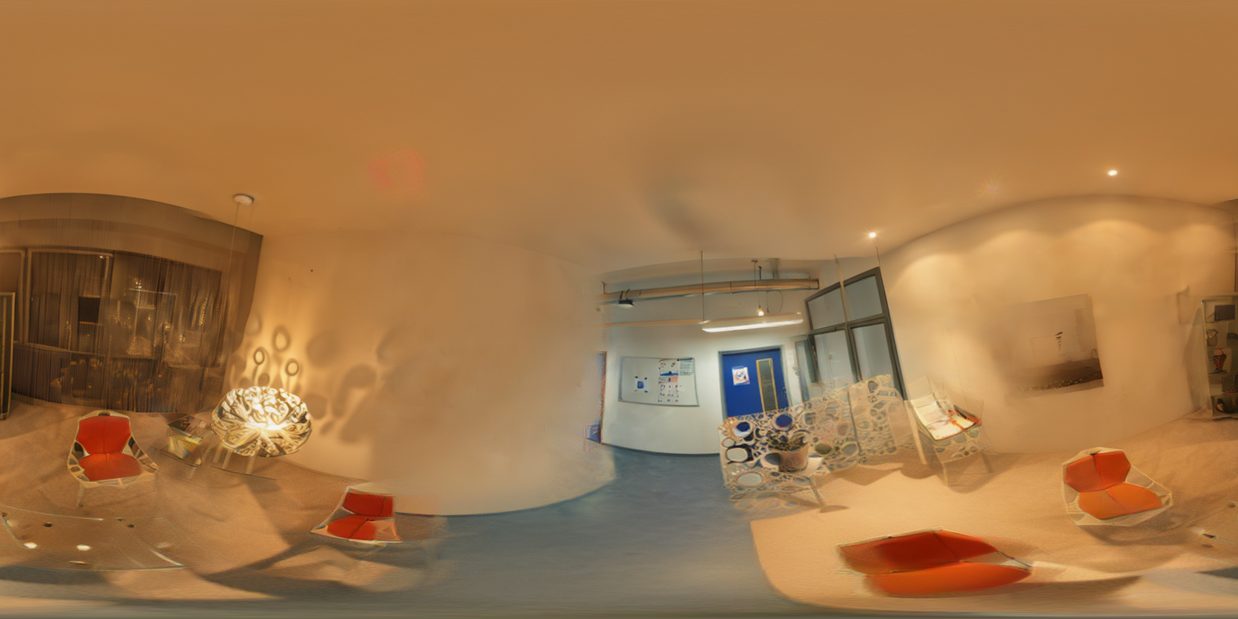}{1_DSC08909.JPG}{2_DSC08879.JPG}{3_DSC08996.JPG}{\textbf{Multi-view gallery: ScanNet++ \texttt{45d2e33be1}.} Three DSLR inputs $\rightarrow$ NeRFacto reference panorama $\rightarrow$ panorama synthesised by our pipeline (yaw-aligned for visualisation).}
\mvScene{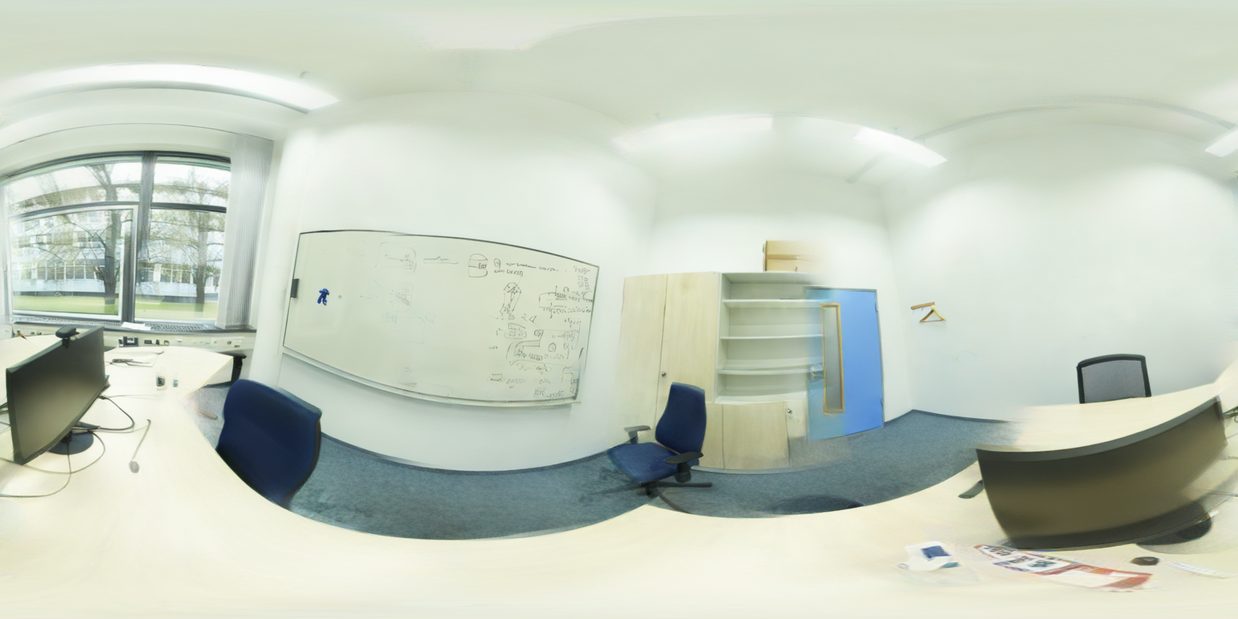}{1_DSC08733.JPG}{2_DSC08855.JPG}{3_DSC08828.JPG}{\textbf{Multi-view gallery: ScanNet++ \texttt{4ba22fa7e4}.} Three DSLR inputs $\rightarrow$ NeRFacto reference panorama $\rightarrow$ panorama synthesised by our pipeline (yaw-aligned for visualisation).}
\mvScene{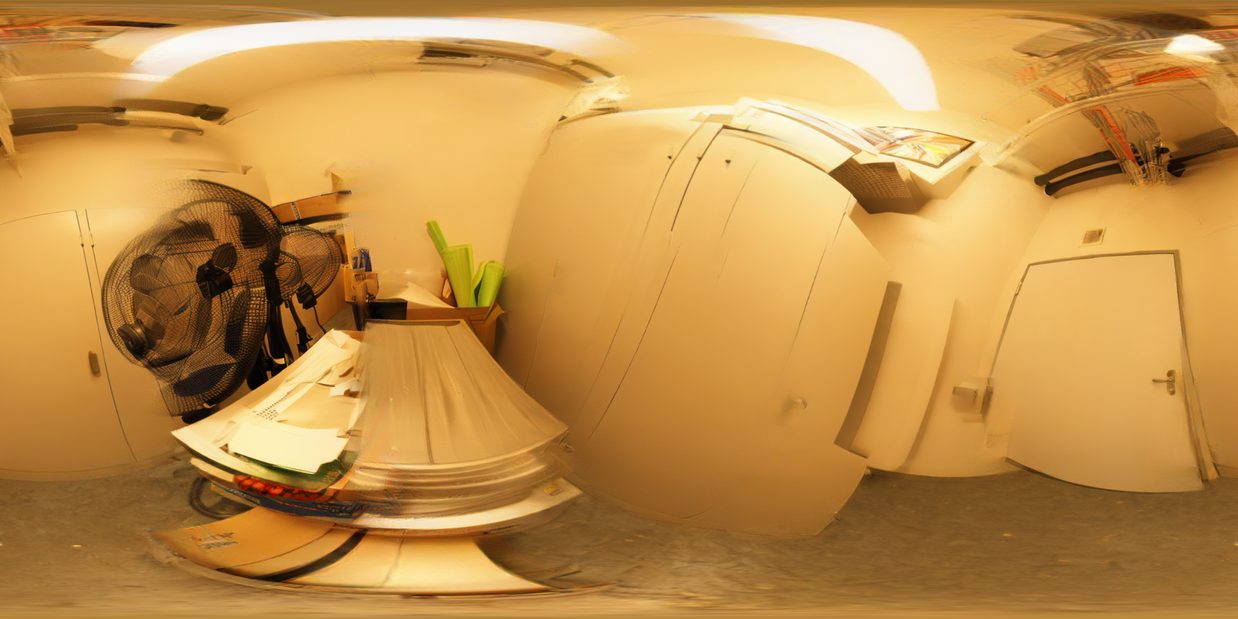}{1_DSC01884.JPG}{2_DSC01853.JPG}{3_DSC01950.JPG}{\textbf{Multi-view gallery: ScanNet++ \texttt{66c98f4a9b}.} Three DSLR inputs $\rightarrow$ NeRFacto reference panorama $\rightarrow$ panorama synthesised by our pipeline (yaw-aligned for visualisation).}
\mvScene{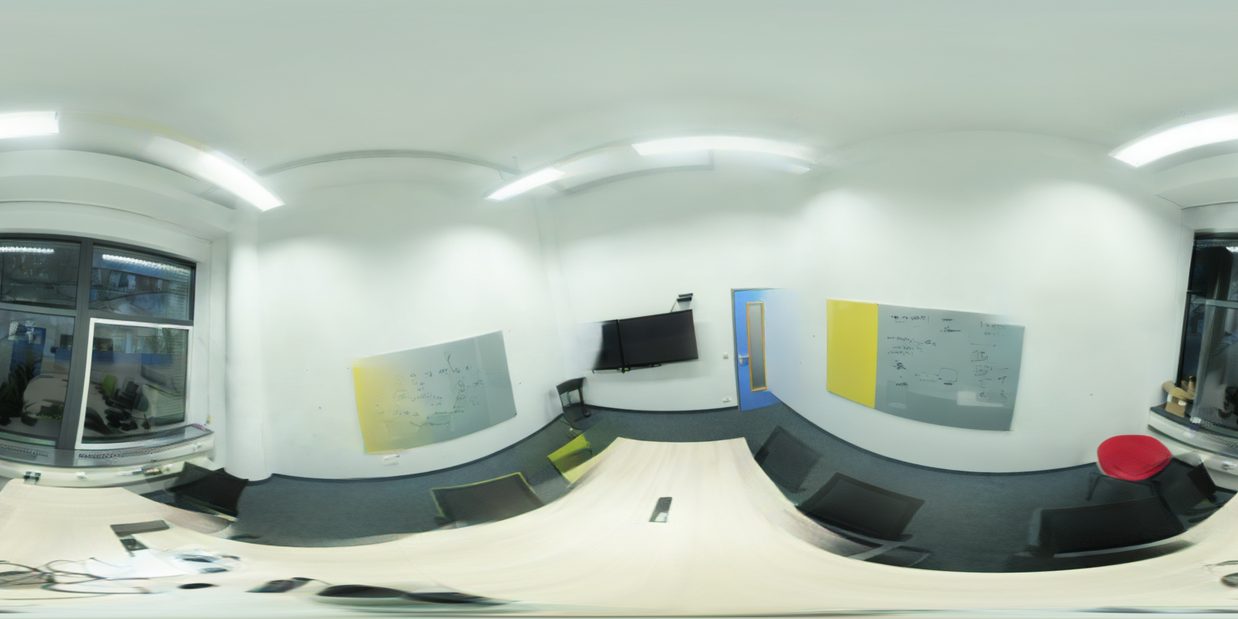}{1_DSC00676.JPG}{2_DSC00585.JPG}{3_DSC00625.JPG}{\textbf{Multi-view gallery: ScanNet++ \texttt{712dc47104}.} Three DSLR inputs $\rightarrow$ NeRFacto reference panorama $\rightarrow$ panorama synthesised by our pipeline (yaw-aligned for visualisation).}
\mvScene{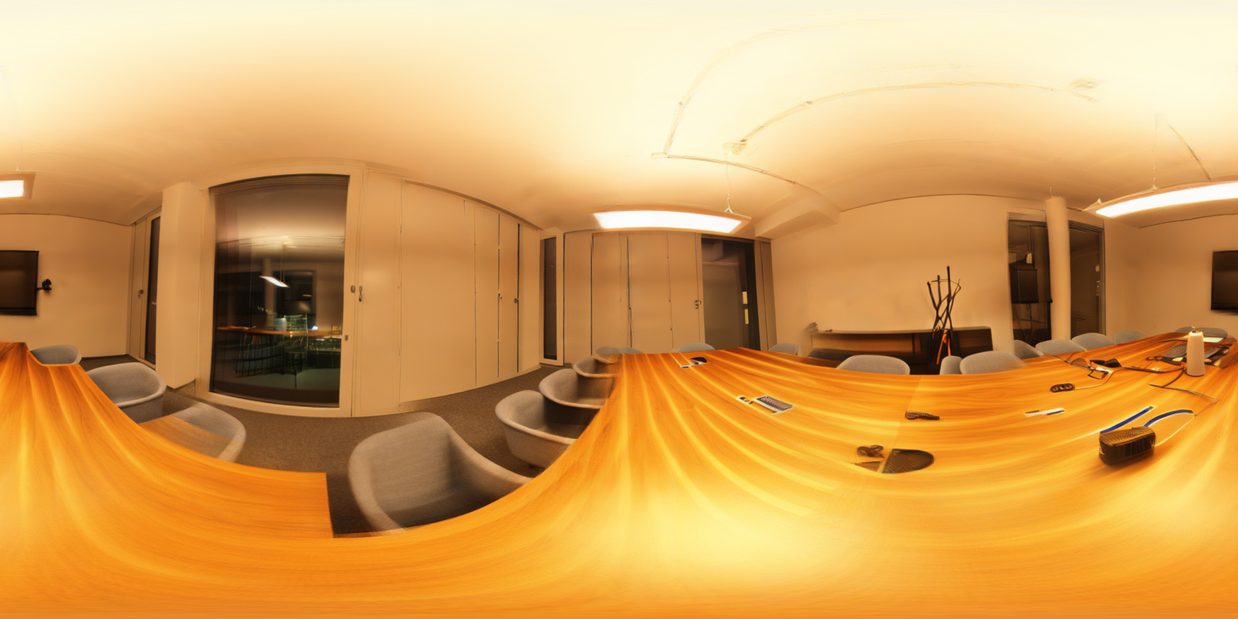}{1_DSC07034.JPG}{2_DSC07241.JPG}{3_DSC07136.JPG}{\textbf{Multi-view gallery: ScanNet++ \texttt{80ffca8a48}.} Three DSLR inputs $\rightarrow$ NeRFacto reference panorama $\rightarrow$ panorama synthesised by our pipeline (yaw-aligned for visualisation).}
\mvScene{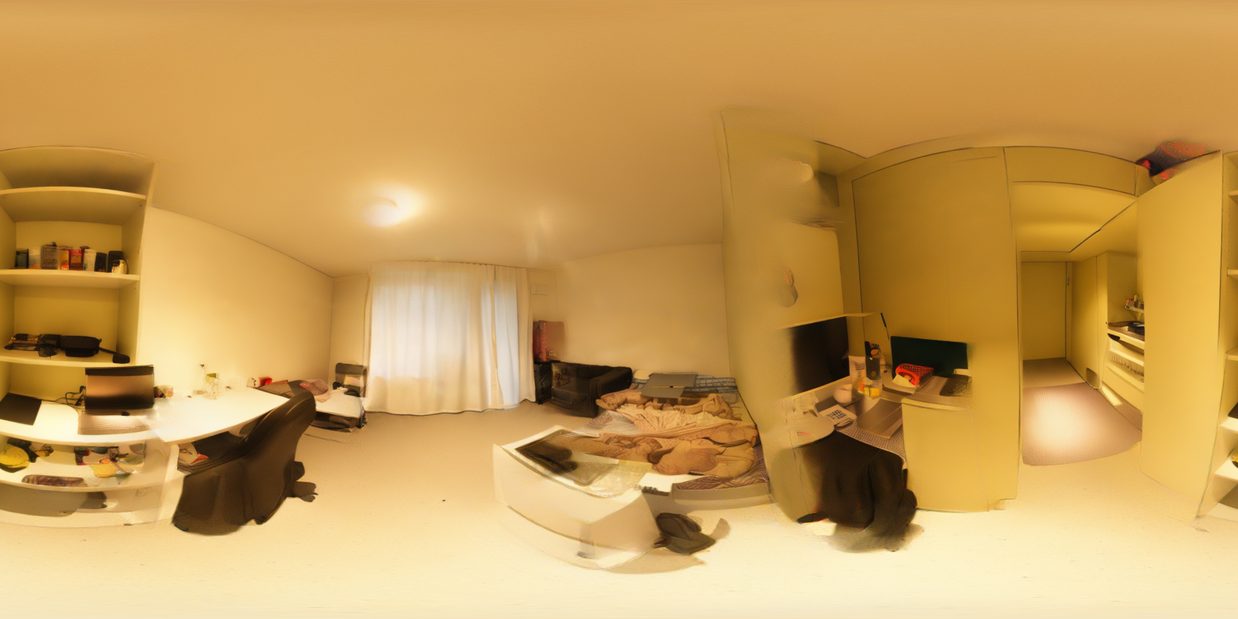}{1_DSC07380.JPG}{2_DSC07417.JPG}{3_DSC07202.JPG}{\textbf{Multi-view gallery: ScanNet++ \texttt{8be0cd3817}.} Three DSLR inputs $\rightarrow$ NeRFacto reference panorama $\rightarrow$ panorama synthesised by our pipeline (yaw-aligned for visualisation).}
\mvScene{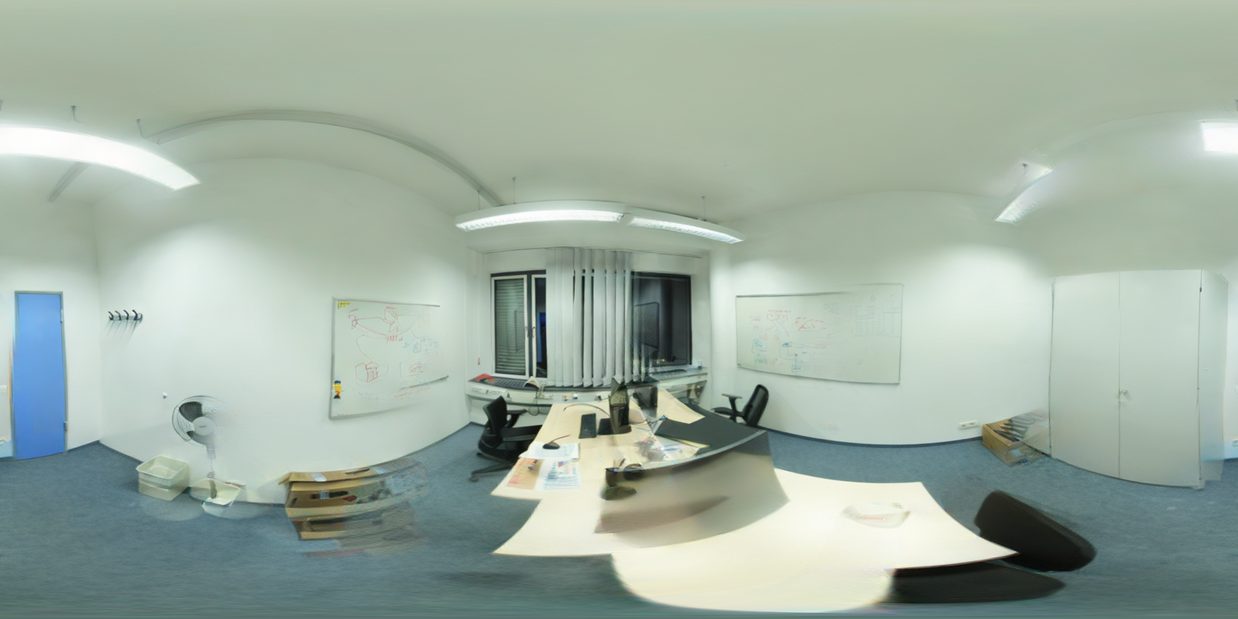}{1_DSC03226.JPG}{2_DSC03099.JPG}{3_DSC03272.JPG}{\textbf{Multi-view gallery: ScanNet++ \texttt{94ee15e8ba}.} Three DSLR inputs $\rightarrow$ NeRFacto reference panorama $\rightarrow$ panorama synthesised by our pipeline (yaw-aligned for visualisation).}
\mvScene{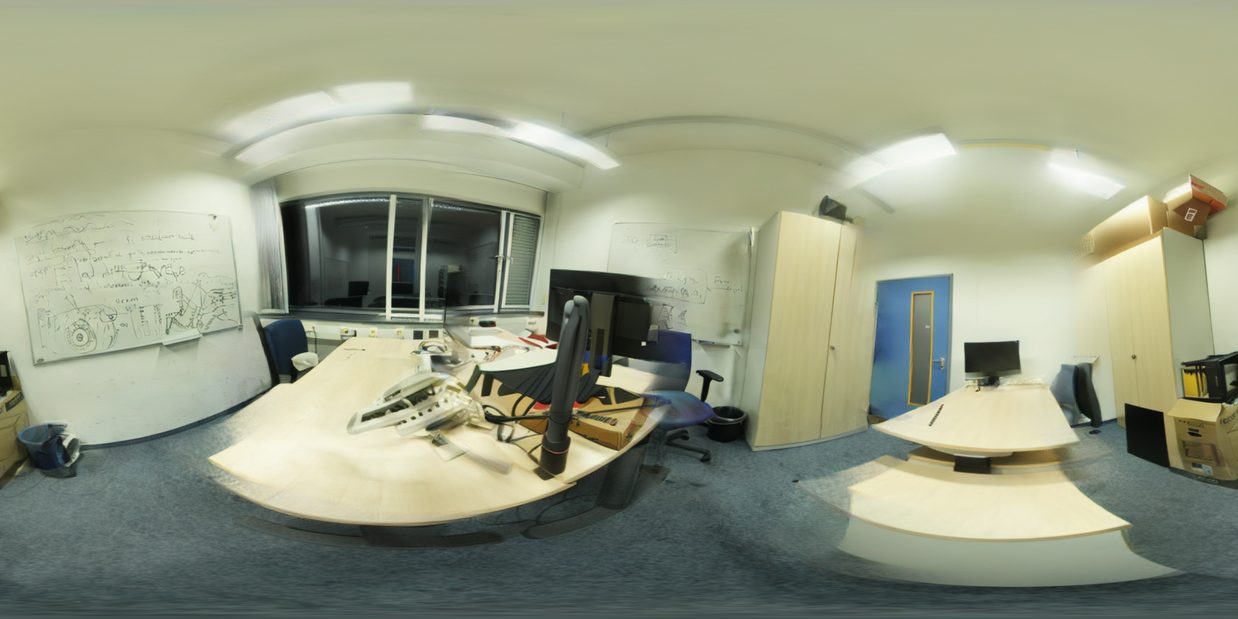}{1_DSC02078.JPG}{2_DSC01974.JPG}{3_DSC02128.JPG}{\textbf{Multi-view gallery: ScanNet++ \texttt{ad2d07fd11}.} Three DSLR inputs $\rightarrow$ NeRFacto reference panorama $\rightarrow$ panorama synthesised by our pipeline (yaw-aligned for visualisation).}
\mvScene{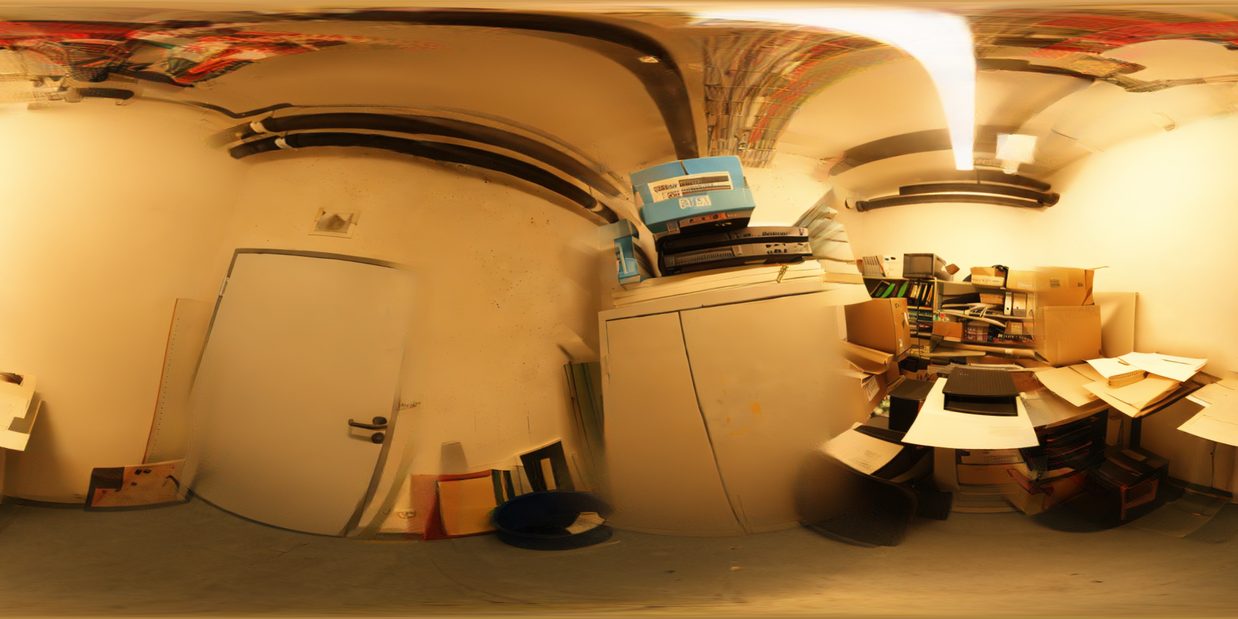}{1_DSC05343.JPG}{2_DSC05467.JPG}{3_DSC05379.JPG}{\textbf{Multi-view gallery: ScanNet++ \texttt{bd9305480d}.} Three DSLR inputs $\rightarrow$ NeRFacto reference panorama $\rightarrow$ panorama synthesised by our pipeline (yaw-aligned for visualisation).}
\mvScene{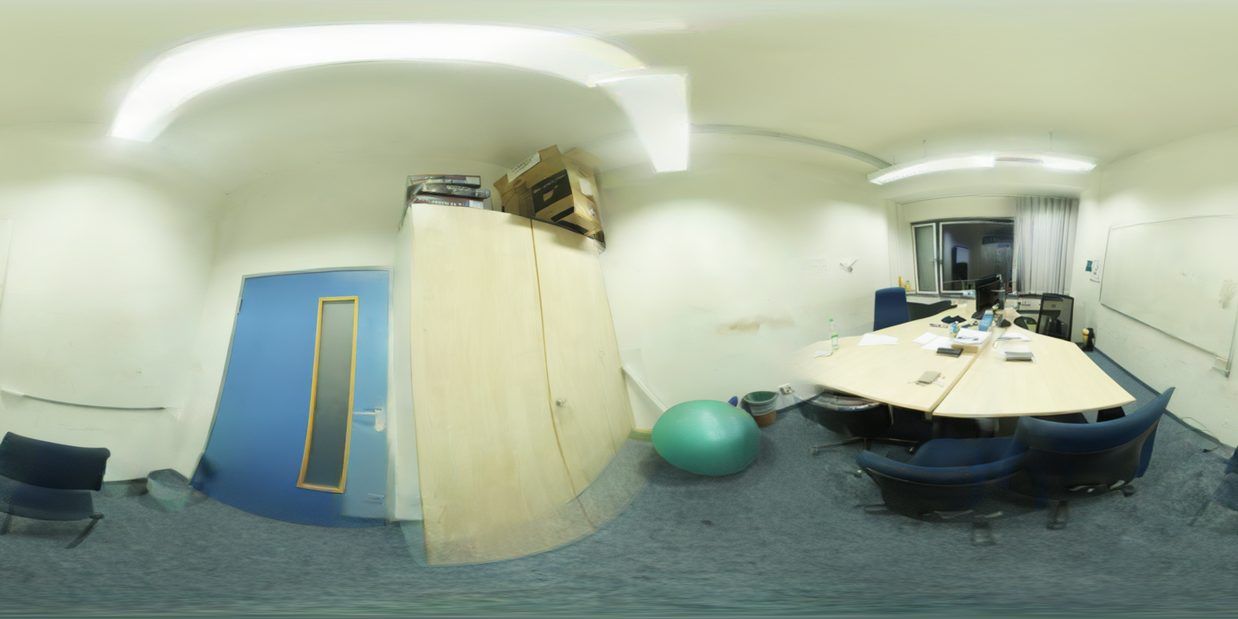}{1_DSC00242.JPG}{2_DSC00195.JPG}{3_DSC00181.JPG}{\textbf{Multi-view gallery: ScanNet++ \texttt{c0c863b72d}.} Three DSLR inputs $\rightarrow$ NeRFacto reference panorama $\rightarrow$ panorama synthesised by our pipeline (yaw-aligned for visualisation).}
\mvScene{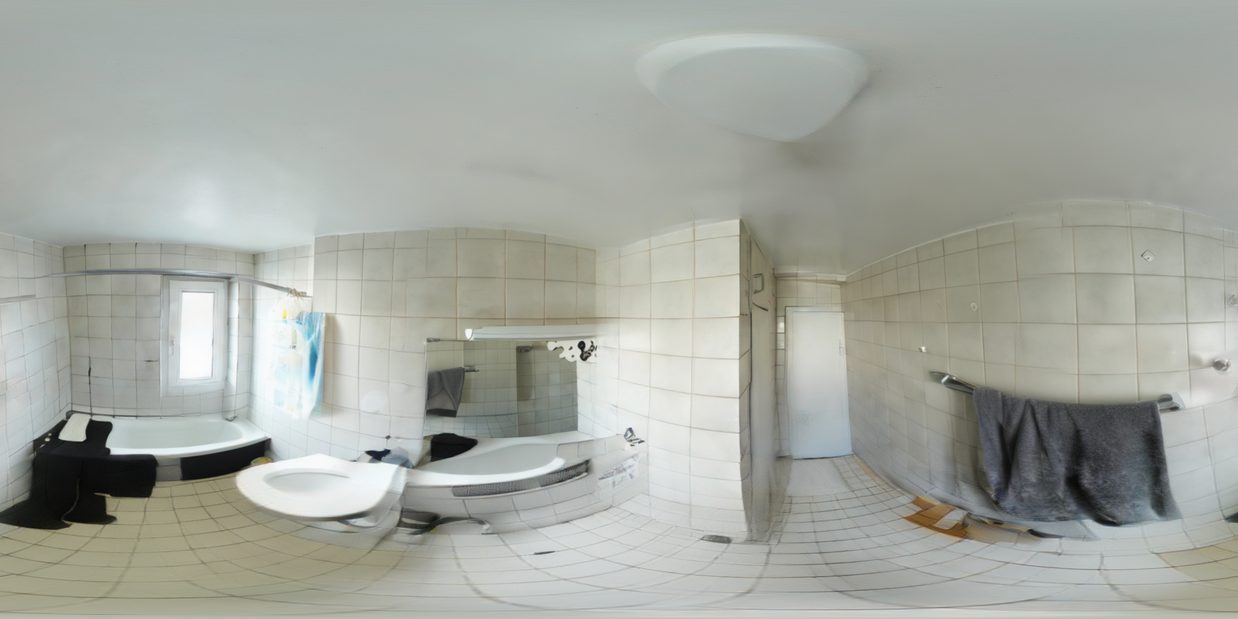}{1_DSC00125.JPG}{2_DSC00053.JPG}{3_DSC00203.JPG}{\textbf{Multi-view gallery: ScanNet++ \texttt{c9abde4c4b}.} Three DSLR inputs $\rightarrow$ NeRFacto reference panorama $\rightarrow$ panorama synthesised by our pipeline (yaw-aligned for visualisation).}
\mvScene{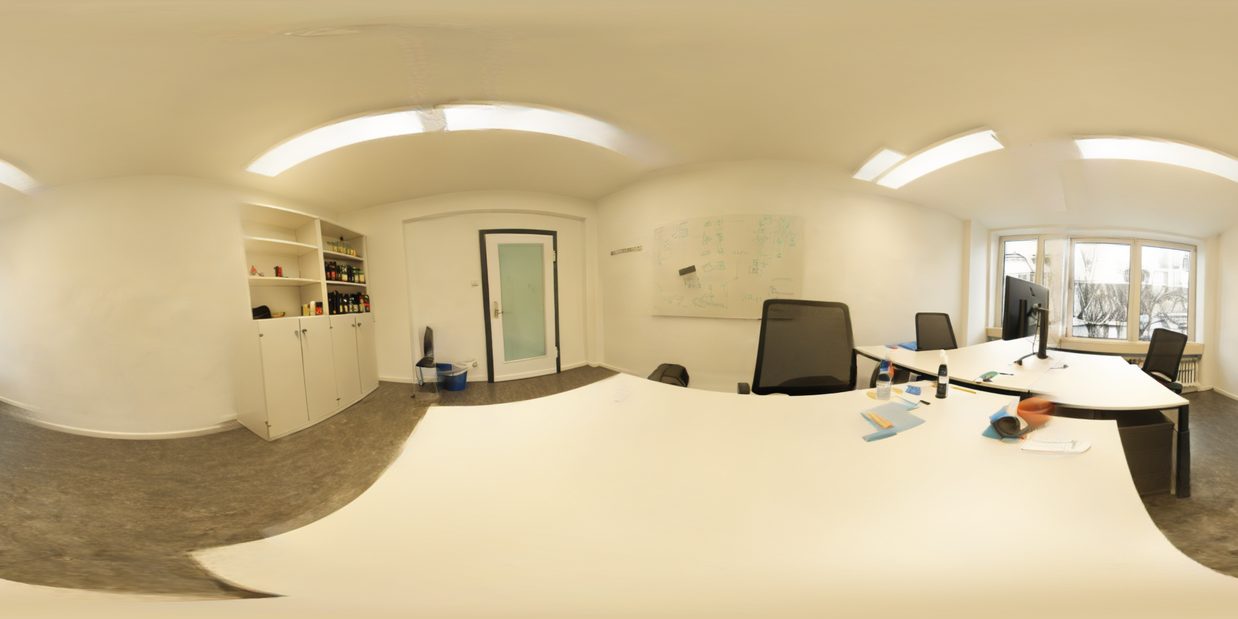}{1_DSC03674.JPG}{2_DSC03726.JPG}{3_DSC03619.JPG}{\textbf{Multi-view gallery: ScanNet++ \texttt{dfac5b38df}.} Three DSLR inputs $\rightarrow$ NeRFacto reference panorama $\rightarrow$ panorama synthesised by our pipeline (yaw-aligned for visualisation).}
\mvScene{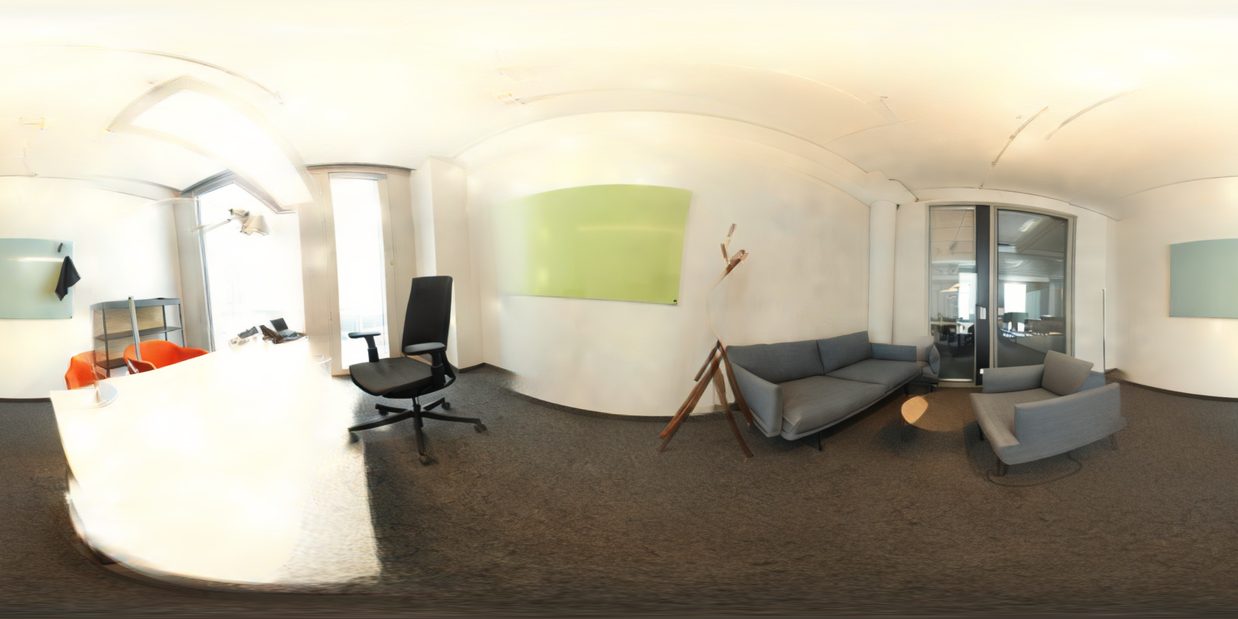}{1_DSC03315.JPG}{2_DSC03393.JPG}{3_DSC03533.JPG}{\textbf{Multi-view gallery: ScanNet++ \texttt{e898c76c1f}.} Three DSLR inputs $\rightarrow$ NeRFacto reference panorama $\rightarrow$ panorama synthesised by our pipeline (yaw-aligned for visualisation).}

\end{document}